\documentclass[10pt,twocolumn]{article}
\usepackage[T1]{fontenc}
\usepackage[utf8]{inputenc}
\usepackage{newtxtext,newtxmath}
\usepackage[letterpaper,margin=0.75in,columnsep=0.25in]{geometry}
\usepackage{amsmath}
\usepackage{graphicx,booktabs,adjustbox,float,caption}
\usepackage{microtype}
\usepackage[hidelinks]{hyperref}
\usepackage{textcomp}
\DeclareUnicodeCharacter{2212}{\ensuremath{-}}
\DeclareUnicodeCharacter{2264}{\ensuremath{\le}}
\DeclareUnicodeCharacter{2265}{\ensuremath{\ge}}
\DeclareUnicodeCharacter{00B0}{\textdegree}
\DeclareUnicodeCharacter{2248}{\ensuremath{\approx}}
\DeclareUnicodeCharacter{00D7}{\ensuremath{\times}}
\providecommand{\tightlist}{\setlength{\itemsep}{0pt}\setlength{\parskip}{0pt}}
\newcommand{\bibentry}{\par\noindent\hangindent=1.5em\hangafter=1}
\title{\bfseries Metric Depth Extrapolation Beyond Sensing Range via Boundary-Referenced Geometric Transport}
\author{Mia Zhang\\[2pt]
University of Waterloo\\[2pt]
\texttt{mia.zhang@uwaterloo.ca}}
\date{}

\begin{document}
\maketitle

\begin{abstract}
Mobile active depth sensors return no measurements beyond a maximum range of about 5 m. Unlike sparse depth completion, where observations are spread over the scene, range truncation confines all measurements to the near field and leaves contiguous far-field surfaces unobserved, constrained only by \(z \ge R\). On this task, eight of nine representative completion and prior-alignment baselines systematically underestimate far-field depth. We formulate range-limited depth recovery in boundary-referenced coordinates whose origin is the sensing cutoff for both metric depth and monocular structure. Global scale is calibrated without regressing near-field depth: the share of sensor cells that return a measurement fixes the quantile of monocular structure that sits at the boundary. A spatially aligned transformer then transports near-field ratios and planes beyond the range in inverse depth. Because coordinates and operators are invariant to joint scaling of scene and range, the model is trained on small rooms only. On seven multi-room buildings at a 5 m cutoff and four sensor resolutions, it reaches 0.062 out-of-range AbsRel at \(640 \times 480\), 47.2\% below the strongest baseline (0.118), with a pooled signed relative error of +0.011, and is the most accurate method at every resolution.
\end{abstract}

\section{Introduction}

Three-dimensional indoor capture is shifting from terrestrial laser scanners to commodity smartphones. Commercial systems such as Niantic Scaniverse, NVIDIA Omniverse NuRec, SpAItial Echo-3, and Metaroom now support mobile scene capture, alongside recent research pipelines for smartphone-based Gaussian splatting and meshing (LighthouseGS, 2025; AGS-Mesh, 2024; DN-Splatter, 2024; RoomRecon, 2026; GenRecon, 2026), embodied simulation and digital twins (EmbodiedSplat, 2025; LiteReality, 2025; LiteReality-Agent, 2026; AV-Twin, 2025; EmbodMocap, 2026), and automated Scan-to-BIM workflows (ISARC Scan-to-BIM, 2026; Agent2BIM, 2026). Across these applications, downstream layout estimation, physical simulation, and building information modeling require geometry in meters rather than up-to-scale reconstructions; in mechanical and architectural modeling, for instance, removing metric depth evidence drops component recovery from 75--93\% to 11--43\% (Agent2BIM, 2026).

On handheld devices, the sole active metric sensor is a time-of-flight depth sensor, specified for distances of up to approximately \(R = 5\,\text{m}\) (Apple, 2020; Samsung Electronics, 2020) and without usable returns beyond that range. Beyond this cutoff, measurements are not merely noisy or sparse---they are entirely absent. While small bedrooms and offices often lie within 5 m, hallways, lobbies, auditoriums, and open-plan interiors routinely contain large contiguous regions beyond sensor range, with unobserved far-field surfaces spanning anywhere from 0\% to nearly 100\% of the image area.

Recovering metric depth in this regime differs fundamentally from standard depth completion. Existing completion networks (Wang et al., 2026; Yu et al., 2026; Zhou et al., 2026) and foundation-prior alignment methods (Fan et al., 2025; Cho and An, 2026; Ma et al., 2026) assume that metric anchors are distributed across the depth extent of the scene, reducing the task to interpolating between observed depths. Under range truncation, all observations are restricted to the near tail \(z(u) \le R\), while all missing pixels lie strictly beyond \(R\). Fitting global conversions or propagating values from \(z \le R\) leaves depth-dependent monocular drift unconstrained at larger distances and discards the physical bound carried by absent returns. Evaluated across nine baselines at a 5 m cutoff and the \(640 \times 480\) sensor resolution, eight methods underestimate between 80.7\% and 100.0\% of all beyond-range pixels, while segment-wise alignment (Midas Touch) incurs large bidirectional errors across unanchored far regions; the strongest competing method (LingBot-Depth) reaches 0.118 out-of-range AbsRel, 1.9 times the error of our approach (0.062).

We address range-limited depth recovery as right-censored geometric extrapolation rather than spatial interpolation. Over valid scene geometry, an absent return implies \(z(u) \ge R\), meaning that the transition between present and absent returns directly traces the \(z = R\) level set. Following MoGe's pinhole focal-shift recovery (Wang et al., 2025a; Kong et al., 2026) on a frozen MoGe-3 point map, monocular structure is determined up to a single multiplicative global scale. Under range truncation, the fraction of sensor cells that return a measurement identifies, by order statistics, the level of this projective structure corresponding to \(R\). Subtracting the logarithm of this level centers monocular structure at the sensing boundary, placing relative structure and range-normalized metric depth \(\log(z/R)\) in a shared coordinate frame with origin at \(z = R\).

Global calibration at the boundary still leaves piecewise monocular scale drift across occlusions and curvature over receding walls, ceilings, and floors. A spatially aligned transformer therefore transports near-field ratios and planes beyond the range, forming far-field inverse depth as a convex combination of boundary-referenced structure, proportional ratio transport, and analytic plane extensions. Because both the coordinate representation and the candidate operators depend only on dimensionless ratios, the network trains exclusively on small-scale indoor rooms using synthetic quantile cutoffs, without exposure to large-scale spaces.

In summary, our contributions are threefold:

\begin{enumerate}
\def\labelenumi{\arabic{enumi}.}
\tightlist
\item
  We formalize range-truncated metric depth extrapolation under right-censoring constraints and introduce a ten-decile evaluation protocol spanning 0--100\% beyond-range area across multi-room buildings and four sensor-grid resolutions.
\item
  From this formulation we derive two training-free operations that do not depend on the network. \emph{Coverage-quantile boundary alignment} places the level of shift-resolved monocular structure at the quantile given by the share of returning sensor cells at the sensing range, using only which cells respond, never their depth magnitudes. The \emph{range-censoring bound} keeps the prediction at or above \(R\) wherever the sensor returns nothing.
\item
  We combine tangent-prior-centered inverse-depth plane estimation, a spatially aligned multi-stream transformer, and a relational inverse-depth readout that trains solely on small indoor rooms and recovers nearly unbiased far-field depth in a single forward pass.
\end{enumerate}

\section{Related Work}

\textbf{Smartphone-based indoor 3D modeling.} Commodity mobile capture underpins a growing range of indoor reconstruction systems. Alongside commercial platforms (Scaniverse, NuRec, Echo-3, Metaroom), neural and Gaussian splatting pipelines combine handheld RGB or RGB-D sequences with geometric priors for room-scale meshing and view synthesis (DN-Splatter, 2024; AGS-Mesh, 2024; IndoorGS, 2025; LighthouseGS, 2025; CL-Splats, 2025; LongSplat, 2025; NopeRoomGS, 2025; OMeGa, 2025; RoomRecon, 2026; GenRecon, 2026), while feed-forward and compositional frameworks lift casual video or panoramas into structured 3D layouts and assets (SLAM3R, 2024; CUT3R, 2025; SpatialLM, 2025; MapAnything, 2025; HoloScene, 2025; ShapeR, 2026; SimRecon, 2026; PixARMesh, 2026; ReplicateAnyScene, 2026; InSpace, 2026). Downstream deployments span embodied navigation and motion capture (EmbodiedSplat, 2025; LiteReality, 2025; EmbodMocap, 2026; LiteReality-Agent, 2026), acoustic-visual digital twins (AV-Twin, 2025), and automated Scan-to-BIM workflows (ISARC Scan-to-BIM, 2026; Pano2BIM, 2026; Agent2BIM, 2026). Comparative audits against terrestrial laser scanning show that while mobile LiDAR accelerates capture by over an order of magnitude, range truncation and corridor drift limit metric fidelity in large spaces (ISARC Scan-to-BIM, 2026). Our work targets this sensing bottleneck at the frame level by extending metric depth beyond the 5 m active cutoff.

\textbf{Monocular geometry foundation models.} Large-scale single-image models predict dense relative geometry in a prescribed output coordinate. MiDaS (Ranftl et al., 2022) and Depth Anything (Yang et al., 2024a;b) supervise affine-invariant disparity, compressing distant intervals toward zero. ZoeDepth (Bhat et al., 2023) and Metric3D (Yin et al., 2023) supervise log-depth under canonical camera transformations to encourage metric consistency, though absolute scale still drifts under domain and focal shifts. MoGe (Wang et al., 2025a;b) and MoGe-3 (Kong et al., 2026) predict dense 3D point maps up to a global scale and an optical-axis shift, resolving the shift via pinhole projection consistency. While these models capture fine local depth ordering and surface discontinuities, their predictions retain an unknown global scale alongside piecewise scale offsets across occlusions and gradual curvature over receding planes.

\textbf{Depth completion and prior alignment.} Depth completion recovers dense metric depth from an RGB image paired with incomplete range measurements. Gradient-domain methods integrate monocular depth or log-depth gradients subject to sparse anchor constraints, including neural optimization in OGNI-DC (Zuo and Deng, 2024) and OMNI-DC (Zuo et al., 2025), output-level Poisson alignment in OASIS-DC (Cho and An, 2026), and coarse-to-fine log-Poisson refinement in LDCM (Yu et al., 2026). Relative-to-metric calibration methods fit global, regional, or segment-wise mappings from a monocular prior to observed depths (Marsal et al., 2024; Fan et al., 2025; Yang et al., 2026; Ma et al., 2026). End-to-end promptable and prior-conditioned networks---including PromptDA (Lin et al., 2025), PriorDA (Wang et al., 2026), Any2Full (Zhou et al., 2026), and LingBot-Depth (Tan et al., 2026)---fuse metric prompts with pretrained visual backbones. All of these approaches assume observations sample the scene's depth extent; when anchors exist only within \(z \le R\), global alignment fits near-field drift, spatial regularizers pull distant surfaces inward, and per-segment fits become unconstrained in unobserved far regions.

\textbf{Extrapolation under censoring.} Statistically, range-limited sensing produces right-censored observations rather than missing-at-random samples: every valid pixel without a return satisfies \(z(u) \ge R\). Standard indoor completion benchmarks rarely expose this regime (Sec. 4.1). Exploiting both the order-statistic boundary constraint of right-censored returns and scale-invariant planar/ratio transport enables metric extrapolation into deep scenes without large-scale training data.

\section{Method}

\begin{figure*}[t]
\centering
\includegraphics[width=\linewidth,height=0.82\textheight,keepaspectratio]{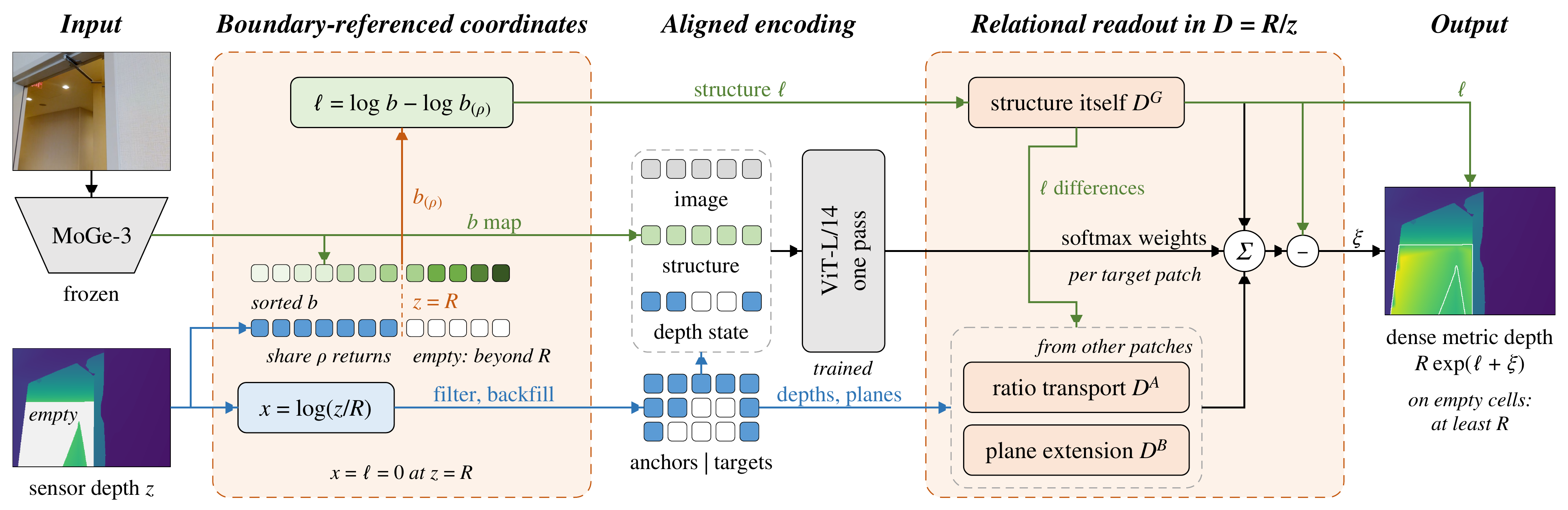}
\caption*{\textbf{Figure 1.} \textbf{Overview of boundary-referenced geometric transport.} The sensor returns depth \(z\) only within its range \(R\); elsewhere its grid is empty, which still tells \(z \ge R\). The share \(\rho\) of returning cells selects the quantile \(b_{(\rho)}\) of the sorted monocular structure \(b\) (frozen MoGe-3) that lies at the boundary, so that structure \(\ell = \log b - \log b_{(\rho)}\) and measured depth \(x = \log(z/R)\) share the origin \(z = R\). A spatially aligned ViT-L encodes image, structure and depth-state tokens, laid out by image position, in one pass and outputs the weights of the readout. For each target patch (hollow), the softmax-weighted sum (\(\Sigma\)) in normalized inverse depth \(D = R/z\) of the structure itself (\(D^G\)), a structure ratio transported from another patch (\(D^A\)) and the extended plane of an anchor patch (\(D^B\); anchors filled) gives a predicted log depth; subtracting \(\ell\) leaves the residual \(\xi\), which is interpolated to pixels and gives the depth \(\hat{z} = R\,e^{\ell + \xi}\), kept at or above \(R\) on empty cells. Orange: our contribution; grey: inherited networks; blue: measured depth; green: monocular structure.}
\end{figure*}

Given an RGB image \(I\) on a pixel grid \(\Omega\) and active depth measurements truncated at maximum sensing range \(R\), our goal is to recover dense metric depth \(z(u)\) across the full valid scene domain \(\mathcal{V} \subset \Omega\). The sensor reports depth on a grid of cells \(c \in \mathcal{C}\), each integrating a pixel footprint \(\Pi_c \subset \Omega\); a cell returns a measurement (\(o_c = 1\)) when part of its footprint lies within range and stays empty (\(o_c = 0\)) otherwise. Unlike randomly subsampled depth completion, range-limited sensing therefore partitions \(\mathcal{V}\) into the pixels of returning cells, \(\Omega_{\mathrm{in}} = \{u \in \mathcal{V} : o_{c(u)} = 1\}\) with \(c(u)\) the cell containing \(u\), and a non-return subset \(\Omega_{\mathrm{out}} = \mathcal{V} \setminus \Omega_{\mathrm{in}}\) on which every pixel obeys the right-censoring constraint \(z(u) \ge R\). Only the returning cells carry depth values, and those values all satisfy \(z \le R\).

We formulate extrapolation in boundary-referenced coordinates that place the sensing cutoff at the origin for both metric depth and shift-resolved monocular structure, with the boundary located from sensor coverage alone (Sec. 3.1). Within this shared coordinate system, we backfill filtered sensor cells onto dense near-field blocks, estimate prior-centered inverse-depth planes over measured patches, and jointly encode appearance, depth states, and monocular structure with a spatially aligned transformer (Sec. 3.2). Unknown patches then recover depth through a relational inverse-depth readout over boundary-referenced structure, proportional structural ratios, and analytic plane extensions (Sec. 3.3), trained solely on small-scale indoor scenes via synthetic quantile truncation (Sec. 3.4).

\subsection{Boundary-Referenced Coordinates and Coverage-Quantile Matching}

Let \(u \in [0,1] \times [0,H/W]\) denote pixel coordinates normalized by the image width \(W\). Standard relative-to-metric alignment fits a global scale and offset on observed near-field locations:

\begin{equation}
\adjustbox{max width=\columnwidth}{$\displaystyle\begin{gathered}z(u)=\alpha h(u)+\beta,
\\
\log z(u)=\alpha\log h(u)+\beta,
\\
z(u)^{-1}=\alpha h(u)^{-1}+\beta,
\\
u\in\Omega_{\mathrm{in}}.\end{gathered}$}
\tag{1}
\end{equation}

Under range truncation, \(\Omega_{\mathrm{in}}\) samples only the near tail \(z \le R\). Depth-dependent drift across the boundary leaves far-field predictions unconstrained by near-field residuals alone.

We instead place the coordinate origin at the sensing boundary \(R\) by defining range-normalized log depth \(x\) and normalized inverse depth \(D\):

\begin{equation}
\adjustbox{max width=\columnwidth}{$\displaystyle\begin{gathered}x(u)=\log\frac{z(u)}{R},
\\
D(u)=e^{-x(u)}=\frac{R}{z(u)},
\\
dD(u)=-D(u)\,dx(u).\end{gathered}$}
\tag{2}
\end{equation}

The cutoff \(z = R\) maps to \(x = 0\) and \(D = 1\), separating observed near-field geometry (\(x \le 0\), \(D \ge 1\)) from truncated far-field geometry (\(x \ge 0\), \(0 < D \le 1\)). Both quantities are invariant to joint scaling \((z, R) \mapsto (cz, cR)\) for any \(c > 0\).

\textbf{Shift-resolved monocular preprocessing.} We extract dense relative structure from the frozen monocular geometry model MoGe-3 (Kong et al., 2026), which predicts a foreground mask \(\mathcal{V}_0\) and an affine-ambiguous 3D point map \(\tilde{P}(u) = (\tilde{X}(u), \tilde{Y}(u), \tilde{Z}(u))\). Following MoGe's standard pinhole focal-shift recovery (Wang et al., 2025a; Kong et al., 2026), we first resolve the optical-axis shift \(\delta_z\) before calibrating global scale. For \(\delta_z\) satisfying \(\tilde{Z}(u) + \delta_z > 0\) on \(\mathcal{V}_0\), let \(\pi_u(\delta_z) = (\tilde{X}(u), \tilde{Y}(u)) / (\tilde{Z}(u) + \delta_z)\) denote the perspective ray onto centered image coordinates \(\tilde{u}(u)\). Eliminating focal scale in closed form,

\begin{equation}
\adjustbox{max width=\columnwidth}{$\displaystyle\begin{gathered}f^\star(\delta_z)=
\frac{\sum_{u\in\mathcal V_0}\langle\pi_u(\delta_z),\tilde u(u)\rangle}
{\sum_{u\in\mathcal V_0}\|\pi_u(\delta_z)\|_2^2},
\\
\delta_z^\star=
\arg\min_{\delta_z}\sum_{u\in\mathcal V_0}
\left\|f^\star(\delta_z)\,\pi_u(\delta_z)-\tilde u(u)\right\|_2^2,\end{gathered}$}
\tag{3}
\end{equation}

and solving Eq. (3) from \(\delta_z = 0\) via Levenberg--Marquardt (Marquardt, 1963) yields shift-resolved projective depth \(b(u) = \tilde{Z}(u) + \delta_z^\star\) over \(\mathcal{V} = \{u \in \mathcal{V}_0 : b(u) > 10^{-6}\}\), leaving only an unknown multiplicative global scale relative to metric depth.

\textbf{Coverage-quantile matching.} We resolve this remaining scale without fitting to near-field depth magnitudes by exploiting the right-censoring boundary as the sensor observes it. Let \(\rho = |\Omega_{\mathrm{in}}| / |\mathcal{V}|\) denote the sensor coverage, the fraction of valid pixels that lie in returning cells. Depth-order preservation across the cutoff, \(z(u) \le R \Leftrightarrow b(u) \le b_{(\rho)}\), places the \(\rho\)-quantile of structure at the sensing range, and we reference structure to it:

\begin{equation}
\adjustbox{max width=\columnwidth}{$\displaystyle\begin{gathered}b_{(\rho)}=Q_\rho\big(\{b(u):u\in\mathcal V\}\big),
\\
\ell(u)=\log b(u)-\log b_{(\rho)}.\end{gathered}$}
\tag{4}
\end{equation}

At \(b(u) = b_{(\rho)}\), \(\ell(u) = 0\) matches \(x(u) = 0\) using an order statistic of the return pattern---which cells respond---rather than near-tail depth regression; the step has no tunable parameter and is defined for any sensor grid.

\subsection{Prior-Centered Planar Primitives and Aligned Encoding}

Global origin alignment does not remove piecewise monocular scale drift across occlusions or long-range curvature over extended surfaces. We construct dense near-field support from the low-resolution sensor grid and discretize the image into patches to propagate measured geometry.

\textbf{Sensor grid backfill and patch partition.} Active measurements arrive on a grid of \(h_g\) rows and \(w_g\) columns of cells (written \(w_g \times h_g\), width \(\times\) height, when a sensor resolution is quoted) whose footprints \(\Pi_c\) tile the image---pixel \((y, x)\) belongs to cell \((\lfloor y h_g / H \rfloor, \lfloor x w_g / W \rfloor)\)---where each cell stores the mean of the valid in-range depths (\(z \le R\)) in its footprint and remains empty otherwise (\(o_c = 0\)). The grid size is a property of the sensor and is not assumed by any step below. To suppress isolated boundary outliers, any cell with fewer than six non-empty neighbors in its \(3 \times 3\) surround (counting out-of-bounds neighbors as empty) is cleared. Rather than treating surviving cells as sparse point impulses, we apply nearest-neighbor upsampling back to \(H \times W\)---assigning every pixel the value of its cell, so each valid cell fills its footprint of \((W/w_g) \times (H/h_g)\) pixels (width \(\times\) height)---and intersect with \(\mathcal{V}\) to obtain a contiguous observed-pixel mask \(\Omega_{\mathrm{obs}} \subset \mathcal{V}\) with blockwise log-depth values \(x(u)\). Note that the coverage \(\rho\) of Eq. (4) and the non-return set \(\Omega_{\mathrm{out}}\) use the unfiltered occupancy \(o_c\), not the filtered backfill \(\Omega_{\mathrm{obs}}\): the filter protects the depth values fed to the network, whereas every returning cell counts toward the coverage.

We partition the image into a regular \(b_h \times b_w\) grid of \(14 \times 14\)-pixel patches with centers \(u_p\). Valid patches (\(\mathcal{V}\) coverage \(> 50\%\)) whose area is more than \(50\%\) covered by \(\Omega_{\mathrm{obs}}\) form the known anchor set \(\mathcal{K}\); remaining valid patches form the unknown target set \(\mathcal{U}\), with \(\mathcal{P} = \mathcal{K} \cup \mathcal{U}\). On each patch \(p \in \mathcal{P}\), we compute mean log structure \(s_p = \langle\log b\rangle_p\), boundary-centered log structure \(\ell_p = \langle\ell\rangle_p\), and the spatial log-gradient of Gaussian-smoothed inverse structure \(g_p = \langle\nabla_u\log(1/b)\rangle_p \in \mathbb{R}^2\).

\textbf{Geometry of prior-centered plane estimation.} Under pinhole projection, a 3D scene plane induces an affine field in normalized inverse depth around \(u_q\):

\begin{equation}
\adjustbox{max width=\columnwidth}{$\displaystyle\begin{gathered}D_q^{\mathrm{plane}}(u)=\theta_q^\top\varphi(u-u_q)
=\hat D_q\left[1+\gamma_q^\top(u-u_q)\right],
\qquad
\varphi(\Delta u)=\begin{bmatrix}1\\\Delta u\end{bmatrix}\in\mathbb R^3,\end{gathered}$}
\tag{5}
\end{equation}

where \(\theta_q = (\hat{D}_q, \hat{D}_q\gamma_q^\top)^\top \in \mathbb{R}^3\). Differentiating \(\log D_q^{\mathrm{plane}}(u)\) gives

\begin{equation}
\adjustbox{max width=\columnwidth}{$\displaystyle\begin{gathered}\nabla_u\log D_q^{\mathrm{plane}}(u)
=\frac{\gamma_q}{1+\gamma_q^\top(u-u_q)},
\\
\left.\nabla_u\log D_q^{\mathrm{plane}}(u)\right|_{u=u_q}=\gamma_q.\end{gathered}$}
\tag{6}
\end{equation}

Thus \(g_p\) directly estimates the local tilt vector \(\gamma_p\) from monocular structure. When near-field returns around \(q \in \mathcal{K}\) occupy a narrow or nearly collinear support, unregularized planar regression is ill-conditioned in tilt. Given a reference inverse depth \(D_q^0\), we therefore center estimation at the structural tangent prior \(\theta_q^0 = D_q^0(1, g_q^\top)^\top \in \mathbb{R}^3\) and solve the \(3 \times 3\) regularized normal system

\begin{equation}
\adjustbox{max width=\columnwidth}{$\displaystyle\begin{gathered}\theta_q=\theta_q^0+
\left(\sum_r\omega_{qr}\varphi_{qr}\varphi_{qr}^\top+\bar\omega_q\Lambda\right)^{-1}
\sum_r\omega_{qr}\left(y_r-\varphi_{qr}^\top\theta_q^0\right)\varphi_{qr},\end{gathered}$}
\tag{7}
\end{equation}

with \(\varphi_{qr} = \varphi(u_r - u_q)\), diagonal regularizer \(\Lambda = \mathrm{diag}(\lambda_0, \lambda_1, \lambda_1)\), and scale factor \(\bar{\omega}_q = \max(\sum_r \omega_{qr}, \omega_{\min})\). Where observations span two spatial dimensions, the data term determines tilt; where support degenerates, \(\theta_q\) reverts smoothly to \(\theta_q^0\).

We apply Eq. (7) at two scales for every \(q \in \mathcal{K}\): a local fit over the backfilled pixels of the surrounding \(3 \times 3\)-patch window denoises the anchor \(x_q\), and a three-step Huber IRLS fit across anchors, weighted by a coplanarity prior with residual \(e_{qr}\), gives the plane \((\hat{D}_q, \gamma_q)\) together with its fit residual \(r_q\) and support radius \(\mathrm{ext}_q\) (Appendix A.1).

\textbf{Spatially aligned multi-stream transformer.} We assemble a single token sequence for a ViT-L/14 backbone initialized from LingBot-Depth (Tan et al., 2026):

\begin{equation}
\adjustbox{max width=\columnwidth}{$\displaystyle\begin{gathered}\mathcal S=
\left[
t_{\mathrm{cls}}
\;\middle\|\;
\{t_p^{\mathrm{img}}\}_{p}
\;\middle\|\;
\{t_p^{\mathrm{val}}\}_{p\in\mathcal P}
\;\middle\|\;
\{t_p^{\mathrm{str}}\}_{p\in\mathcal P}
\right].\end{gathered}$}
\tag{8}
\end{equation}

Image, value, and structure tokens at patch \(p\) share the same two-dimensional positional embedding \(\pi_p\). Because both \(x\) and \(\log b\) reside in logarithmic depth coordinates, \(t_p^{\mathrm{val}}\) and \(t_p^{\mathrm{str}}\) share the same \(14 \times 14\) linear depth-patch projector \(P_{\mathrm{dep}}\), distinguished by modality offsets. Known patches \(q \in \mathcal{K}\) encode backfilled pixel observations \(x(u)\) at uncertainty level \(\tau_q = 0\) (measured); unknown patches \(p \in \mathcal{U}\) encode corrupted states \(x_p^\tau\) at a shared uncertainty level \(\tau_p = \tau\) (\(\tau = 1\): nothing known; Appendix A.4), a sinusoidal embedding \(\psi(\tau)\), and an unknown-set embedding, producing output value features \(h_p \in \mathbb{R}^{1024}\).

\subsection{Relational Inverse-Depth Readout and Reconstruction}

Under the forward corruption \(x_p^\tau = (1 - \tau)x_p + \tau\varepsilon_p\) with \(\varepsilon_p \sim \mathcal{N}(\mu, \sigma^2)\) and \(\tau \in [0, 1]\), an unknown patch \(q \in \mathcal{U}\) supplies a bounded provisional log-depth source

\begin{equation}
\adjustbox{max width=\columnwidth}{$\displaystyle\begin{gathered}\tilde x_q(\tau)=
\mathrm{clip}\!\left(
\frac{x_q^\tau-\tau\mu}{\max(1-\tau,\,0.05)},
\,-1.5,\,3
\right),\end{gathered}$}
\tag{9}
\end{equation}

so that \((D_q, \tau_q) = (\exp(-x_q), 0)\) for \(q \in \mathcal{K}\) and \((D_q, \tau_q) = (\exp(-\tilde{x}_q(\tau)), \tau)\) for \(q \in \mathcal{U}\).

Each target patch \(p \in \mathcal{U}\) forms its prediction from three geometric candidate families:

\begin{enumerate}
\def\labelenumi{\arabic{enumi}.}
\tightlist
\item
  \emph{Boundary-aligned structural candidate:}
\end{enumerate}

\begin{equation}
\adjustbox{max width=\columnwidth}{$\displaystyle\begin{gathered}D_p^G=e^{-\ell_p},
\\
\sigma_p^G=w_G^\top h_p+c_G.\end{gathered}$}
\tag{10}
\end{equation}

\begin{enumerate}
\def\labelenumi{\arabic{enumi}.}
\setcounter{enumi}{1}
\tightlist
\item
  \emph{Proportional structure-ratio transport} from \(q \in \mathcal{P} \setminus \{p\}\):
\end{enumerate}

\begin{equation}
\adjustbox{max width=\columnwidth}{$\displaystyle\begin{gathered}D_{p\leftarrow q}^A=D_q\,e^{-(s_p-s_q)},
\\
\sigma_{pq}^A=
\frac{T\langle\tilde q_{p,1},\tilde k_{q,1}\rangle}{\sqrt{128}}
-\alpha|s_p-s_q|-\delta\|u_p-u_q\|-\beta\tau_q,\end{gathered}$}
\tag{11}
\end{equation}

where \((\tilde{q}_{p,1}, \tilde{q}_{p,2})\) and \((\tilde{k}_{q,1}, \tilde{k}_{q,2})\) are 128-dimensional linear projections of \(h_p\) and \(h_q\).

\begin{enumerate}
\def\labelenumi{\arabic{enumi}.}
\setcounter{enumi}{2}
\tightlist
\item
  \emph{Analytic plane extension} from \(q \in \mathcal{K}\): let \(t_{pq} = 1 + \gamma_q^\top(u_p - u_q)\) and \(D_{p\leftarrow q}^B = \hat{D}_q t_{pq}\). Because \(t_{pq} = 0\) defines the projective vanishing line of \(D_q^{\mathrm{plane}}\)---near which log-depth tilt sensitivity \(\partial\log z / \partial\gamma_q = -(u_p - u_q)/t_{pq}\) diverges---we admit only candidates satisfying \(t_{pq} \ge t_{\min}\) with \(t_{\min} = 0.3\), scored by
\end{enumerate}

\begin{equation}
\adjustbox{max width=\columnwidth}{$\displaystyle\begin{gathered}\sigma_{pq}^B=
\frac{T\langle\tilde q_{p,2},\tilde k_{q,2}\rangle}{\sqrt{128}}
+c_B
-\lambda_e e_{pq}^2
-\lambda_g\|g_p-g_q\|^2
-\lambda_r r_q
-\eta\frac{\|u_p-u_q\|}{\mathrm{ext}_q}.\end{gathered}$}
\tag{12}
\end{equation}

The logit scale \(T\) and penalty parameters \((\alpha, \delta, \beta, \lambda_e, \lambda_g, \lambda_r, \eta)\) are parameterized via softplus to enforce positivity.

\textbf{Inverse-depth aggregation and dense reconstruction.} Because 3D planes are linear in \(D(u)\) rather than in \(z(u)\) or \(x(u)\), we aggregate all admitted candidates \(\{D_p^G, \{D_{p\leftarrow q}^A\}, \{D_{p\leftarrow q}^B\}\}\) linearly in normalized inverse depth under a single softmax, followed by a bounded two-layer MLP residual \(\phi(h_p)\):

\begin{equation}
\adjustbox{max width=\columnwidth}{$\displaystyle\begin{gathered}\hat x_p=
-\log\max\!\left(\sum_m a_m D_m,\,\epsilon_D\right)
+0.3\tanh\!\big(\phi(h_p)\big),
\\
a_m=\frac{e^{\sigma_m}}{\sum_j e^{\sigma_j}}.\end{gathered}$}
\tag{13}
\end{equation}

Setting patch residuals \(\xi_p = \hat{x}_p - \ell_p\) on \(\mathcal{U}\), \(\xi_p = x_p - \ell_p\) on \(\mathcal{K}\), and zero elsewhere, bilinear interpolation to pixel centers defines the residual field \(\xi(u)\). Adding \(\xi(u)\) to the high-resolution structural field \(\ell(u)\) and inverting Eq. (2) under the range-censoring bound on non-return pixels yields

\begin{equation}
\adjustbox{max width=\columnwidth}{$\displaystyle\begin{gathered}\hat x(u)=\ell(u)+\xi(u),
\qquad
\hat z(u)=
\begin{cases}
\max\!\left(R\,e^{\hat x(u)},\,R\right), & u\in\Omega_{\mathrm{out}},\\
R\,e^{\hat x(u)}, & \text{otherwise}.
\end{cases}\end{gathered}$}
\tag{14}
\end{equation}

\subsection{Scale-Invariant Training and Inference}

All inputs and candidate operators in Eqs. (4)--(13) depend only on dimensionless ratios and normalized coordinates. We train exclusively on small-scale indoor views by sampling a truncated fraction \(m \sim \mathcal{U}(0.20, 0.97)\), setting the synthetic cutoff to the ground-truth quantile \(R = Q_{1-m}(z^{\mathrm{gt}})\), adding a random global offset \(o \sim \mathcal{U}(-1.5, 1.5)\) to \(\log b\), and applying Eq. (4) with the coverage of the synthetic truncation. Unknown patch states are sampled at image-wide \(\tau \sim \mathcal{U}(0.02, 1)\) with prior parameters \((\mu, \sigma) = (0.4, 0.5)\), minimizing mean absolute log-depth error over valid far-field patches \(\mathcal{U}_{\mathrm{sup}}\):

\begin{equation}
\adjustbox{max width=\columnwidth}{$\displaystyle\begin{gathered}\mathcal L=
\frac{1}{|\mathcal U_{\mathrm{sup}}|}
\sum_{p\in\mathcal U_{\mathrm{sup}}}
\left|\hat x_p-x_p^{\mathrm{gt}}\right|.\end{gathered}$}
\tag{15}
\end{equation}

Optimization runs for 30k steps using anchor-transport candidates alone (Eqs. 11--12) before introducing the boundary candidate (Eq. 10, initialized at \(c_G = 10\), \(w_G = 0\)) for 12k joint fine-tuning steps. At inference, we set \(\tau = 1\), draw \(x_p^1 \sim \mathcal{N}(\mu, \sigma^2)\) with known anchors fixed at \(\tau_q = 0\), and evaluate Eqs. (13)--(14) in a single forward pass (Appendix A.4).

\section{Experiments}

\begin{table*}[t]
\centering
\small
\caption*{\textbf{Table 1.} \textbf{Out-of-range AbsRel at every sensor-grid resolution (mean over the five bins of Table 2).} Lower is better. Resolutions are sensor cells, width \(\times\) height; all methods see the same views and the same pooled in-range depth at each resolution.}
\begin{adjustbox}{max width=\linewidth}
\begin{tabular}{lcccc}
\toprule
Method & $116 \times 92$ & $200 \times 150$ & $256 \times 192$ & $640 \times 480$ \\
\midrule
LDCM & 0.197 & 0.187 & 0.181 & 0.170 \\
PriorDA & 0.339 & 0.331 & 0.330 & 0.421 \\
Any2Full & 0.328 & 0.327 & 0.324 & 0.281 \\
LingBot-Depth & 0.138 & 0.125 & 0.122 & 0.118 \\
LWLR & 0.276 & 0.247 & 0.235 & 0.214 \\
KNN & 0.458 & 0.456 & 0.460 & 0.476 \\
Poisson & 0.245 & 0.223 & 0.217 & 0.201 \\
Midas Touch & 0.361 & 0.351 & 0.349 & 0.348 \\
OASIS-DC & 0.173 & 0.160 & 0.157 & 0.150 \\
\midrule
\textbf{Ours} & \textbf{0.062} & \textbf{0.062} & \textbf{0.062} & \textbf{0.062} \\
\bottomrule
\end{tabular}
\end{adjustbox}
\end{table*}

\begin{table*}[t]
\centering
\small
\caption*{\textbf{Table 2.} \textbf{Out-of-range AbsRel \textbar{} median angular error of the surface normals (degrees) by beyond-range area (\% of valid pixels with \(z > 5\,\text{m}\)) at \(640 \times 480\).} The protocol is run at a bin width of 20\% here and of 10\% in Appendix B; \textbf{Mean} averages the five bins. Lower is better.}
\begin{adjustbox}{max width=\linewidth}
\begin{tabular}{lcccccc}
\toprule
Method & 0–20 & 20–40 & 40–60 & 60–80 & 80–100 & Mean \\
\midrule
LDCM & 0.202 | 38.5 & 0.160 | 23.7 & 0.140 | 16.6 & 0.145 | 16.6 & 0.205 | 19.0 & 0.170 | 22.9 \\
PriorDA & 0.414 | 67.8 & 0.433 | 61.8 & 0.436 | 57.6 & 0.413 | 54.3 & 0.411 | 54.0 & 0.421 | 59.1 \\
Any2Full & 0.206 | 33.7 & 0.244 | 31.9 & 0.290 | 35.0 & 0.314 | 37.6 & 0.351 | 43.4 & 0.281 | 36.3 \\
LingBot-Depth & 0.173 | 27.3 & 0.148 | 17.9 & 0.104 | 11.5 & 0.088 | 10.2 & 0.076 | 10.3 & 0.118 | 15.4 \\
LWLR & 0.184 | 32.0 & 0.182 | 31.8 & 0.220 | 34.0 & 0.228 | 32.8 & 0.255 | 37.3 & 0.214 | 33.6 \\
KNN & 0.399 | 75.5 & 0.472 | 76.9 & 0.494 | 78.2 & 0.510 | 78.2 & 0.506 | 76.7 & 0.476 | 77.1 \\
Poisson & 0.206 | 40.2 & 0.185 | 27.2 & 0.194 | 21.1 & 0.192 | 17.1 & 0.229 | 18.5 & 0.201 | 24.8 \\
Midas Touch & 0.393 | 48.3 & 0.356 | 36.3 & 0.378 | 27.5 & 0.314 | 22.7 & 0.299 | 20.9 & 0.348 | 31.1 \\
OASIS-DC & 0.153 | 38.1 & 0.147 | 25.3 & 0.147 | 23.5 & 0.139 | 19.8 & 0.162 | 18.8 & 0.150 | 25.1 \\
\midrule
\textbf{Ours} & \textbf{0.086} | \textbf{17.7} & \textbf{0.059} | \textbf{10.0} & \textbf{0.056} | \textbf{6.8} & \textbf{0.055} | \textbf{6.4} & \textbf{0.055} | \textbf{6.3} & \textbf{0.062} | \textbf{9.4} \\
\bottomrule
\end{tabular}
\end{adjustbox}
\end{table*}

\begin{figure*}[t]
\centering
\includegraphics[width=\linewidth,height=0.82\textheight,keepaspectratio]{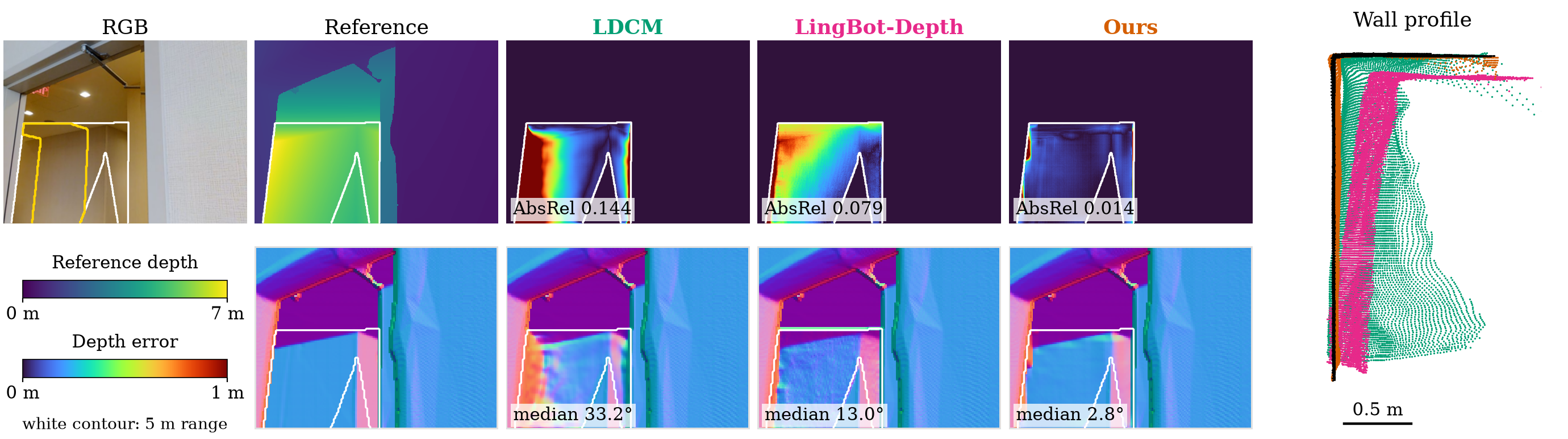}
\caption*{\textbf{Figure 2.} \textbf{Depth, surface normals and a wall profile for one view (\(640 \times 480\) sensor grid).} Top row: RGB, the reference depth, and the absolute depth error \(|\hat{z} - z|\) of LDCM, LingBot-Depth and Ours, each with its own colour scale (bottom left); bottom row: the surface normals of the reference and of the three methods. Whole maps are shown; within the sensing range every method is drawn with the sensor depth, the white contour marks the range \(R = 5\,\text{m}\), and the numbers (AbsRel, median normal angle) are computed over the beyond-range part only. Right: the wall segment outlined in yellow in the RGB image, seen along the wall in orthographic projection; beyond-range pixels only, the same pixels for every method, colours as in the column titles, reference in black. Normal errors of all ten methods are given in Appendix B.}
\end{figure*}

\subsection{Experimental Setup and Stratified Protocol}

\textbf{Small-scale training split.} Task-specific training uses only \texttt{area\_1} and \texttt{area\_3} of Stanford 2D-3D-S (Armeni et al., 2017), comprising 685 views at \(448 \times 448\) resolution from 116 camera stations (after holding out the last 10 of 126 sorted stations) with valid reference depths restricted to \(0.001 < z \le 10\,\text{m}\). Views are sampled in a \(2:1:3\) ratio across original frames, horizontal flips, and principal-point-centered crops of relative window size \(1/\zeta\) with \(\zeta \sim \mathcal{U}(1.25, 2.3)\) resized back to \(448 \times 448\). We update 102.1M parameters---comprising \(P_{\mathrm{dep}}\), transformer blocks 1--4 and 21--24, the final layer normalization, noise and modality embeddings, and readout parameters---while keeping \(P_{\mathrm{img}}\), blocks 5--20, and MoGe-3 frozen; numerical settings appear in Appendix A.

\textbf{Zero-shot range-truncated benchmark and observation interfaces.} Standard indoor completion benchmarks contain minimal geometry beyond 5 m: pooled median reference depths are 1.20 m on ARKitScenes (Baruch et al., 2021), 2.39 m on DIODE-indoor (Vasiljevic et al., 2019), and 2.65 m on iBims-1 (Koch et al., 2018), with 84th-percentile depths below 4.5 m on all three datasets. To evaluate extrapolation across deep architectural sightlines without domain overlap with Stanford training scenes, we construct an evaluation benchmark across seven multi-room buildings of Taskonomy (Zamir et al., 2018), scanned as part of Gibson (Xia et al., 2018) and chosen as described in Appendix C: \texttt{ackermanville}, \texttt{bettendorf}, \texttt{gratz}, \texttt{kingfisher}, \texttt{schoolcraft}, \texttt{seatonville}, and \texttt{seiling}. All evaluation views have resolution \(480 \times 640\) (\(H \times W\); \(28 \times 37\) patches) with principal points centered, stratified into ten 10\% decile bins (\texttt{0–10} through \texttt{90–100}) by the percentage of valid reference pixels exceeding \(R = 5\,\text{m}\) (28 views per building and bin, 1,960 views total).

\textbf{Sensor-grid resolutions and observation interfaces.} Mobile depth sensors differ widely in how many cells they report, so every method is evaluated on the same views at four sensor-grid resolutions (width \(\times\) height), each the native resolution of a depth sensor or interface in current devices: \(116 \times 92\), the SPAD array of the iPhone 15 Pro (Bonanno, 2024); \(200 \times 150\), the SPAD array of the 2020 iPad Pro (Shukri, 2021); \(256 \times 192\), the depth map that ARKit delivers to applications (Baruch et al., 2021); and \(640 \times 480\), the indirect time-of-flight sensors of the Samsung Galaxy S20+ and the Meizu 17 Pro (Fontaine, 2020; TechInsights, 2020). Appendix E lists the sensors. At each resolution the in-range reference depth (\(z(u) \le 5\,\text{m}\)) is pooled per cell exactly as in Sec. 3.2---a cell stores the mean of the valid in-range depths in its footprint and is empty when there are none---so the settings differ only in footprint size, from \(5.5 \times 5.2\) down to \(1.0 \times 1.0\) image pixels per cell (width \(\times\) height); footprints need not be square. The primary setting of the main text is \(640 \times 480\), the resolution of our images. The lower resolutions are kept in the tables to show that the method still works on coarser grids; they do not mean that the devices of Apple, Samsung or Meizu fail to deliver high-resolution depth maps (Appendix E). The complete tables for all resolutions are given in Appendix B.

Our method filters isolated cells and nearest-neighbor backfills each surviving cell across its footprint as specified in Sec. 3.2, producing contiguous near-field observations on \(\Omega_{\mathrm{obs}}\), and reads the coverage \(\rho\) of Eq. (4) from the unfiltered occupancy of the same grid; the same weights are used at every resolution. Comparison methods receive the same in-range observations formatted either as a sparse anchor map (one point per valid cell) or directly as the low-resolution depth grid, following each method's official interface.

\textbf{Comparison methods and metrics.} We evaluate nine baselines spanning four categories: (i) trained completion models PriorDA (Wang et al., 2026), LDCM (Yu et al., 2026), Any2Full (Zhou et al., 2026), and LingBot-Depth (Tan et al., 2026; sharing the same ViT-L encoder initialization as Ours); (ii) prior-alignment and output-integration methods OASIS-DC (Cho and An, 2026) and Midas Touch (Ma et al., 2026); (iii) multiscale log-Poisson reconstruction (Pérez et al., 2003; Yu et al., 2026); and (iv) local spatial regressions KNN and LWLR. Non-end-to-end alignment and reconstruction baselines use the same MoGe-3 prior (Kong et al., 2026). PromptDA (Lin et al., 2025) is reported separately (Appendix D.3, Table S44). Accuracy on valid beyond-range pixels \(\mathcal{M} = \{u : z(u) > 5\,\text{m}\}\) is evaluated by out-of-range absolute relative error (\(\mathrm{AbsRel} = |\mathcal{M}|^{-1}\sum_{u\in\mathcal{M}} |\hat{z}(u) - z(u)| / z(u)\)), complemented in Sec. 4.4 by signed relative error \(|\mathcal{M}|^{-1}\sum_{u\in\mathcal{M}} (\hat{z}(u) - z(u)) / z(u)\), underestimated pixel fraction, and median prediction-to-reference ratio. Scores are given per bin of the beyond-range share and as the unweighted mean over the bins.

\subsection{Performance Across Sensor Resolutions}

The per-decile, per-building and directional tables for every resolution are in Appendix B. Relative to the strongest baseline at each resolution, Ours lowers the error by 54.6\%, 50.5\%, 49.5\% and 47.2\%. Ours is the most accurate method at every resolution and is essentially unaffected by it (0.062 at \(116 \times 92\), 0.062 at \(640 \times 480\)), since neither the coverage quantile of Eq. (4) nor the backfilled near-field blocks assume a grid size, and the same weights are used throughout. Most baselines improve as the grid becomes denser (LingBot-Depth from 0.138 to 0.118, OASIS-DC from 0.173 to 0.150), whereas PriorDA and KNN deteriorate. Even at \(640 \times 480\), where every in-range pixel is observed, the strongest baseline (LingBot-Depth) remains at 0.118, 1.9 times the error of Ours: sampling the near field more densely does not supply what is missing beyond the range. Sections 4.3--4.4 detail the primary \(640 \times 480\) setting.

\subsection{Performance Across Truncation Regimes}

Averaged over the five bins (Table 2), Ours achieves 0.062 AbsRel, lowering error by 47.2\% relative to the strongest competing system, LingBot-Depth (0.118), and by 58.4\% relative to OASIS-DC (0.150). Ours ranks first in every bin, in depth error and in the error of the surface normals alike (9.4° against 15.4° for LingBot-Depth).

As the beyond-range region expands from \texttt{20–40} to \texttt{80–100}, methods anchored by near-field least-squares or spatial propagation degrade: LDCM rises from 0.160 to 0.205, Any2Full from 0.244 to 0.351, Poisson from 0.185 to 0.229, and LWLR from 0.182 to 0.255. Ours shows no such trend (0.059 in \texttt{20–40}, 0.055 in \texttt{80–100}). Because LingBot-Depth shares the same ViT-L initialization and alignment baselines use the same MoGe-3 prior, these gains reflect our boundary-referenced formulation rather than backbone capacity. The network, bound and coverage alignment contribute 26.4\%, 43.4\% and 30.2\% (Appendix D.4).

\textbf{Buildings.} Ours has the lowest error on each of the seven buildings (Appendix B.4, Table S21), from 0.028 on \texttt{schoolcraft} to 0.102 on \texttt{gratz}: the model transfers from the 685 small-room training views to buildings of a different scale.

\subsection{Error Directionality and Far-Field Bias}

To examine whether out-of-range errors reflect random variance or systematic scale compression, Table 3 pools every beyond-range pixel of all 1,960 views at \(640 \times 480\)---279 million pixels, each counted once---and reports, next to the pooled AbsRel, the signed relative error \((\hat{z}-z)/z\), the fraction of pixels underestimated (\(\hat{z} < z\)), and the median prediction-to-reference ratio.

\begin{table*}[t]
\centering
\small
\caption*{\textbf{Table 3.} \textbf{Direction of the out-of-range error at \(640 \times 480\), all beyond-range pixels pooled.} }
\begin{adjustbox}{max width=\linewidth}
\begin{tabular}{lcccc}
\toprule
Method & AbsRel & Signed Rel & Underest. Pixels & Median $\hat{z}/z$ \\
\midrule
LDCM & 0.206 & −0.189 & 80.7\% & 0.909 \\
PriorDA & 0.421 & −0.421 & 100.0\% & 0.582 \\
Any2Full & 0.330 & −0.296 & 98.1\% & 0.707 \\
LingBot-Depth & 0.126 & −0.115 & 81.0\% & 0.958 \\
LWLR & 0.243 & −0.227 & 83.1\% & 0.862 \\
KNN & 0.528 & −0.257 & 92.7\% & 0.611 \\
Poisson & 0.226 & −0.216 & 91.8\% & 0.836 \\
Midas Touch & 0.359 & −0.072 & 62.2\% & 0.958 \\
OASIS-DC & 0.175 & −0.161 & 83.6\% & 0.918 \\
\midrule
\textbf{Ours} & 0.079 & +0.011 & 40.8\% & 1.005 \\
\bottomrule
\end{tabular}
\end{adjustbox}
\end{table*}

Every baseline except Midas Touch underestimates between 80.7\% and 100.0\% of all beyond-range pixels, with median depth ratios of 0.582--0.958, and their signed errors nearly equal their AbsRel (−0.115 against 0.126 for LingBot-Depth, −0.161 against 0.175 for OASIS-DC, −0.189 against 0.206 for LDCM): the far-field error of these methods is almost entirely a one-sided inward bias. Midas Touch is the exception (62.2\% underestimated, signed error −0.072), but its AbsRel is 0.359: errors of both signs cancel in the mean without improving pointwise accuracy. Ours has a signed relative error of +0.011, underestimates 40.8\% of the pixels, and has a median \(\hat{z}/z\) ratio of 1.005. Grouped by distance \(z/R\), Ours has the lowest AbsRel and the lowest tail error in every group at every resolution (Appendix D.1, Tables S36--S43).

\subsection{Other Datasets}

To test the method on other data and at other ranges, we apply the protocol to DIODE indoor (Vasiljevic et al., 2019), iBims-1 (Koch et al., 2018) and Tanks and Temples Meetingroom (Knapitsch et al., 2017), setting the range per image so that every image supplies one case to each decile (28 images per set; Appendix C). At \(640 \times 480\), the out-of-range AbsRel (mean over the bins) of Ours is 0.027 on DIODE, 0.025 on iBims-1 and 0.051 on Meetingroom, against 0.130, 0.054 and 0.106 for the best baseline of each set (OASIS-DC, OASIS-DC and LingBot-Depth). Averaged over the three sets it is 0.034, against 0.100 for LingBot-Depth and 0.121 for OASIS-DC, and it stays between 0.034 and 0.037 across the four sensor grids. On ARKitScenes (Baruch et al., 2021), a very short-range set that we report separately, all errors are small and Ours remains the lowest (0.014 against 0.022 for OASIS-DC). The tables for all methods and resolutions are in Appendix C.4b; Table S34 holds the values quoted here.

\section{Discussion and Conclusion}

Range-limited depth extrapolation differs structurally from sparse depth completion: observations are confined to \(z \le R\), and absent returns impose the bound \(z \ge R\) on contiguous far-field regions. Matching the sensor coverage to a quantile of shift-resolved monocular structure aligns structural and metric coordinates at the sensing boundary from the sensor grid alone, and a spatially aligned transformer with a relational inverse-depth readout transfers near-field ratios and planes beyond it. Trained on small rooms only, the single-pass predictor is nearly unbiased in the far field (pooled median ratio 1.005) and lowers out-of-range AbsRel by 47.2\%--54.6\% relative to the strongest baseline across seven buildings and the sensor resolutions tested.

Our formulation also clarifies four practical boundaries of the present study. First, the study concerns depth beyond the sensing range only. Within the range the sensor already measures depth: we do not evaluate in-range accuracy, and the output is not constrained to reproduce the returned values, so an application takes in-range depth from the sensor, or from any completion method, and ours beyond it. On current devices the depth delivered within the range is already as dense as the image (Appendix E), which leaves nothing to estimate there. Second, coverage-quantile matching (Eq. 4) and the lower bound (Eq. 14) assume that empty cells within the foreground mask \(\mathcal{V}\) arise from range truncation (\(z \ge R\)). On physical mobile sensors, specular surfaces, glass panes, dark absorptive materials, and grazing incidence can also suppress returns at \(z < R\); such dropouts lower the measured coverage and shift the matched quantile. Third, our benchmark truncates noiseless reference geometry along optical-axis depth \(z \le R\), whereas time-of-flight hardware gates radial distance \(\|P\|_2\) and exhibits photon and multipath noise near maximum range. Fourth, while relational transport corrects piecewise drift and long-range planar curvature, severe depth-order reversals in the monocular prior around \(z = R\) cannot be repaired by a single boundary level.

\section*{LLM Usage Statement}
We used GPT-6 Astra to assist with retrieving and organizing related work. We used Fable 5.2 to improve the conciseness of portions of the manuscript, organize transitions, and occasionally assist with translation. In addition, some figures in the paper were generated using Claude Code (Anthropic, 2026) based on experimental data produced by the authors. We reviewed and verified all AI-assisted outputs and take responsibility for the final content of this work.

\section*{References}
{\small\setlength{\parskip}{3pt}
\bibentry \textbf{Jan Ackermann, Jonas Kulhanek, Shengqu Cai, Haofei Xu, Marc Pollefeys, Gordon Wetzstein, Leonidas Guibas, and Songyou Peng (2025).} CL-Splats: Continual learning of Gaussian splatting with local optimization. \emph{arXiv:2506.21117}.
\bibentry \textbf{Anthropic (2026).} Claude Code. https://docs.anthropic.com/en/docs/claude-code/.
\bibentry \textbf{Apple (2020).} Apple unveils new iPad Pro with breakthrough LiDAR Scanner and brings trackpad support to iPadOS. Press release, 18 March 2020.
\bibentry \textbf{Apple (2021).} ARKitScenes: Depth upsampling. Dataset documentation.
\bibentry \textbf{Apple (2022).} Discover advancements in iOS camera capture: Depth, focus, and multitasking. In \emph{Worldwide Developers Conference (WWDC22)}.
\bibentry \textbf{Apple (2026).} Capturing depth using the LiDAR camera. Apple Developer Documentation, AVFoundation; accessed 16 November 2026.
\bibentry \textbf{Iro Armeni, Sasha Sax, Amir R. Zamir, and Silvio Savarese (2017).} Joint 2D-3D-semantic data for indoor scene understanding. \emph{arXiv:1702.01105}.
\bibentry \textbf{Gilad Baruch, Zhuoyuan Chen, Afshin Dehghan, Tal Dimry, Yuri Feigin, Peter Fu, Thomas Gebauer, Brandon Joffe, Daniel Kurz, Arik Schwartz, and Elad Shulman (2021).} ARKitScenes: A diverse real-world dataset for 3D indoor scene understanding using mobile RGB-D data. In \emph{NeurIPS Datasets and Benchmarks}.
\bibentry \textbf{Shariq Farooq Bhat, Reiner Birkl, Diana Wofk, Peter Wonka, and Matthias Müller (2023).} ZoeDepth: Zero-shot transfer by combining relative and metric depth. \emph{arXiv:2302.12288}.
\bibentry \textbf{Peter L. Bonanno (2024).} Physical and cost comparison of smartphone laser autofocus solutions. In \emph{International SPAD Sensor Workshop}.
\bibentry \textbf{Yuhang Cao, Haojun Yan, and Danya Yao (2025).} OMeGa: Joint optimization of explicit meshes and Gaussian splats for robust scene-level surface reconstruction. \emph{arXiv:2509.24308}.
\bibentry \textbf{Weifeng Chen, Donglai Xiang, and Jia Deng (2017).} Surface normals in the wild. In \emph{ICCV}.
\bibentry \textbf{Gunjan Chhablani, Xiaomeng Ye, Muhammad Zubair Irshad, and Zsolt Kira (2025).} EmbodiedSplat: Personalized real-to-sim-to-real navigation with Gaussian splats from a mobile device. \emph{arXiv:2509.17430}.
\bibentry \textbf{Jaehyeon Cho and Jhonghyun An (2026).} OASIS-DC: Generalizable depth completion via output-level alignment of sparse-integrated monocular pseudo depth. In \emph{ICRA}.
\bibentry \textbf{Mingyu Dong, Chong Xia, Mingyuan Jia, Weichen Lyu, Long Xu, Zheng Zhu, and Yueqi Duan (2026).} ReplicateAnyScene: Zero-shot video-to-3D composition via textual-visual-spatial alignment. \emph{arXiv:2604.10789}.
\bibentry \textbf{Samsung Electronics (2020).} ISOCELL Vizion 33D: ToF sensor specifications. Product page.
\bibentry \textbf{Ahmet Bahaddin Ersoz and Frédéric Bosché (2026).} A comparative study of mobile device and terrestrial laser scanning-based Scan-to-BIM workflows. In \emph{Proc. 43rd ISARC}.
\bibentry \textbf{Rizhao Fan, Tianfang Ma, Zhigen Li, Ning An, and Jian Cheng (2025).} Region-aware depth scale adaptation with sparse measurements. \emph{arXiv:2507.14879}.
\bibentry \textbf{Ray Fontaine (2020).} STMicroelectronics displaces Sony ToF in Galaxy Note series. \emph{TechInsights Image Sensor TechStream Blog}, 11 October 2020.
\bibentry \textbf{Seungoh Han, Jaehoon Jang, Hyunsu Kim, Jaeheung Surh, Junhyung Kwak, Hyowon Ha, and Kyungdon Joo (2025).} LighthouseGS: Indoor structure-aware 3D Gaussian splatting for panorama-style mobile captures. \emph{arXiv:2507.06109}.
\bibentry \textbf{Zhening Huang, Xiaoyang Wu, Fangcheng Zhong, Hengshuang Zhao, Matthias Nießner, and Joan Lasenby (2025).} LiteReality: Graphics-ready 3D scene reconstruction from RGB-D scans. \emph{arXiv:2507.02861}.
\bibentry \textbf{Zhening Huang, Yueyan Li, Johnathan Chiu, Xiaoyang Lyu, Matt Zhou, Yuxin Yao, Joan Lasenby, and Shangzhe Wu (2026).} LiteReality-Agent: An agentic system for interactable 3D indoor scene reconstruction. \emph{arXiv:2610.01863}.
\bibentry \textbf{Nikhil Keetha, Norman Müller, Johannes Schönberger, Lorenzo Porzi, Yuchen Zhang, Tobias Fischer, Arno Knapitsch, Duncan Zauss, Ethan Weber, Nelson Antunes, Jonathon Luiten, Manuel Lopez-Antequera, Samuel Rota Bulò, Christian Richardt, Deva Ramanan, Sebastian Scherer, and Peter Kontschieder (2025).} MapAnything: Universal feed-forward metric 3D reconstruction. \emph{arXiv:2509.13414}.
\bibentry \textbf{Seok Joon Kim, Dinh Duc Cao, Federica Spinola, Se Jin Lee, and Kyu Sung Cho (2026).} RoomRecon: High-quality textured room layout reconstruction on mobile devices. \emph{arXiv:2604.19025}.
\bibentry \textbf{Arno Knapitsch, Jaesik Park, Qian-Yi Zhou, and Vladlen Koltun (2017).} Tanks and Temples: Benchmarking large-scale scene reconstruction. \emph{ACM TOG}, 36(4).
\bibentry \textbf{Tobias Koch, Lukas Liebel, Friedrich Fraundorfer, and Marco Körner (2018).} Evaluation of CNN-based single-image depth estimation methods. In \emph{ECCV Workshops}.
\bibentry \textbf{Lingyu Kong, Ruicheng Li, Ruicheng Wang, Sicheng Xu, Chengtang Yao, Jianfeng Xiang, and Jiaolong Yang (2026).} MoGe-3: Fine-detail monocular geometry estimation with self-guided sparse volumetric refinement. \emph{arXiv:2607.17967}.
\bibentry \textbf{Gwanhyeong Koo, Hyunsu Kim, Youngji Kim, Taejae Lee, Siwoo Lim, Sunjae Yoon, Suyong Yeon, and Chang D. Yoo (2026).} InSpace: Structure-aware 3D indoor scene generation from a single 360° image. \emph{arXiv:2607.03990}.
\bibentry \textbf{Zitong Lan, Yiwei Tang, Yuhan Wang, Haowen Lai, Yiduo Hao, and Mingmin Zhao (2025).} Building audio-visual digital twins with smartphones. \emph{arXiv:2512.10778}.
\bibentry \textbf{Wenbo Li, Yan Xu, Mingde Yao, Fengjie Liang, Jiankai Sun, Menglu Wang, Guofeng Zhang, Linjiang Huang, and Hongsheng Li (2025).} NopeRoomGS: Indoor 3D Gaussian splatting optimization without camera pose input. In \emph{NeurIPS}.
\bibentry \textbf{Haotong Lin, Sida Peng, Jingxiao Chen, Songyou Peng, Jiaming Sun, Minghuan Liu, Hujun Bao, Jiashi Feng, Xiaowei Zhou, and Bingyi Kang (2025).} Prompting Depth Anything for 4K resolution accurate metric depth estimation. In \emph{CVPR}.
\bibentry \textbf{Chin-Yang Lin, Cheng Sun, Fu-En Yang, Min-Hung Chen, Yen-Yu Lin, and Yu-Lun Liu (2025).} LongSplat: Robust unposed 3D Gaussian splatting for casual long videos. \emph{arXiv:2508.14041}.
\bibentry \textbf{Yuzheng Liu, Siyan Dong, Shuzhe Wang, Yingda Yin, Yanchao Yang, Qingnan Fan, and Baoquan Chen (2024).} SLAM3R: Real-time dense scene reconstruction from monocular RGB videos. \emph{arXiv:2412.09401}.
\bibentry \textbf{Yu Ma, Zizhan Guo, Zuyi Xiong, Haoran Zhang, Yi Feng, Hongbo Zhao, Hanli Wang, and Rui Fan (2026).} The Midas Touch for Metric Depth. In \emph{CVPR}, pp.~5804--5813.
\bibentry \textbf{Yongsen Mao, Junhao Zhong, Chuan Fang, Jia Zheng, Rui Tang, Hao Zhu, Ping Tan, and Zihan Zhou (2025).} SpatialLM: Training large language models for structured indoor modeling. \emph{arXiv:2506.07491}.
\bibentry \textbf{Donald W. Marquardt (1963).} An algorithm for least-squares estimation of nonlinear parameters. \emph{J. SIAM}, 11(2):431--441.
\bibentry \textbf{Rémi Marsal, Alexandre Chapoutot, Philippe Xu, and David Filliat (2024).} A simple yet effective test-time adaptation for zero-shot monocular metric depth estimation. \emph{arXiv:2412.14103}.
\bibentry \textbf{Juan Diego Castaño Molina and Borja García de Soto (2026).} Pano2BIM: A geometry-constrained vision-language agent for as-built BIM generation from a floor plan and a single 360° image. \emph{arXiv:2611.00097}.
\bibentry \textbf{Patrick Pérez, Michel Gangnet, and Andrew Blake (2003).} Poisson image editing. \emph{ACM TOG}, 22(3):313--318.
\bibentry \textbf{René Ranftl, Katrin Lasinger, David Hafner, Konrad Schindler, and Vladlen Koltun (2022).} Towards robust monocular depth estimation: Mixing datasets for zero-shot cross-dataset transfer. \emph{IEEE TPAMI}, 44(3):1623--1637.
\bibentry \textbf{Xuqian Ren, Matias Turkulainen, Jiepeng Wang, Otto Seiskari, Iaroslav Melekhov, Juho Kannala, and Esa Rahtu (2024).} AGS-Mesh: Adaptive Gaussian splatting and meshing with geometric priors for indoor room reconstruction using smartphones. \emph{arXiv:2411.19271}.
\bibentry \textbf{Cong Ruan, Yuesong Wang, Tao Guan, Bin Zhang, and Lili Ju (2025).} IndoorGS: Geometric cues guided Gaussian splatting for indoor scene reconstruction. In \emph{CVPR}.
\bibentry \textbf{Katharina Schmid, Nicolas von Lützow, Jozef Hladký, Angela Dai, and Matthias Nießner (2026).} GenRecon: Bridging generative priors for multi-view 3D scene reconstruction. \emph{arXiv:2605.23888}.
\bibentry \textbf{Thomas Schöps, Johannes L. Schönberger, Silvano Galliani, Torsten Sattler, Konrad Schindler, Marc Pollefeys, and Andreas Geiger (2017).} A multi-view stereo benchmark with high-resolution images and multi-camera videos. In \emph{CVPR}.
\bibentry \textbf{Ziad Shukri (2021).} The state-of-the-art of CMOS image sensors. In \emph{International Image Sensor Workshop}.
\bibentry \textbf{Yawar Siddiqui, Duncan Frost, Samir Aroudj, Armen Avetisyan, Henry Howard-Jenkins, Daniel DeTone, Pierre Moulon, Qirui Wu, Zhengqin Li, Julian Straub, Richard Newcombe, and Jakob Engel (2026).} ShapeR: Robust conditional 3D shape generation from casual captures. \emph{arXiv:2601.11514}.
\bibentry \textbf{Nathan Silberman, Derek Hoiem, Pushmeet Kohli, and Rob Fergus (2012).} Indoor segmentation and support inference from RGBD images. In \emph{ECCV}.
\bibentry \textbf{Bin Tan, Changjiang Sun, Xiage Qin, Hanat Adai, Zelin Fu, Tianxiang Zhou, Han Zhang, Yinghao Xu, Xing Zhu, Yujun Shen, and Nan Xue (2026).} Masked Depth Modeling for Spatial Perception. \emph{arXiv:2601.17895}.
\bibentry \textbf{TechInsights (2020).} Samsung S5K33D ToF sensor: Device Essentials Plus. Report DEP-2008-801.
\bibentry \textbf{Matias Turkulainen, Xuqian Ren, Iaroslav Melekhov, Otto Seiskari, Esa Rahtu, and Juho Kannala (2024).} DN-Splatter: Depth and normal priors for Gaussian splatting and meshing. \emph{arXiv:2403.17822}.
\bibentry \textbf{Igor Vasiljevic, Nick Kolkin, Shanyi Zhang, Ruotian Luo, Haochen Wang, Falcon Z. Dai, Andrea F. Daniele, Mohammadreza Mostajabi, Steven Basart, Matthew R. Walter, and Gregory Shakhnarovich (2019).} DIODE: A dense indoor and outdoor depth dataset. \emph{arXiv:1908.00463}.
\bibentry \textbf{Boyu Wang and Borja García de Soto (2026).} Agent2BIM: A systematic evaluation of reality-capture configurations and prior models for as-built modeling. \emph{arXiv:2611.10644}.
\bibentry \textbf{Qianqian Wang, Yifei Zhang, Aleksander Holynski, Alexei A. Efros, and Angjoo Kanazawa (2025).} Continuous 3D perception model with persistent state. \emph{arXiv:2501.12387}.
\bibentry \textbf{Wenjia Wang, Liang Pan, Huaijin Pi, Yuke Lou, Xuqian Ren, Yifan Wu, Zhouyingcheng Liao, Lei Yang, Rishabh Dabral, Christian Theobalt, and Taku Komura (2026).} EmbodMocap: In-the-wild 4D human-scene reconstruction for embodied agents. \emph{arXiv:2602.23205}.
\bibentry \textbf{Ruicheng Wang, Sicheng Xu, Cassie Dai, Jianfeng Xiang, Yu Deng, Xin Tong, and Jiaolong Yang (2025a).} MoGe: Unlocking accurate monocular geometry estimation for open-domain images with optimal training supervision. In \emph{CVPR}.
\bibentry \textbf{Ruicheng Wang, Sicheng Xu, Yue Dong, Yu Deng, Jianfeng Xiang, Zelong Lv, Guangzhong Sun, Xin Tong, and Jiaolong Yang (2025b).} MoGe-2: Accurate monocular geometry with metric scale and sharp details. \emph{arXiv:2507.02546}.
\bibentry \textbf{Zehan Wang, Siyu Chen, Lihe Yang, Jialei Wang, Ziang Zhang, Hengshuang Zhao, and Zhou Zhao (2026).} Depth Anything with Any Prior (PriorDA). In \emph{ICLR}.
\bibentry \textbf{Ethan Weber, Norman Müller, Yash Kant, Vasu Agrawal, Michael Zollhöfer, Angjoo Kanazawa, and Christian Richardt (2025).} Fillerbuster: Unified generative scene completion model for casual captures. \emph{arXiv:2502.05175}.
\bibentry \textbf{Hongchi Xia, Chih-Hao Lin, Hao-Yu Hsu, Quentin Leboutet, Katelyn Gao, Michael Paulitsch, Benjamin Ummenhofer, and Shenlong Wang (2025).} HoloScene: Simulation-ready interactive 3D worlds from a single video. \emph{arXiv:2510.05560}.
\bibentry \textbf{Chong Xia, Kai Zhu, Zizhuo Wang, Fangfu Liu, Zhizheng Zhang, and Yueqi Duan (2026).} SimRecon: SimReady compositional scene reconstruction from real videos. \emph{arXiv:2603.02133}.
\bibentry \textbf{Fei Xia, Amir R. Zamir, Zhiyang He, Alexander Sax, Jitendra Malik, and Silvio Savarese (2018).} Gibson Env: Real-world perception for embodied agents. In \emph{CVPR}.
\bibentry \textbf{Lihe Yang, Bingyi Kang, Zilong Huang, Xiaogang Xu, Jiashi Feng, and Hengshuang Zhao (2024a).} Depth Anything: Unleashing the power of large-scale unlabeled data. In \emph{CVPR}.
\bibentry \textbf{Lihe Yang, Bingyi Kang, Zilong Huang, Zhen Zhao, Xiaogang Xu, Jiashi Feng, and Hengshuang Zhao (2024b).} Depth Anything V2. In \emph{NeurIPS}.
\bibentry \textbf{Steven Yang, Xiaoyu Tian, Kshitij Goel, and Wennie Tabib (2026).} Zero-shot metric depth estimation via monocular visual-inertial rescaling for autonomous aerial navigation. In \emph{ICRA}.
\bibentry \textbf{Chandan Yeshwanth, Yueh-Cheng Liu, Matthias Nießner, and Angela Dai (2023).} ScanNet++: A high-fidelity dataset of 3D indoor scenes. In \emph{ICCV}.
\bibentry \textbf{Wei Yin, Chi Zhang, Hao Chen, Zhipeng Cai, Gang Yu, Kaixuan Wang, Xiaozhi Chen, and Chunhua Shen (2023).} Metric3D: Towards zero-shot metric 3D prediction from a single image. In \emph{ICCV}.
\bibentry \textbf{Zhu Yu, Zhengyi Zhao, Runmin Zhang, Lingteng Qiu, Kejie Qiu, Yisheng He, Siyu Zhu, Zilong Dong, Si-Yuan Cao, and Hui-Liang Shen (2026).} Large Depth Completion Model from Sparse Observations (LDCM). In \emph{ICLR}.
\bibentry \textbf{Amir R. Zamir, Alexander Sax, William Shen, Leonidas Guibas, Jitendra Malik, and Silvio Savarese (2018).} Taskonomy: Disentangling task transfer learning. In \emph{CVPR}.
\bibentry \textbf{Xiang Zhang, Sohyun Yoo, Hongrui Wu, Chuan Li, Jianwen Xie, and Zhuowen Tu (2026).} PixARMesh: Autoregressive mesh-native single-view scene reconstruction. \emph{arXiv:2603.05888}.
\bibentry \textbf{Zhiyuan Zhou, Ruofeng Liu, Taichi Liu, Weijian Zuo, Shanshan Wang, Zhiqing Hong, and Desheng Zhang (2026).} Any to Full: Prompting Depth Anything for depth completion in one stage. \emph{arXiv:2603.05711}.
\bibentry \textbf{Yiming Zuo and Jia Deng (2024).} OGNI-DC: Robust depth completion with optimization-guided neural iterations. In \emph{ECCV}, pp.~78--95.
\bibentry \textbf{Yiming Zuo, Willow Yang, Zeyu Ma, and Jia Deng (2025).} OMNI-DC: Highly robust depth completion with multiresolution depth integration. In \emph{ICCV}, pp.~9287--9297.
\par}

\onecolumn
\appendix
\begin{center}{\Large\bfseries Appendix}\end{center}

\section{Numerical and Implementation Details}

\textbf{A.1. Structural preprocessing and shift recovery.}\\
For MoGe-3 inference, the input image is bilinearly resized with anti-aliasing to a budget of 1,200 tokens and ImageNet-normalized. We take raw encoder--neck point predictions \((c_x, c_y, c_z)\) and mask logits without invoking the refinement or metric-scale heads, forming \(\tilde{Z} = \exp(c_z)\), \(\tilde{P} = (c_x\tilde{Z}, c_y\tilde{Z}, \tilde{Z})\), and foreground mask \(\mathcal{V}_0\) at sigmoid threshold \(0.5\) after bilinear upsampling to \(H \times W\). Following MoGe's \texttt{solve\_optimal\_focal\_shift} routine (Wang et al., 2025a), Eq. (3) is solved on a \(64 \times 64\) nearest-neighbor subsample of \(\mathcal{V}_0\) from initial value \(\delta_z = 0\) with function tolerance \(10^{-3}\).

\textbf{Coverage quantile.} A cell counts as returning when its pooled value exceeds \(10^{-4}\) (unfiltered occupancy); \(\rho\) is the fraction of the pixels of \(\mathcal{V}\) that lie in returning cells, under the same floor-index footprint map as the pooling, and \(b_{(\rho)}\) is the element of rank \(\mathrm{round}(\rho\,(|\mathcal{V}|-1))\) among the sorted structure values over \(\mathcal{V}\). To compute \(g_p\), masked inverse structure \(1/b\) is convolved with a separable Gaussian kernel \(G_\sigma\) (\(\sigma = W/200\), radius \(\lfloor 3\sigma \rfloor\), replicate padding) and normalized by \(G_\sigma * \mathbf{1}_{\mathcal{V}}\) to obtain \(\tilde{q}(u)\). Centered finite differences with step \(\delta = \max(2, \mathrm{round}(W/160))\) define \(W\,[\tilde{q}(u + \delta e_k) - \tilde{q}(u - \delta e_k)] / (2\delta\,\tilde{q}(u))\), averaged over valid pixels in patch \(p\).

\textbf{Plane estimation at two scales.} Eq. (7) is applied at two scales for every \(q \in \mathcal{K}\):

\begin{enumerate}
\def\labelenumi{\arabic{enumi}.}
\tightlist
\item
  \emph{Local anchor denoising.} Over backfilled pixels \(i \in \Omega_{\mathrm{obs}}\) within the \(3 \times 3\)-patch (\(42 \times 42\)-pixel) window around \(q\), we set \(y_i = \exp(-x(u_i))\), \(D_q^0 = \exp(-\bar{x}_q)\) from the window mean \(\bar{x}_q\), \(\Lambda = \mathrm{diag}(10^{-6}, 5\times 10^{-5}, 5\times 10^{-5})\), and structure-similarity weights \(\omega_{qi} = \exp(-(\log b_i - \bar{s}_q)^2/\sigma_s^2)\) with \(\sigma_s = 0.1\). Evaluating the center component gives the denoised log-depth anchor \(x_q = -\log \theta_{q,1}\) (retaining \(\bar{x}_q\) if \(\sum_i \omega_{qi} \le 300\)---roughly one-sixth of the \(1,764\)-pixel window---or \(\theta_{q,1} \notin (0.2D_q^0, 5D_q^0)\)).
\item
  \emph{Multi-anchor coplanar IRLS.} Across anchors \(q, r \in \mathcal{K}\), let \(\Delta_{qr} = u_q - u_r\) and \(\Delta s_{qr} = s_q - s_r\). First-order Taylor agreement with Eq. (6) defines the bidirectional coplanarity residual and prior weight:
\end{enumerate}

\begin{equation}
e_{qr}^2=
\left[e^{-\Delta s_{qr}}-\left(1+g_r^\top\Delta_{qr}\right)\right]^2
+\left[e^{\Delta s_{qr}}-\left(1-g_q^\top\Delta_{qr}\right)\right]^2,
\qquad
w_{qr}=\exp\!\left(-\frac{e_{qr}^2}{2\sigma_e^2}-\frac{\|g_q-g_r\|^2}{2\sigma_g^2}\right),
\tag{A.1}
\end{equation}

with \((\sigma_e, \sigma_g) = (0.03, 0.5)\). Setting \(y_r = \exp(-x_r)\), \(D_q^0 = \exp(-x_q)\), \(\Lambda = \mathrm{diag}(10^{-6}, 10^{-4}, 10^{-4})\), and \(\omega_{qr}^{(0)} = w_{qr}\), we run three Huber iteratively reweighted least-squares steps of Eq. (7) using relative residuals:

\begin{equation}
\epsilon_{qr}=\frac{|y_r-\varphi_{qr}^\top\theta_q|}{y_r},
\qquad
\omega_{qr}\leftarrow w_{qr}\frac{\kappa}{\max(\epsilon_{qr},\kappa)},
\qquad \kappa=0.01.
\tag{A.2}
\end{equation}

Accepted fits (\(\theta_{q,1} \in (0.5D_q^0, 2D_q^0)\), reverting to \(\theta_q^0\) otherwise) define \((\hat{D}_q, \gamma_q)\) together with the weighted fit residual \(r_q = (\sum_r w_{qr}\min(\epsilon_{qr}, 0.2)) / \sum_r w_{qr}\) and support radius \(\mathrm{ext}_q = (\sum_r w_{qr}\|u_r - u_q\|^2 / \sum_r w_{qr})^{1/2}\).

\textbf{A.2. Sensor grid backfill, patch discretization, and token embeddings.}\\
Active observations are pooled on the \(w_g \times h_g\) (width \(\times\) height) sensor grid of the evaluated resolution (Sec. 4.1), mapping pixel \((y, x)\) to cell \((\lfloor y h_g / H \rfloor, \lfloor x w_g / W \rfloor)\) and averaging valid reference pixels with \(z \le R\). Cells with fewer than six non-empty neighbors among their eight \(3 \times 3\) neighbors are emptied. Surviving cells are nearest-neighbor upsampled back to \(H \times W\) using the same floor-index mapping so each valid cell fills its footprint, then intersected with \(\mathcal{V}\) to form \(\Omega_{\mathrm{obs}}\). Comparison methods receive either sparse per-cell impulses or the raw pooled grid according to their official implementations.

Given target token budget \(n\) (\(n = 1024\) at evaluation, yielding \(b_h \times b_w = 28 \times 37\); \(n \sim \mathcal{U}\{600, \dots, 900\}\) during training), grid dimensions are \(b_h = \mathrm{round}(\sqrt{n H/W})\) and \(b_w = \mathrm{round}(\sqrt{n W/H})\), defining a \(14 b_h \times 14 b_w\) lattice via floor-indexed nearest-neighbor resampling. In the ViT-L/14 backbone (24 blocks, width 1024, 16 heads), pretrained \(37 \times 37\) positional embeddings are bicubically interpolated to \(b_h \times b_w\) with scale factors \(((b_h+0.1)/37, (b_w+0.1)/37)\). Pixel maps for the value and structure streams are nearest-neighbor resampled to \(14 b_h \times 14 b_w\): the value map stores backfilled \(x(u)\) at pixels in \(\Omega_{\mathrm{obs}}\) outside \(\mathcal{U}\), patch-constant \(x_p^\tau\) across \(\mathcal{U}\), and \(0\) elsewhere (retained value tokens comprise all \(p \in \mathcal{U}\) plus patches outside \(\mathcal{U}\) containing at least one pixel in \(\Omega_{\mathrm{obs}}\)); the structure map stores \(\log b(u)\) on \(\mathcal{V}\) and \(0\) elsewhere (retaining patches containing at least one pixel in \(\mathcal{V}\)). Token embeddings are formed as

\begin{equation*}
\begin{aligned}
t_p^{\mathrm{img}} &= P_{\mathrm{img}}(I_p) + \pi_p + \mathbf{1}, \\
t_p^{\mathrm{val}} &= P_{\mathrm{dep}}(X_p) + \pi_p + 2\mathbf{1} + \psi(\tau_p) + \mathbf{1}_{[p\in\mathcal U]}\,a_{\mathrm{unk}}, \\
t_p^{\mathrm{str}} &= P_{\mathrm{dep}}(B_p) + \pi_p + 2\mathbf{1} + c_{\mathrm{str}},
\end{aligned}
\end{equation*}

where \(\psi(\tau)\) maps 64-dimensional log-spaced sinusoidal frequencies \(f_k = 1000^{-k/31}\) (\(k = 0, \dots, 31\)) of \(1000\tau\) through a two-layer SiLU MLP (\(64 \to 256 \to 1024\), output layer zero-initialized), and \(a_{\mathrm{unk}}, c_{\mathrm{str}} \in \mathbb{R}^{1024}\) are zero-initialized. Backbone computation runs in \texttt{bf16} and relational readout in \texttt{fp32}.

\textbf{A.3. Readout parameterization and optimization.}\\
Query and key projections \(W_Q, W_K \in \mathbb{R}^{256 \times 1024}\) are initialized from \(\mathcal{N}(0, 10^{-12})\). In Eq. (12), penalty scalars correspond to \(\lambda_e = \frac{1}{2}(10\iota)^2\), \(\lambda_g = \frac{1}{2}(3\iota_g)^2\), and \(\lambda_r = 20\rho_0\), where pre-softplus free parameters \((\alpha, \delta, \beta, \iota, \iota_g, \rho_0, \eta, T)\) are initialized to \((2.0, 3.0, 6.0, 3.5, 0.7, 3.0, 0.3, 1.0)\), \(c_B = 2.0\), \(\epsilon_D = 10^{-4}\), and local refinement MLP \(\phi : 1024 \to 256 \to 1\) has zero-initialized output weights.

Training samples require \(|\mathcal{E}| \ge 2000\) valid reference pixels, at least 200 in-range and 200 beyond-range pixels, \(|\Omega_{\mathrm{obs}}| \ge 500\), \(|\mathcal{K}| \ge 5\), and at least 10 supervised target patches \(\mathcal{U}_{\mathrm{sup}} = \{p \in \mathcal{U} : \mathcal{E}\text{ coverage} > 0.6\}\). Unsupervised patches in \(\mathcal{U}\) fill clean reference states prior to Eq. (9) using \(s_p - \mathrm{mean}_{q\in\mathcal{K}}(s_q - x_q)\) in stage 1 and \(\ell_p\) in stage 2. We optimize with AdamW (zero weight decay, gradient-norm clip \(1.0\), 200-step linear warmup to cosine decay down to \(0.1\times\) base rate): pretrained parameters (\(P_{\mathrm{dep}}\), blocks 1--4, blocks 21--24, final LayerNorm) use base rate \(5\times 10^{-5}\) in stage 1 (30k steps) and \(2\times 10^{-5}\) in stage 2 (12k steps); new projection/MLP modules use \(10^{-3}\); scalar readout parameters use \(10^{-2}\). At evaluation, the generator supplying \(\varepsilon_p\) is seeded by the index of the view, so every sensor resolution sees the same draw; in views where \(|\mathcal{K}| < 5\) (3 of the 1,960 benchmark views), prediction sets \(\xi(u) = 0\) in Eq. (14).

\textbf{A.4. Uncertainty level and single-pass inference.}\\
The scalar \(\tau\) attached to a patch state is its uncertainty level: \(\tau = 0\) for a measured patch and \(\tau = 1\) for a patch about which nothing is known. For the readout to learn how far a source can be trusted, training has to show it sources of every uncertainty. An unknown patch is therefore given the state \(x_p^\tau\), which still carries the share \(1 - \tau\) of its reference value, Eq. (9) recovers a provisional value from it, and the term \(-\beta\tau_q\) of Eq. (11) lets the readout lower the score of a source as its uncertainty grows. At inference nothing is known about the unknown patches, so \(\tau = 1\) and their states carry no information; the same learned term then keeps them out of the readout, which draws on the measured patches, their planes and the boundary-referenced structure. Since every unknown patch is thus read out directly from measured sources, one forward pass is enough.

\section{Complete Tables per Sensor Resolution}

For every sensor-grid resolution of Sec. 4.1: out-of-range AbsRel by truncation decile and by building, the direction of the out-of-range error over all pooled pixels, computed as in the main text, and the angular error of the surface normals beyond range. The tables of this appendix use ten 10\% bins, those of the main text five 20\% bins. The two are separate runs of the same protocol and cannot be converted into each other: the value of a 20\% cell is the median over its 56 views, which is neither the mean nor the median of the two 10\% cells it covers, each a median over 28 views. The numbers of the two bin widths, and their means over the bins, therefore agree in trend but not digit for digit. The per-building tables are given at both bin widths, because the main text quotes them at 20\%; so are the tables of the other datasets (C.4b). Normals are computed from each depth map by back-projection after averaging over \(4 \times 4\) pixel blocks, and compared with the normals of the reference depth computed in the same way, over the blocks that lie entirely beyond range; per view we take the mean and the median angle and the share of blocks within \(11.25^\circ\) and \(22.5^\circ\), and views are aggregated in the same way for every quantity of this appendix: within each cell (one building, one decile) we take the median over its 28 views, the cell medians are averaged over the seven buildings, and the last column is the mean over the ten deciles. The directional tables are the exception: they pool all beyond-range pixels. Bold marks the best method in each column.

\subsection{Sensor grid \(116 \times 92\)}

\begin{table}[H]
\centering
\small
\caption*{\textbf{Table S1.} \textbf{Out-of-range AbsRel across beyond-range area deciles at \(116 \times 92\).} }
\begin{adjustbox}{max width=\linewidth}
\begin{tabular}{lccccccccccc}
\toprule
Method & 0–10 & 10–20 & 20–30 & 30–40 & 40–50 & 50–60 & 60–70 & 70–80 & 80–90 & 90–100 & Mean \\
\midrule
LDCM & 0.263 & 0.200 & 0.211 & 0.174 & 0.166 & 0.176 & 0.175 & 0.178 & 0.210 & 0.280 & 0.203 \\
PriorDA & 0.277 & 0.262 & 0.316 & 0.325 & 0.343 & 0.357 & 0.361 & 0.370 & 0.398 & 0.393 & 0.340 \\
Any2Full & 0.283 & 0.245 & 0.305 & 0.316 & 0.341 & 0.341 & 0.334 & 0.353 & 0.376 & 0.377 & 0.327 \\
LingBot-Depth & 0.252 & 0.165 & 0.176 & 0.159 & 0.132 & 0.123 & 0.107 & 0.098 & 0.097 & 0.095 & 0.140 \\
LWLR & 0.256 & 0.214 & 0.263 & 0.260 & 0.272 & 0.290 & 0.281 & 0.286 & 0.303 & 0.309 & 0.274 \\
KNN & 0.383 & 0.403 & 0.449 & 0.440 & 0.467 & 0.482 & 0.498 & 0.486 & 0.470 & 0.492 & 0.457 \\
Poisson & 0.282 & 0.201 & 0.240 & 0.220 & 0.242 & 0.243 & 0.244 & 0.255 & 0.270 & 0.301 & 0.250 \\
Midas Touch & 0.426 & 0.414 & 0.392 & 0.373 & 0.386 & 0.368 & 0.320 & 0.306 & 0.313 & 0.275 & 0.357 \\
OASIS-DC & 0.222 & 0.152 & 0.180 & 0.166 & 0.166 & 0.167 & 0.155 & 0.177 & 0.188 & 0.210 & 0.178 \\
\midrule
\textbf{Ours} & \textbf{0.133} & \textbf{0.078} & \textbf{0.063} & \textbf{0.060} & \textbf{0.055} & \textbf{0.055} & \textbf{0.055} & \textbf{0.052} & \textbf{0.053} & \textbf{0.056} & \textbf{0.066} \\
\bottomrule
\end{tabular}
\end{adjustbox}
\end{table}

\begin{table}[H]
\centering
\small
\caption*{\textbf{Table S2.} \textbf{Per-building out-of-range AbsRel at \(116 \times 92\), 10\% bins (mean over the ten deciles).} }
\begin{adjustbox}{max width=\linewidth}
\begin{tabular}{lcccccccc}
\toprule
Method & ackermanville & bettendorf & gratz & kingfisher & schoolcraft & seatonville & seiling & Mean \\
\midrule
LDCM & 0.323 & 0.176 & 0.240 & 0.344 & 0.073 & 0.131 & 0.136 & 0.203 \\
PriorDA & 0.396 & 0.316 & 0.405 & 0.409 & 0.285 & 0.244 & 0.327 & 0.340 \\
Any2Full & 0.369 & 0.314 & 0.385 & 0.371 & 0.276 & 0.251 & 0.326 & 0.327 \\
LingBot-Depth & 0.170 & 0.143 & 0.155 & 0.198 & 0.071 & 0.139 & 0.107 & 0.140 \\
LWLR & 0.386 & 0.250 & 0.349 & 0.383 & 0.107 & 0.200 & 0.241 & 0.274 \\
KNN & 0.516 & 0.472 & 0.474 & 0.513 & 0.400 & 0.413 & 0.411 & 0.457 \\
Poisson & 0.377 & 0.210 & 0.309 & 0.370 & 0.086 & 0.185 & 0.211 & 0.250 \\
Midas Touch & 0.382 & 0.386 & 0.277 & 0.390 & 0.277 & 0.438 & 0.351 & 0.357 \\
OASIS-DC & 0.255 & 0.160 & 0.232 & 0.241 & 0.100 & 0.119 & 0.141 & 0.178 \\
\midrule
\textbf{Ours} & \textbf{0.083} & \textbf{0.076} & \textbf{0.094} & \textbf{0.089} & \textbf{0.028} & \textbf{0.046} & \textbf{0.047} & \textbf{0.066} \\
\bottomrule
\end{tabular}
\end{adjustbox}
\end{table}

\begin{table}[H]
\centering
\small
\caption*{\textbf{Table S3.} \textbf{Per-building out-of-range AbsRel at \(116 \times 92\), 20\% bins (mean over the five bins, as quoted in the main text).} }
\begin{adjustbox}{max width=\linewidth}
\begin{tabular}{lcccccccc}
\toprule
Method & ackermanville & bettendorf & gratz & kingfisher & schoolcraft & seatonville & seiling & Mean \\
\midrule
LDCM & 0.302 & 0.175 & 0.236 & 0.341 & 0.066 & 0.129 & 0.130 & 0.197 \\
PriorDA & 0.388 & 0.314 & 0.405 & 0.409 & 0.284 & 0.242 & 0.329 & 0.339 \\
Any2Full & 0.372 & 0.311 & 0.377 & 0.373 & 0.278 & 0.252 & 0.329 & 0.328 \\
LingBot-Depth & 0.157 & 0.140 & 0.153 & 0.198 & 0.070 & 0.138 & 0.107 & 0.138 \\
LWLR & 0.387 & 0.250 & 0.350 & 0.390 & 0.111 & 0.201 & 0.244 & 0.276 \\
KNN & 0.526 & 0.469 & 0.476 & 0.508 & 0.394 & 0.415 & 0.417 & 0.458 \\
Poisson & 0.370 & 0.208 & 0.301 & 0.372 & 0.078 & 0.180 & 0.207 & 0.245 \\
Midas Touch & 0.387 & 0.391 & 0.283 & 0.394 & 0.285 & 0.433 & 0.357 & 0.361 \\
OASIS-DC & 0.252 & 0.150 & 0.215 & 0.243 & 0.099 & 0.115 & 0.141 & 0.173 \\
\midrule
\textbf{Ours} & \textbf{0.073} & \textbf{0.068} & \textbf{0.091} & \textbf{0.085} & \textbf{0.028} & \textbf{0.046} & \textbf{0.046} & \textbf{0.062} \\
\bottomrule
\end{tabular}
\end{adjustbox}
\end{table}

\begin{table}[H]
\centering
\small
\caption*{\textbf{Table S4.} \textbf{Direction of the out-of-range error at \(116 \times 92\), all beyond-range pixels pooled.} }
\begin{adjustbox}{max width=\linewidth}
\begin{tabular}{lcccc}
\toprule
Method & AbsRel & Signed Rel & Underest. Pixels & Median $\hat{z}/z$ \\
\midrule
LDCM & 0.232 & −0.219 & 86.5\% & 0.879 \\
PriorDA & 0.369 & −0.369 & 99.7\% & 0.641 \\
Any2Full & 0.393 & −0.310 & 99.1\% & 0.661 \\
LingBot-Depth & 0.145 & −0.137 & 89.1\% & 0.942 \\
LWLR & 0.295 & −0.285 & 90.3\% & 0.762 \\
KNN & 0.503 & −0.275 & 93.5\% & 0.616 \\
Poisson & 0.271 & −0.264 & 93.7\% & 0.773 \\
Midas Touch & 0.364 & −0.035 & 58.9\% & 0.970 \\
OASIS-DC & 0.205 & −0.196 & 88.9\% & 0.875 \\
\midrule
\textbf{Ours} & 0.073 & −0.014 & 54.9\% & 0.996 \\
\bottomrule
\end{tabular}
\end{adjustbox}
\end{table}

\begin{table}[H]
\centering
\small
\caption*{\textbf{Table S5.} \textbf{Median angular error of the surface normals (degrees) across beyond-range area deciles at \(116 \times 92\).} }
\begin{adjustbox}{max width=\linewidth}
\begin{tabular}{lccccccccccc}
\toprule
Method & 0–10 & 10–20 & 20–30 & 30–40 & 40–50 & 50–60 & 60–70 & 70–80 & 80–90 & 90–100 & Mean \\
\midrule
LDCM & 47.5 & 34.0 & 29.6 & 23.2 & 20.4 & 17.6 & 18.7 & 17.9 & 20.2 & 22.6 & 25.2 \\
PriorDA & 53.1 & 47.4 & 52.3 & 49.1 & 51.6 & 53.2 & 52.6 & 52.8 & 53.0 & 55.9 & 52.1 \\
Any2Full & 46.7 & 38.6 & 43.3 & 40.5 & 42.7 & 44.0 & 43.7 & 46.2 & 45.7 & 47.6 & 43.9 \\
LingBot-Depth & 39.2 & 26.8 & 23.2 & 17.9 & 13.2 & 11.9 & 11.3 & 10.7 & 11.2 & 10.6 & 17.6 \\
LWLR & 37.5 & 37.3 & 45.8 & 40.3 & 44.9 & 44.6 & 43.6 & 43.4 & 44.0 & 41.6 & 42.3 \\
KNN & 68.0 & 66.5 & 68.6 & 70.0 & 71.7 & 72.7 & 72.5 & 72.7 & 72.5 & 71.0 & 70.6 \\
Poisson & 47.9 & 41.1 & 40.2 & 29.3 & 27.7 & 25.0 & 24.5 & 24.9 & 26.8 & 25.0 & 31.2 \\
Midas Touch & 53.8 & 46.4 & 39.5 & 33.9 & 32.2 & 27.2 & 24.2 & 22.8 & 22.1 & 19.4 & 32.2 \\
OASIS-DC & 46.0 & 38.2 & 35.4 & 30.1 & 28.5 & 25.7 & 23.4 & 20.8 & 21.4 & 21.2 & 29.1 \\
\midrule
\textbf{Ours} & \textbf{23.2} & \textbf{13.9} & \textbf{11.0} & \textbf{8.6} & \textbf{7.1} & \textbf{6.0} & \textbf{6.7} & \textbf{6.0} & \textbf{6.3} & \textbf{5.9} & \textbf{9.5} \\
\bottomrule
\end{tabular}
\end{adjustbox}
\end{table}

\begin{table}[H]
\centering
\small
\caption*{\textbf{Table S6.} \textbf{Angular error of the surface normals beyond range at \(116 \times 92\) (mean over the ten deciles).} }
\begin{adjustbox}{max width=\linewidth}
\begin{tabular}{lcccc}
\toprule
Method & Mean & Median & $< 11.25^\circ$ & $< 22.5^\circ$ \\
\midrule
LDCM & 37.6° & 25.2° & 31.7\% & 49.6\% \\
PriorDA & 57.8° & 52.1° & 5.4\% & 17.3\% \\
Any2Full & 50.0° & 43.9° & 6.9\% & 21.2\% \\
LingBot-Depth & 32.4° & 17.6° & 42.7\% & 58.8\% \\
LWLR & 48.6° & 42.3° & 19.5\% & 33.6\% \\
KNN & 69.4° & 70.6° & 5.1\% & 13.6\% \\
Poisson & 41.0° & 31.2° & 24.0\% & 43.2\% \\
Midas Touch & 47.5° & 32.2° & 27.7\% & 42.8\% \\
OASIS-DC & 41.6° & 29.1° & 28.6\% & 45.5\% \\
\midrule
\textbf{Ours} & \textbf{23.2°} & \textbf{9.5°} & \textbf{57.0\%} & \textbf{71.8\%} \\
\bottomrule
\end{tabular}
\end{adjustbox}
\end{table}

\subsection{Sensor grid \(200 \times 150\)}

\begin{table}[H]
\centering
\small
\caption*{\textbf{Table S7.} \textbf{Out-of-range AbsRel across beyond-range area deciles at \(200 \times 150\).} }
\begin{adjustbox}{max width=\linewidth}
\begin{tabular}{lccccccccccc}
\toprule
Method & 0–10 & 10–20 & 20–30 & 30–40 & 40–50 & 50–60 & 60–70 & 70–80 & 80–90 & 90–100 & Mean \\
\midrule
LDCM & 0.250 & 0.193 & 0.190 & 0.167 & 0.159 & 0.164 & 0.149 & 0.166 & 0.195 & 0.260 & 0.189 \\
PriorDA & 0.274 & 0.258 & 0.305 & 0.319 & 0.336 & 0.347 & 0.354 & 0.365 & 0.395 & 0.393 & 0.335 \\
Any2Full & 0.285 & 0.258 & 0.312 & 0.321 & 0.344 & 0.341 & 0.334 & 0.348 & 0.366 & 0.367 & 0.327 \\
LingBot-Depth & 0.229 & 0.154 & 0.160 & 0.140 & 0.119 & 0.112 & 0.096 & 0.088 & 0.086 & 0.083 & 0.127 \\
LWLR & 0.249 & 0.197 & 0.228 & 0.224 & 0.247 & 0.260 & 0.256 & 0.264 & 0.287 & 0.282 & 0.249 \\
KNN & 0.376 & 0.382 & 0.459 & 0.458 & 0.468 & 0.474 & 0.479 & 0.500 & 0.474 & 0.479 & 0.455 \\
Poisson & 0.263 & 0.188 & 0.215 & 0.197 & 0.220 & 0.209 & 0.206 & 0.234 & 0.246 & 0.272 & 0.225 \\
Midas Touch & 0.416 & 0.391 & 0.401 & 0.350 & 0.382 & 0.359 & 0.313 & 0.296 & 0.318 & 0.271 & 0.350 \\
OASIS-DC & 0.211 & 0.144 & 0.170 & 0.154 & 0.158 & 0.152 & 0.145 & 0.158 & 0.170 & 0.187 & 0.165 \\
\midrule
\textbf{Ours} & \textbf{0.114} & \textbf{0.078} & \textbf{0.061} & \textbf{0.056} & \textbf{0.054} & \textbf{0.055} & \textbf{0.055} & \textbf{0.052} & \textbf{0.052} & \textbf{0.054} & \textbf{0.063} \\
\bottomrule
\end{tabular}
\end{adjustbox}
\end{table}

\begin{table}[H]
\centering
\small
\caption*{\textbf{Table S8.} \textbf{Per-building out-of-range AbsRel at \(200 \times 150\), 10\% bins (mean over the ten deciles).} }
\begin{adjustbox}{max width=\linewidth}
\begin{tabular}{lcccccccc}
\toprule
Method & ackermanville & bettendorf & gratz & kingfisher & schoolcraft & seatonville & seiling & Mean \\
\midrule
LDCM & 0.285 & 0.173 & 0.221 & 0.314 & 0.073 & 0.125 & 0.134 & 0.189 \\
PriorDA & 0.386 & 0.314 & 0.402 & 0.400 & 0.278 & 0.239 & 0.323 & 0.335 \\
Any2Full & 0.361 & 0.317 & 0.382 & 0.368 & 0.280 & 0.254 & 0.330 & 0.327 \\
LingBot-Depth & 0.150 & 0.128 & 0.147 & 0.180 & 0.064 & 0.122 & 0.096 & 0.127 \\
LWLR & 0.365 & 0.230 & 0.316 & 0.351 & 0.088 & 0.178 & 0.217 & 0.249 \\
KNN & 0.503 & 0.477 & 0.466 & 0.506 & 0.403 & 0.417 & 0.413 & 0.455 \\
Poisson & 0.347 & 0.193 & 0.263 & 0.333 & 0.073 & 0.169 & 0.198 & 0.225 \\
Midas Touch & 0.374 & 0.375 & 0.273 & 0.393 & 0.280 & 0.420 & 0.332 & 0.350 \\
OASIS-DC & 0.232 & 0.148 & 0.213 & 0.218 & 0.096 & 0.109 & 0.138 & 0.165 \\
\midrule
\textbf{Ours} & \textbf{0.078} & \textbf{0.072} & \textbf{0.093} & \textbf{0.086} & \textbf{0.027} & \textbf{0.043} & \textbf{0.043} & \textbf{0.063} \\
\bottomrule
\end{tabular}
\end{adjustbox}
\end{table}

\begin{table}[H]
\centering
\small
\caption*{\textbf{Table S9.} \textbf{Per-building out-of-range AbsRel at \(200 \times 150\), 20\% bins (mean over the five bins, as quoted in the main text).} }
\begin{adjustbox}{max width=\linewidth}
\begin{tabular}{lcccccccc}
\toprule
Method & ackermanville & bettendorf & gratz & kingfisher & schoolcraft & seatonville & seiling & Mean \\
\midrule
LDCM & 0.271 & 0.176 & 0.226 & 0.310 & 0.071 & 0.122 & 0.132 & 0.187 \\
PriorDA & 0.375 & 0.313 & 0.396 & 0.402 & 0.278 & 0.235 & 0.322 & 0.331 \\
Any2Full & 0.366 & 0.315 & 0.377 & 0.369 & 0.280 & 0.254 & 0.329 & 0.327 \\
LingBot-Depth & 0.139 & 0.129 & 0.144 & 0.180 & 0.063 & 0.120 & 0.098 & 0.125 \\
LWLR & 0.352 & 0.222 & 0.316 & 0.356 & 0.087 & 0.174 & 0.220 & 0.247 \\
KNN & 0.513 & 0.470 & 0.469 & 0.503 & 0.409 & 0.413 & 0.412 & 0.456 \\
Poisson & 0.345 & 0.186 & 0.262 & 0.340 & 0.070 & 0.164 & 0.194 & 0.223 \\
Midas Touch & 0.368 & 0.378 & 0.269 & 0.396 & 0.285 & 0.428 & 0.335 & 0.351 \\
OASIS-DC & 0.225 & 0.141 & 0.202 & 0.222 & 0.095 & 0.100 & 0.136 & 0.160 \\
\midrule
\textbf{Ours} & \textbf{0.071} & \textbf{0.068} & \textbf{0.096} & \textbf{0.084} & \textbf{0.027} & \textbf{0.043} & \textbf{0.044} & \textbf{0.062} \\
\bottomrule
\end{tabular}
\end{adjustbox}
\end{table}

\begin{table}[H]
\centering
\small
\caption*{\textbf{Table S10.} \textbf{Direction of the out-of-range error at \(200 \times 150\), all beyond-range pixels pooled.} }
\begin{adjustbox}{max width=\linewidth}
\begin{tabular}{lcccc}
\toprule
Method & AbsRel & Signed Rel & Underest. Pixels & Median $\hat{z}/z$ \\
\midrule
LDCM & 0.222 & −0.205 & 82.6\% & 0.896 \\
PriorDA & 0.362 & −0.362 & 99.7\% & 0.650 \\
Any2Full & 0.369 & −0.327 & 99.3\% & 0.664 \\
LingBot-Depth & 0.134 & −0.124 & 84.9\% & 0.951 \\
LWLR & 0.272 & −0.260 & 87.7\% & 0.806 \\
KNN & 0.516 & −0.260 & 93.2\% & 0.617 \\
Poisson & 0.248 & −0.240 & 92.8\% & 0.805 \\
Midas Touch & 0.362 & −0.053 & 60.5\% & 0.967 \\
OASIS-DC & 0.188 & −0.178 & 86.7\% & 0.898 \\
\midrule
\textbf{Ours} & 0.075 & −0.003 & 48.1\% & 1.001 \\
\bottomrule
\end{tabular}
\end{adjustbox}
\end{table}

\begin{table}[H]
\centering
\small
\caption*{\textbf{Table S11.} \textbf{Median angular error of the surface normals (degrees) across beyond-range area deciles at \(200 \times 150\).} }
\begin{adjustbox}{max width=\linewidth}
\begin{tabular}{lccccccccccc}
\toprule
Method & 0–10 & 10–20 & 20–30 & 30–40 & 40–50 & 50–60 & 60–70 & 70–80 & 80–90 & 90–100 & Mean \\
\midrule
LDCM & 49.4 & 31.9 & 29.0 & 23.0 & 19.1 & 17.4 & 17.4 & 17.7 & 20.8 & 22.6 & 24.8 \\
PriorDA & 54.3 & 46.8 & 51.6 & 48.3 & 51.6 & 51.8 & 50.6 & 53.2 & 52.6 & 55.5 & 51.6 \\
Any2Full & 49.9 & 42.8 & 46.6 & 41.0 & 44.3 & 44.5 & 44.1 & 46.4 & 46.1 & 46.7 & 45.2 \\
LingBot-Depth & 34.2 & 25.4 & 21.0 & 17.0 & 12.4 & 11.4 & 11.0 & 10.5 & 10.6 & 10.4 & 16.4 \\
LWLR & 32.7 & 34.4 & 42.0 & 36.2 & 41.6 & 40.2 & 38.7 & 39.1 & 41.3 & 38.3 & 38.5 \\
KNN & 70.6 & 70.8 & 71.8 & 73.3 & 74.1 & 75.6 & 75.0 & 75.3 & 75.0 & 73.1 & 73.5 \\
Poisson & 48.2 & 39.8 & 36.2 & 27.8 & 24.7 & 22.1 & 20.0 & 21.4 & 22.7 & 21.9 & 28.5 \\
Midas Touch & 51.1 & 45.3 & 38.6 & 33.1 & 31.6 & 26.3 & 24.6 & 22.0 & 23.2 & 19.2 & 31.5 \\
OASIS-DC & 45.9 & 35.3 & 32.1 & 26.8 & 28.8 & 24.1 & 22.2 & 19.4 & 19.5 & 20.5 & 27.5 \\
\midrule
\textbf{Ours} & \textbf{20.9} & \textbf{14.3} & \textbf{11.1} & \textbf{8.8} & \textbf{7.2} & \textbf{5.9} & \textbf{6.8} & \textbf{6.0} & \textbf{6.4} & \textbf{6.0} & \textbf{9.3} \\
\bottomrule
\end{tabular}
\end{adjustbox}
\end{table}

\begin{table}[H]
\centering
\small
\caption*{\textbf{Table S12.} \textbf{Angular error of the surface normals beyond range at \(200 \times 150\) (mean over the ten deciles).} }
\begin{adjustbox}{max width=\linewidth}
\begin{tabular}{lcccc}
\toprule
Method & Mean & Median & $< 11.25^\circ$ & $< 22.5^\circ$ \\
\midrule
LDCM & 37.4° & 24.8° & 32.4\% & 50.0\% \\
PriorDA & 57.2° & 51.6° & 5.4\% & 17.1\% \\
Any2Full & 50.9° & 45.2° & 6.2\% & 19.5\% \\
LingBot-Depth & 31.2° & 16.4° & 44.2\% & 60.1\% \\
LWLR & 45.9° & 38.5° & 22.6\% & 37.0\% \\
KNN & 71.8° & 73.5° & 4.4\% & 11.9\% \\
Poisson & 39.0° & 28.5° & 27.3\% & 46.3\% \\
Midas Touch & 47.4° & 31.5° & 28.1\% & 43.2\% \\
OASIS-DC & 40.4° & 27.5° & 30.7\% & 47.2\% \\
\midrule
\textbf{Ours} & \textbf{23.1°} & \textbf{9.3°} & \textbf{57.0\%} & \textbf{71.9\%} \\
\bottomrule
\end{tabular}
\end{adjustbox}
\end{table}

\subsection{Sensor grid \(256 \times 192\)}

\begin{table}[H]
\centering
\small
\caption*{\textbf{Table S13.} \textbf{Out-of-range AbsRel across beyond-range area deciles at \(256 \times 192\).} }
\begin{adjustbox}{max width=\linewidth}
\begin{tabular}{lccccccccccc}
\toprule
Method & 0–10 & 10–20 & 20–30 & 30–40 & 40–50 & 50–60 & 60–70 & 70–80 & 80–90 & 90–100 & Mean \\
\midrule
LDCM & 0.249 & 0.191 & 0.184 & 0.166 & 0.157 & 0.161 & 0.148 & 0.170 & 0.187 & 0.249 & 0.186 \\
PriorDA & 0.273 & 0.257 & 0.301 & 0.318 & 0.338 & 0.346 & 0.351 & 0.362 & 0.391 & 0.389 & 0.333 \\
Any2Full & 0.284 & 0.257 & 0.309 & 0.316 & 0.340 & 0.337 & 0.330 & 0.346 & 0.365 & 0.366 & 0.325 \\
LingBot-Depth & 0.224 & 0.154 & 0.159 & 0.139 & 0.114 & 0.108 & 0.096 & 0.085 & 0.082 & 0.082 & 0.124 \\
LWLR & 0.246 & 0.189 & 0.217 & 0.214 & 0.233 & 0.251 & 0.239 & 0.255 & 0.270 & 0.273 & 0.239 \\
KNN & 0.371 & 0.401 & 0.446 & 0.467 & 0.494 & 0.480 & 0.481 & 0.502 & 0.479 & 0.489 & 0.461 \\
Poisson & 0.260 & 0.188 & 0.210 & 0.189 & 0.210 & 0.206 & 0.200 & 0.223 & 0.234 & 0.260 & 0.218 \\
Midas Touch & 0.417 & 0.390 & 0.391 & 0.350 & 0.381 & 0.357 & 0.314 & 0.302 & 0.318 & 0.265 & 0.349 \\
OASIS-DC & 0.209 & 0.141 & 0.161 & 0.149 & 0.155 & 0.151 & 0.143 & 0.152 & 0.166 & 0.175 & 0.160 \\
\midrule
\textbf{Ours} & \textbf{0.109} & \textbf{0.079} & \textbf{0.061} & \textbf{0.057} & \textbf{0.054} & \textbf{0.056} & \textbf{0.055} & \textbf{0.052} & \textbf{0.052} & \textbf{0.054} & \textbf{0.063} \\
\bottomrule
\end{tabular}
\end{adjustbox}
\end{table}

\begin{table}[H]
\centering
\small
\caption*{\textbf{Table S14.} \textbf{Per-building out-of-range AbsRel at \(256 \times 192\), 10\% bins (mean over the ten deciles).} }
\begin{adjustbox}{max width=\linewidth}
\begin{tabular}{lcccccccc}
\toprule
Method & ackermanville & bettendorf & gratz & kingfisher & schoolcraft & seatonville & seiling & Mean \\
\midrule
LDCM & 0.281 & 0.167 & 0.224 & 0.310 & 0.067 & 0.126 & 0.130 & 0.186 \\
PriorDA & 0.383 & 0.315 & 0.401 & 0.394 & 0.278 & 0.239 & 0.320 & 0.333 \\
Any2Full & 0.356 & 0.316 & 0.379 & 0.364 & 0.279 & 0.253 & 0.328 & 0.325 \\
LingBot-Depth & 0.146 & 0.130 & 0.145 & 0.177 & 0.063 & 0.117 & 0.092 & 0.124 \\
LWLR & 0.353 & 0.216 & 0.303 & 0.335 & 0.083 & 0.175 & 0.206 & 0.239 \\
KNN & 0.504 & 0.492 & 0.472 & 0.512 & 0.419 & 0.418 & 0.409 & 0.461 \\
Poisson & 0.342 & 0.186 & 0.254 & 0.321 & 0.070 & 0.171 & 0.184 & 0.218 \\
Midas Touch & 0.371 & 0.375 & 0.268 & 0.386 & 0.286 & 0.423 & 0.332 & 0.349 \\
OASIS-DC & 0.223 & 0.144 & 0.209 & 0.213 & 0.094 & 0.105 & 0.133 & 0.160 \\
\midrule
\textbf{Ours} & \textbf{0.076} & \textbf{0.072} & \textbf{0.094} & \textbf{0.085} & \textbf{0.028} & \textbf{0.043} & \textbf{0.042} & \textbf{0.063} \\
\bottomrule
\end{tabular}
\end{adjustbox}
\end{table}

\begin{table}[H]
\centering
\small
\caption*{\textbf{Table S15.} \textbf{Per-building out-of-range AbsRel at \(256 \times 192\), 20\% bins (mean over the five bins, as quoted in the main text).} }
\begin{adjustbox}{max width=\linewidth}
\begin{tabular}{lcccccccc}
\toprule
Method & ackermanville & bettendorf & gratz & kingfisher & schoolcraft & seatonville & seiling & Mean \\
\midrule
LDCM & 0.261 & 0.165 & 0.223 & 0.303 & 0.066 & 0.127 & 0.125 & 0.181 \\
PriorDA & 0.374 & 0.314 & 0.395 & 0.397 & 0.274 & 0.236 & 0.318 & 0.330 \\
Any2Full & 0.360 & 0.315 & 0.374 & 0.362 & 0.279 & 0.253 & 0.328 & 0.324 \\
LingBot-Depth & 0.136 & 0.128 & 0.143 & 0.176 & 0.061 & 0.117 & 0.097 & 0.122 \\
LWLR & 0.341 & 0.207 & 0.305 & 0.341 & 0.081 & 0.163 & 0.205 & 0.235 \\
KNN & 0.508 & 0.492 & 0.472 & 0.508 & 0.409 & 0.416 & 0.415 & 0.460 \\
Poisson & 0.337 & 0.183 & 0.249 & 0.334 & 0.067 & 0.168 & 0.181 & 0.217 \\
Midas Touch & 0.373 & 0.375 & 0.264 & 0.390 & 0.290 & 0.418 & 0.332 & 0.349 \\
OASIS-DC & 0.216 & 0.139 & 0.200 & 0.217 & 0.093 & 0.101 & 0.132 & 0.157 \\
\midrule
\textbf{Ours} & \textbf{0.071} & \textbf{0.068} & \textbf{0.097} & \textbf{0.083} & \textbf{0.026} & \textbf{0.043} & \textbf{0.044} & \textbf{0.062} \\
\bottomrule
\end{tabular}
\end{adjustbox}
\end{table}

\begin{table}[H]
\centering
\small
\caption*{\textbf{Table S16.} \textbf{Direction of the out-of-range error at \(256 \times 192\), all beyond-range pixels pooled.} }
\begin{adjustbox}{max width=\linewidth}
\begin{tabular}{lcccc}
\toprule
Method & AbsRel & Signed Rel & Underest. Pixels & Median $\hat{z}/z$ \\
\midrule
LDCM & 0.218 & −0.202 & 84.9\% & 0.895 \\
PriorDA & 0.359 & −0.359 & 99.8\% & 0.653 \\
Any2Full & 0.358 & −0.333 & 99.3\% & 0.667 \\
LingBot-Depth & 0.131 & −0.121 & 83.6\% & 0.954 \\
LWLR & 0.262 & −0.249 & 86.5\% & 0.826 \\
KNN & 0.511 & −0.262 & 92.7\% & 0.620 \\
Poisson & 0.240 & −0.232 & 92.6\% & 0.816 \\
Midas Touch & 0.359 & −0.054 & 60.8\% & 0.967 \\
OASIS-DC & 0.182 & −0.170 & 85.7\% & 0.907 \\
\midrule
\textbf{Ours} & 0.076 & +0.001 & 45.9\% & 1.002 \\
\bottomrule
\end{tabular}
\end{adjustbox}
\end{table}

\begin{table}[H]
\centering
\small
\caption*{\textbf{Table S17.} \textbf{Median angular error of the surface normals (degrees) across beyond-range area deciles at \(256 \times 192\).} }
\begin{adjustbox}{max width=\linewidth}
\begin{tabular}{lccccccccccc}
\toprule
Method & 0–10 & 10–20 & 20–30 & 30–40 & 40–50 & 50–60 & 60–70 & 70–80 & 80–90 & 90–100 & Mean \\
\midrule
LDCM & 47.9 & 31.2 & 28.5 & 22.4 & 19.1 & 16.4 & 17.0 & 17.6 & 19.9 & 21.9 & 24.2 \\
PriorDA & 55.7 & 47.8 & 51.2 & 48.4 & 51.5 & 52.2 & 50.9 & 53.6 & 53.4 & 55.5 & 52.0 \\
Any2Full & 50.5 & 43.4 & 46.9 & 40.5 & 43.6 & 43.7 & 43.0 & 45.7 & 45.6 & 46.3 & 44.9 \\
LingBot-Depth & 33.9 & 24.4 & 21.3 & 16.7 & 12.1 & 11.2 & 10.8 & 10.4 & 10.5 & 10.3 & 16.1 \\
LWLR & 32.9 & 33.2 & 39.4 & 34.7 & 38.6 & 38.4 & 35.9 & 37.7 & 40.4 & 38.0 & 36.9 \\
KNN & 72.9 & 72.6 & 73.0 & 74.2 & 75.6 & 77.3 & 75.8 & 76.8 & 75.8 & 74.0 & 74.8 \\
Poisson & 47.1 & 37.5 & 34.9 & 27.2 & 23.4 & 22.2 & 19.3 & 20.5 & 21.3 & 19.6 & 27.3 \\
Midas Touch & 53.5 & 46.2 & 39.3 & 33.7 & 30.9 & 26.4 & 23.3 & 21.5 & 22.6 & 18.9 & 31.6 \\
OASIS-DC & 43.5 & 34.8 & 30.3 & 25.2 & 27.3 & 22.9 & 21.8 & 18.5 & 19.4 & 20.1 & 26.4 \\
\midrule
\textbf{Ours} & \textbf{21.0} & \textbf{14.3} & \textbf{11.4} & \textbf{8.7} & \textbf{7.3} & \textbf{6.0} & \textbf{6.9} & \textbf{6.1} & \textbf{6.4} & \textbf{6.0} & \textbf{9.4} \\
\bottomrule
\end{tabular}
\end{adjustbox}
\end{table}

\begin{table}[H]
\centering
\small
\caption*{\textbf{Table S18.} \textbf{Angular error of the surface normals beyond range at \(256 \times 192\) (mean over the ten deciles).} }
\begin{adjustbox}{max width=\linewidth}
\begin{tabular}{lcccc}
\toprule
Method & Mean & Median & $< 11.25^\circ$ & $< 22.5^\circ$ \\
\midrule
LDCM & 37.0° & 24.2° & 32.8\% & 50.4\% \\
PriorDA & 57.4° & 52.0° & 5.4\% & 16.9\% \\
Any2Full & 50.6° & 44.9° & 6.3\% & 19.9\% \\
LingBot-Depth & 31.1° & 16.1° & 44.5\% & 60.4\% \\
LWLR & 44.6° & 36.9° & 24.0\% & 38.7\% \\
KNN & 72.7° & 74.8° & 4.1\% & 11.3\% \\
Poisson & 38.2° & 27.3° & 28.4\% & 47.4\% \\
Midas Touch & 47.4° & 31.6° & 28.1\% & 43.3\% \\
OASIS-DC & 39.8° & 26.4° & 31.8\% & 48.1\% \\
\midrule
\textbf{Ours} & \textbf{23.1°} & \textbf{9.4°} & \textbf{56.7\%} & \textbf{71.7\%} \\
\bottomrule
\end{tabular}
\end{adjustbox}
\end{table}

\subsection{Sensor grid \(640 \times 480\)}

\begin{table}[H]
\centering
\small
\caption*{\textbf{Table S19.} \textbf{Out-of-range AbsRel across beyond-range area deciles at \(640 \times 480\).} }
\begin{adjustbox}{max width=\linewidth}
\begin{tabular}{lccccccccccc}
\toprule
Method & 0–10 & 10–20 & 20–30 & 30–40 & 40–50 & 50–60 & 60–70 & 70–80 & 80–90 & 90–100 & Mean \\
\midrule
LDCM & 0.242 & 0.179 & 0.163 & 0.154 & 0.147 & 0.142 & 0.137 & 0.154 & 0.177 & 0.232 & 0.173 \\
PriorDA & 0.437 & 0.397 & 0.441 & 0.426 & 0.432 & 0.432 & 0.413 & 0.413 & 0.423 & 0.406 & 0.422 \\
Any2Full & 0.234 & 0.191 & 0.236 & 0.256 & 0.287 & 0.288 & 0.296 & 0.325 & 0.347 & 0.357 & 0.282 \\
LingBot-Depth & 0.218 & 0.146 & 0.153 & 0.135 & 0.110 & 0.103 & 0.092 & 0.079 & 0.077 & 0.078 & 0.119 \\
LWLR & 0.231 & 0.176 & 0.183 & 0.191 & 0.218 & 0.223 & 0.216 & 0.234 & 0.253 & 0.255 & 0.218 \\
KNN & 0.387 & 0.418 & 0.482 & 0.461 & 0.502 & 0.480 & 0.519 & 0.510 & 0.497 & 0.518 & 0.477 \\
Poisson & 0.247 & 0.181 & 0.191 & 0.170 & 0.199 & 0.192 & 0.184 & 0.199 & 0.221 & 0.238 & 0.202 \\
Midas Touch & 0.412 & 0.381 & 0.391 & 0.340 & 0.372 & 0.358 & 0.331 & 0.304 & 0.332 & 0.288 & 0.351 \\
OASIS-DC & 0.204 & 0.136 & 0.146 & 0.144 & 0.152 & 0.146 & 0.138 & 0.142 & 0.158 & 0.166 & 0.153 \\
\midrule
\textbf{Ours} & \textbf{0.104} & \textbf{0.077} & \textbf{0.059} & \textbf{0.058} & \textbf{0.057} & \textbf{0.057} & \textbf{0.057} & \textbf{0.053} & \textbf{0.054} & \textbf{0.055} & \textbf{0.063} \\
\bottomrule
\end{tabular}
\end{adjustbox}
\end{table}

\begin{table}[H]
\centering
\small
\caption*{\textbf{Table S20.} \textbf{Per-building out-of-range AbsRel at \(640 \times 480\), 10\% bins (mean over the ten deciles).} }
\begin{adjustbox}{max width=\linewidth}
\begin{tabular}{lcccccccc}
\toprule
Method & ackermanville & bettendorf & gratz & kingfisher & schoolcraft & seatonville & seiling & Mean \\
\midrule
LDCM & 0.252 & 0.156 & 0.209 & 0.280 & 0.069 & 0.122 & 0.121 & 0.173 \\
PriorDA & 0.464 & 0.414 & 0.474 & 0.468 & 0.362 & 0.369 & 0.401 & 0.422 \\
Any2Full & 0.304 & 0.283 & 0.341 & 0.313 & 0.244 & 0.206 & 0.280 & 0.282 \\
LingBot-Depth & 0.138 & 0.121 & 0.142 & 0.170 & 0.059 & 0.115 & 0.088 & 0.119 \\
LWLR & 0.325 & 0.189 & 0.280 & 0.310 & 0.076 & 0.162 & 0.184 & 0.218 \\
KNN & 0.502 & 0.505 & 0.500 & 0.534 & 0.432 & 0.428 & 0.441 & 0.477 \\
Poisson & 0.316 & 0.163 & 0.237 & 0.297 & 0.067 & 0.157 & 0.178 & 0.202 \\
Midas Touch & 0.370 & 0.368 & 0.287 & 0.401 & 0.284 & 0.423 & 0.323 & 0.351 \\
OASIS-DC & 0.207 & 0.131 & 0.203 & 0.203 & 0.094 & 0.101 & 0.134 & 0.153 \\
\midrule
\textbf{Ours} & \textbf{0.075} & \textbf{0.070} & \textbf{0.100} & \textbf{0.083} & \textbf{0.028} & \textbf{0.043} & \textbf{0.042} & \textbf{0.063} \\
\bottomrule
\end{tabular}
\end{adjustbox}
\end{table}

\begin{table}[H]
\centering
\small
\caption*{\textbf{Table S21.} \textbf{Per-building out-of-range AbsRel at \(640 \times 480\), 20\% bins (mean over the five bins, as quoted in the main text).} }
\begin{adjustbox}{max width=\linewidth}
\begin{tabular}{lcccccccc}
\toprule
Method & ackermanville & bettendorf & gratz & kingfisher & schoolcraft & seatonville & seiling & Mean \\
\midrule
LDCM & 0.234 & 0.160 & 0.213 & 0.272 & 0.067 & 0.127 & 0.120 & 0.170 \\
PriorDA & 0.466 & 0.414 & 0.465 & 0.473 & 0.361 & 0.369 & 0.400 & 0.421 \\
Any2Full & 0.309 & 0.281 & 0.336 & 0.313 & 0.245 & 0.202 & 0.281 & 0.281 \\
LingBot-Depth & 0.126 & 0.124 & 0.138 & 0.172 & 0.057 & 0.118 & 0.089 & 0.118 \\
LWLR & 0.320 & 0.179 & 0.280 & 0.314 & 0.071 & 0.152 & 0.182 & 0.214 \\
KNN & 0.503 & 0.506 & 0.500 & 0.537 & 0.420 & 0.423 & 0.442 & 0.476 \\
Poisson & 0.317 & 0.157 & 0.233 & 0.309 & 0.061 & 0.159 & 0.173 & 0.201 \\
Midas Touch & 0.365 & 0.365 & 0.282 & 0.404 & 0.284 & 0.413 & 0.326 & 0.348 \\
OASIS-DC & 0.197 & 0.130 & 0.193 & 0.205 & 0.091 & 0.101 & 0.131 & 0.150 \\
\midrule
\textbf{Ours} & \textbf{0.071} & \textbf{0.069} & \textbf{0.102} & \textbf{0.082} & \textbf{0.028} & \textbf{0.042} & \textbf{0.042} & \textbf{0.062} \\
\bottomrule
\end{tabular}
\end{adjustbox}
\end{table}

\begin{table}[H]
\centering
\small
\caption*{\textbf{Table S22.} \textbf{Direction of the out-of-range error at \(640 \times 480\), all beyond-range pixels pooled.} }
\begin{adjustbox}{max width=\linewidth}
\begin{tabular}{lcccc}
\toprule
Method & AbsRel & Signed Rel & Underest. Pixels & Median $\hat{z}/z$ \\
\midrule
LDCM & 0.206 & −0.189 & 80.7\% & 0.909 \\
PriorDA & 0.421 & −0.421 & 100.0\% & 0.582 \\
Any2Full & 0.330 & −0.296 & 98.1\% & 0.707 \\
LingBot-Depth & 0.126 & −0.115 & 81.0\% & 0.958 \\
LWLR & 0.243 & −0.227 & 83.1\% & 0.862 \\
KNN & 0.528 & −0.257 & 92.7\% & 0.611 \\
Poisson & 0.226 & −0.216 & 91.8\% & 0.836 \\
Midas Touch & 0.359 & −0.072 & 62.2\% & 0.958 \\
OASIS-DC & 0.175 & −0.161 & 83.6\% & 0.918 \\
\midrule
\textbf{Ours} & 0.079 & +0.011 & 40.8\% & 1.005 \\
\bottomrule
\end{tabular}
\end{adjustbox}
\end{table}

\begin{table}[H]
\centering
\small
\caption*{\textbf{Table S23.} \textbf{Median angular error of the surface normals (degrees) across beyond-range area deciles at \(640 \times 480\).} }
\begin{adjustbox}{max width=\linewidth}
\begin{tabular}{lccccccccccc}
\toprule
Method & 0–10 & 10–20 & 20–30 & 30–40 & 40–50 & 50–60 & 60–70 & 70–80 & 80–90 & 90–100 & Mean \\
\midrule
LDCM & 46.7 & 30.1 & 26.8 & 21.3 & 17.7 & 15.7 & 16.7 & 17.1 & 17.9 & 20.4 & 23.0 \\
PriorDA & 72.8 & 63.7 & 64.0 & 59.2 & 58.4 & 56.8 & 54.0 & 54.2 & 53.9 & 54.3 & 59.2 \\
Any2Full & 38.7 & 32.0 & 34.0 & 29.7 & 34.4 & 34.7 & 33.4 & 39.9 & 41.2 & 43.8 & 36.2 \\
LingBot-Depth & 34.6 & 23.4 & 21.6 & 16.3 & 12.4 & 11.0 & 10.6 & 10.2 & 10.4 & 10.2 & 16.1 \\
LWLR & 32.0 & 31.9 & 31.4 & 31.7 & 36.7 & 31.5 & 33.0 & 33.7 & 37.9 & 35.2 & 33.5 \\
KNN & 75.8 & 75.1 & 76.4 & 77.3 & 78.2 & 78.5 & 77.9 & 78.8 & 77.4 & 75.6 & 77.1 \\
Poisson & 45.2 & 36.2 & 31.6 & 25.1 & 21.9 & 19.3 & 17.2 & 17.8 & 19.2 & 17.4 & 25.1 \\
Midas Touch & 52.5 & 44.5 & 39.8 & 32.6 & 29.6 & 26.8 & 23.6 & 21.7 & 22.7 & 19.2 & 31.3 \\
OASIS-DC & 44.8 & 34.8 & 27.6 & 24.0 & 25.9 & 21.4 & 21.4 & 18.0 & 18.7 & 19.6 & 25.6 \\
\midrule
\textbf{Ours} & \textbf{22.3} & \textbf{15.0} & \textbf{11.5} & \textbf{9.1} & \textbf{7.5} & \textbf{6.3} & \textbf{7.1} & \textbf{6.2} & \textbf{6.6} & \textbf{6.1} & \textbf{9.8} \\
\bottomrule
\end{tabular}
\end{adjustbox}
\end{table}

\begin{table}[H]
\centering
\small
\caption*{\textbf{Table S24.} \textbf{Angular error of the surface normals beyond range at \(640 \times 480\) (mean over the ten deciles).} }
\begin{adjustbox}{max width=\linewidth}
\begin{tabular}{lcccc}
\toprule
Method & Mean & Median & $< 11.25^\circ$ & $< 22.5^\circ$ \\
\midrule
LDCM & 36.3° & 23.0° & 34.5\% & 52.1\% \\
PriorDA & 62.9° & 59.2° & 3.1\% & 11.1\% \\
Any2Full & 43.2° & 36.2° & 9.8\% & 27.7\% \\
LingBot-Depth & 30.8° & 16.1° & 45.0\% & 60.9\% \\
LWLR & 42.4° & 33.5° & 27.3\% & 42.3\% \\
KNN & 74.5° & 77.1° & 3.8\% & 10.3\% \\
Poisson & 36.7° & 25.1° & 30.7\% & 49.9\% \\
Midas Touch & 47.7° & 31.3° & 28.1\% & 43.5\% \\
OASIS-DC & 39.2° & 25.6° & 32.5\% & 48.6\% \\
\midrule
\textbf{Ours} & \textbf{23.3°} & \textbf{9.8°} & \textbf{56.0\%} & \textbf{71.3\%} \\
\bottomrule
\end{tabular}
\end{adjustbox}
\end{table}

\section{Choice of Datasets and Scenes}

\textbf{C.1. Why the fixed-range benchmark is built on Taskonomy.} The task fixes the sensing range at \(R = 5\,\text{m}\) and asks how a method behaves as the beyond-range share of the image goes from 0 to 100\%. This needs views that contain geometry beyond 5 m in every proportion, from enough distinct places that no scene point is used twice. We applied the window rule of Sec. 4.1 unchanged (4:3 window centred on the principal point, horizontal field of view 40--60°, reference depth on at least 90\% of the window, ten deciles of the beyond-range share) to the indoor datasets commonly used for depth completion and counted, for each, the images that fall into some decile and the images available in its least populated decile:

\begin{table}[H]
\centering
\small
\begin{adjustbox}{max width=\linewidth}
\begin{tabular}{lcccc}
\toprule
Dataset & Images & More than 0.5\% of pixels beyond 5 m & Usable in some decile & Images in the sparsest decile \\
\midrule
ARKitScenes (Baruch et al., 2021) & 1,140 & 4 & 4 & 0 \\
DIODE indoor (Vasiljevic et al., 2019) & 325 & 152 & 122 & 4 \\
iBims-1 (Koch et al., 2018) & 100 & 47 & 37 & 1 \\
Tanks and Temples, Meetingroom (Knapitsch et al., 2017) & 371 & 371 & 370 & 2 \\
\bottomrule
\end{tabular}
\end{adjustbox}
\end{table}

ARKitScenes holds almost no geometry beyond 5 m (four images, all in the lowest decile); DIODE and iBims-1 leave some deciles with four images and one image; and Meetingroom, a single room filmed as a video, has two frames in its lowest decile. None can supply 28 views in each of the ten deciles. The seven Taskonomy buildings give 149,693 candidate windows from 70,421 views of 10,508 scene points, enough to draw 28 views in every decile of every building with each scene point used once.

\textbf{C.2. Why these seven buildings.} Deep sightlines require large rooms. We ranked the buildings by floor area per room, using the area and the number of rooms listed for each building in the metadata of the Gibson database (Xia et al., 2018), and took the seven highest-ranked buildings that are part of the Taskonomy release, before any method was run on them:

\begin{table}[H]
\centering
\small
\begin{adjustbox}{max width=\linewidth}
\begin{tabular}{lcccc}
\toprule
Building & Floor area (m$^2$) & Rooms & Area per room (m$^2$) & Rank among the 572 Gibson buildings \\
\midrule
\texttt{seatonville} & 2,832.6 & 3 & 944.2 & 1 \\
\texttt{ackermanville} & 499.5 & 1 & 499.5 & 5 \\
\texttt{gratz} & 861.9 & 2 & 431.0 & 6 \\
\texttt{kingfisher} & 730.7 & 2 & 365.4 & 7 \\
\texttt{schoolcraft} & 882.4 & 3 & 294.1 & 8 \\
\texttt{bettendorf} & 4,371.9 & 21 & 208.2 & 9 \\
\texttt{seiling} & 1,020.1 & 5 & 204.0 & 10 \\
\bottomrule
\end{tabular}
\end{adjustbox}
\end{table}

The buildings ranked 2 to 4 in the Gibson database are not part of the Taskonomy release, so these are the first seven of its 537 buildings; the median building of the release has 23 m\(^2\) per room. They comprise 319 to 3,056 scene points each.

\textbf{Why 28 views per decile.} What the benchmark guarantees is that every building contributes the same number of views to each of the ten 10\% bins, and 28 is the largest number for which this is possible. The views of a building are drawn jointly for its ten deciles, with a fixed seed, under the constraint that a scene point is used at most once, so the number is bounded by the building and the deciles with the fewest scene points. That building is \texttt{gratz}. It was chosen for its large rooms (two rooms of 431 m\(^2\) on average), and for the same reason little of it lies within 5 m of the camera: the median candidate window of \texttt{gratz} has 70\% of its pixels beyond range, and only 16\% of its windows have less than half. Of its 319 scene points, 141 offer any window in the five lowest deciles, which allows 28 views in each of them and not 29.

\textbf{C.3. Which datasets the methods were trained on.} A method counts as trained on a dataset if the dataset was used to train the method itself or a pretrained component that it uses in our evaluation. Table S25 lists this for the datasets of this paper, as stated in the publications of the methods and of their components.

\begin{table}[H]
\centering
\small
\caption*{\textbf{Table S25.} \textbf{Datasets used for training by each method (``yes'': used to train the method or a pretrained component that it uses in our evaluation).} }
\begin{adjustbox}{max width=\linewidth}
\begin{tabular}{lcccccc}
\toprule
Method & Taskonomy & ARKitScenes & DIODE & iBims-1 & Tanks and Temples & Stanford 2D-3D-S \\
\midrule
LDCM & – & – & – & – & – & – \\
PriorDA & – & – & – & – & – & – \\
Any2Full & – & – & – & – & – & – \\
LingBot-Depth & yes & yes & – & – & – & – \\
LWLR & yes & yes & – & – & – & – \\
KNN & yes & yes & – & – & – & – \\
Poisson & yes & yes & – & – & – & – \\
Midas Touch & yes & yes & – & – & – & – \\
OASIS-DC & yes & yes & – & – & – & – \\
\midrule
\textbf{Ours} & yes & yes & – & – & – & yes \\
\bottomrule
\end{tabular}
\end{adjustbox}
\end{table}

The competitive methods have generally been trained on Taskonomy, the source of the fixed-range benchmark, and Ours is one of them; only LDCM, PriorDA and Any2Full have not. Stanford 2D-3D-S, on which our network is trained, was used for training by none of the other methods; this choice is deliberate. To check that the comparison does not rest on what the methods have seen, the sets to look at are those that no method was trained on: DIODE indoor, iBims-1 and Tanks and Temples Meetingroom (Sec. 4.5). Of the three, Meetingroom is the most informative for our task: its room is larger and its depths are greater (the median reference depth of a frame is 4.8 m, against 2.39 m for DIODE indoor and 2.65 m for iBims-1), which is closest to the 5 m range of the main benchmark. C.4a evaluates it under the protocol of that benchmark, and C.4b gives all three sets with the range set per image.

\textbf{C.4a. Meetingroom under the fixed-range protocol.} The protocol of the main benchmark is applied to Meetingroom unchanged: \(R = 5\,\text{m}\) for every frame, and a frame belongs to the bin of its beyond-range share. All 171 eligible frames (C.4c) are used. Meetingroom is a single room, so the beyond-range share of its frames only lies between 13\% and 65\%, and the frames are spread unevenly over the bins (5 in \texttt{0–20}, 50 in \texttt{20–40}, 107 in \texttt{40–60}, 9 in \texttt{60–80}); the 28 views per decile of the main benchmark cannot be drawn (C.1), and the values of the bins with few frames are noisier. The score of a bin is the median over its frames (Table S26); the mean over the bins is given at every resolution in Table S27.

\begin{table}[H]
\centering
\small
\caption*{\textbf{Table S26.} \textbf{Meetingroom at a fixed range of 5 m: out-of-range AbsRel at \(640 \times 480\) per 20\% bin of the beyond-range share (number of frames in parentheses).} }
\begin{adjustbox}{max width=\linewidth}
\begin{tabular}{lccccc}
\toprule
Method & 0–20 (5) & 20–40 (50) & 40–60 (107) & 60–80 (9) & Mean \\
\midrule
LDCM & 0.105 & 0.209 & 0.225 & 0.211 & 0.188 \\
PriorDA & 0.471 & 0.404 & 0.393 & 0.401 & 0.417 \\
Any2Full & 0.076 & 0.196 & 0.239 & 0.266 & 0.194 \\
LingBot-Depth & 0.043 & 0.109 & 0.103 & 0.117 & 0.093 \\
LWLR & 0.093 & 0.214 & 0.231 & 0.268 & 0.202 \\
KNN & 0.340 & 0.364 & 0.403 & 0.405 & 0.378 \\
Poisson & 0.120 & 0.210 & 0.237 & 0.278 & 0.212 \\
Midas Touch & 0.330 & 0.345 & 0.371 & 0.327 & 0.344 \\
OASIS-DC & 0.102 & 0.148 & 0.160 & 0.193 & 0.151 \\
\midrule
\textbf{Ours} & \textbf{0.029} & \textbf{0.046} & \textbf{0.045} & \textbf{0.059} & \textbf{0.045} \\
\bottomrule
\end{tabular}
\end{adjustbox}
\end{table}

\begin{table}[H]
\centering
\small
\caption*{\textbf{Table S27.} \textbf{Meetingroom at a fixed range of 5 m: out-of-range AbsRel (mean over the bins) at every sensor-grid resolution.} }
\begin{adjustbox}{max width=\linewidth}
\begin{tabular}{lcccc}
\toprule
Method & $116 \times 92$ & $200 \times 150$ & $256 \times 192$ & $640 \times 480$ \\
\midrule
LDCM & 0.198 & 0.187 & 0.195 & 0.188 \\
PriorDA & 0.257 & 0.253 & 0.256 & 0.417 \\
Any2Full & 0.254 & 0.252 & 0.246 & 0.194 \\
LingBot-Depth & 0.132 & 0.110 & 0.103 & 0.093 \\
LWLR & 0.234 & 0.216 & 0.213 & 0.202 \\
KNN & 0.348 & 0.338 & 0.352 & 0.378 \\
Poisson & 0.211 & 0.208 & 0.210 & 0.212 \\
Midas Touch & 0.370 & 0.363 & 0.347 & 0.344 \\
OASIS-DC & 0.143 & 0.137 & 0.145 & 0.151 \\
\midrule
\textbf{Ours} & \textbf{0.056} & \textbf{0.049} & \textbf{0.048} & \textbf{0.045} \\
\bottomrule
\end{tabular}
\end{adjustbox}
\end{table}

Ours has the lowest error in every bin and at every resolution. At \(640 \times 480\) its AbsRel is 0.045, against 0.093 for the best baseline (LingBot-Depth); across the resolutions it lies between 0.045 and 0.056.

\textbf{C.4b. Other datasets, with the range set per image.} DIODE indoor and iBims-1, the other two sets that no method was trained on, do not contain enough geometry beyond 5 m to be evaluated at a fixed range (C.1). For them the range is set per image, so that every image supplies one case to each decile of the beyond-range share (C.4c). Meetingroom is evaluated in this way as well, so that it can be compared with the fixed-range result of C.4a, and so is ARKitScenes. The tables give the out-of-range AbsRel of the sets of Sec. 4.5: 28 images per set, one case per image and decile. The score of a set is the mean over the bins of the median over its cases of a bin, given at both bin widths: 20\% bins (56 cases per bin), the values quoted in Sec. 4.5, and 10\% bins (28 cases per bin). ARKitScenes is a very short-range set and is not part of the mean (D.2).

\begin{table}[H]
\centering
\small
\caption*{\textbf{Table S28.} \textbf{Out-of-range AbsRel on other datasets at \(116 \times 92\), 20\% bins.} }
\begin{adjustbox}{max width=\linewidth}
\begin{tabular}{lccccc}
\toprule
Method & DIODE indoor & iBims-1 & Meetingroom & Mean of the three & ARKitScenes \\
\midrule
LDCM & 0.281 & 0.133 & 0.257 & 0.224 & 0.075 \\
PriorDA & 0.179 & 0.219 & 0.302 & 0.233 & 0.116 \\
Any2Full & 0.177 & 0.213 & 0.299 & 0.229 & 0.119 \\
LingBot-Depth & 0.155 & 0.068 & 0.136 & 0.119 & 0.119 \\
LWLR & 0.183 & 0.149 & 0.279 & 0.204 & 0.039 \\
KNN & 0.318 & 0.283 & 0.362 & 0.321 & 0.125 \\
Poisson & 0.192 & 0.135 & 0.266 & 0.198 & 0.028 \\
Midas Touch & 0.220 & 0.512 & 0.377 & 0.370 & 0.462 \\
OASIS-DC & 0.158 & 0.090 & 0.198 & 0.149 & 0.026 \\
\midrule
\textbf{Ours} & \textbf{0.028} & \textbf{0.025} & \textbf{0.057} & \textbf{0.037} & \textbf{0.015} \\
\bottomrule
\end{tabular}
\end{adjustbox}
\end{table}

\begin{table}[H]
\centering
\small
\caption*{\textbf{Table S29.} \textbf{Out-of-range AbsRel on other datasets at \(116 \times 92\), 10\% bins.} }
\begin{adjustbox}{max width=\linewidth}
\begin{tabular}{lccccc}
\toprule
Method & DIODE indoor & iBims-1 & Meetingroom & Mean of the three & ARKitScenes \\
\midrule
LDCM & 0.296 & 0.132 & 0.256 & 0.228 & 0.072 \\
PriorDA & 0.180 & 0.223 & 0.301 & 0.235 & 0.117 \\
Any2Full & 0.177 & 0.216 & 0.293 & 0.229 & 0.121 \\
LingBot-Depth & 0.162 & 0.068 & 0.138 & 0.123 & 0.117 \\
LWLR & 0.185 & 0.159 & 0.280 & 0.208 & 0.038 \\
KNN & 0.327 & 0.301 & 0.363 & 0.330 & 0.125 \\
Poisson & 0.194 & 0.138 & 0.271 & 0.201 & 0.028 \\
Midas Touch & 0.221 & 0.505 & 0.377 & 0.368 & 0.470 \\
OASIS-DC & 0.161 & 0.087 & 0.199 & 0.149 & 0.026 \\
\midrule
\textbf{Ours} & \textbf{0.028} & \textbf{0.025} & \textbf{0.057} & \textbf{0.037} & \textbf{0.015} \\
\bottomrule
\end{tabular}
\end{adjustbox}
\end{table}

\begin{table}[H]
\centering
\small
\caption*{\textbf{Table S30.} \textbf{Out-of-range AbsRel on other datasets at \(200 \times 150\), 20\% bins.} }
\begin{adjustbox}{max width=\linewidth}
\begin{tabular}{lccccc}
\toprule
Method & DIODE indoor & iBims-1 & Meetingroom & Mean of the three & ARKitScenes \\
\midrule
LDCM & 0.265 & 0.131 & 0.255 & 0.217 & 0.059 \\
PriorDA & 0.174 & 0.216 & 0.298 & 0.229 & 0.113 \\
Any2Full & 0.173 & 0.205 & 0.294 & 0.224 & 0.121 \\
LingBot-Depth & 0.149 & 0.060 & 0.117 & 0.109 & 0.119 \\
LWLR & 0.174 & 0.131 & 0.261 & 0.189 & 0.034 \\
KNN & 0.381 & 0.290 & 0.362 & 0.344 & 0.135 \\
Poisson & 0.191 & 0.127 & 0.261 & 0.193 & 0.025 \\
Midas Touch & 0.216 & 0.501 & 0.360 & 0.359 & 0.429 \\
OASIS-DC & 0.151 & 0.077 & 0.189 & 0.139 & 0.024 \\
\midrule
\textbf{Ours} & \textbf{0.027} & \textbf{0.025} & \textbf{0.054} & \textbf{0.035} & \textbf{0.015} \\
\bottomrule
\end{tabular}
\end{adjustbox}
\end{table}

\begin{table}[H]
\centering
\small
\caption*{\textbf{Table S31.} \textbf{Out-of-range AbsRel on other datasets at \(200 \times 150\), 10\% bins.} }
\begin{adjustbox}{max width=\linewidth}
\begin{tabular}{lccccc}
\toprule
Method & DIODE indoor & iBims-1 & Meetingroom & Mean of the three & ARKitScenes \\
\midrule
LDCM & 0.272 & 0.136 & 0.265 & 0.224 & 0.057 \\
PriorDA & 0.176 & 0.219 & 0.299 & 0.231 & 0.114 \\
Any2Full & 0.171 & 0.210 & 0.290 & 0.224 & 0.123 \\
LingBot-Depth & 0.156 & 0.061 & 0.118 & 0.112 & 0.119 \\
LWLR & 0.178 & 0.138 & 0.264 & 0.194 & 0.033 \\
KNN & 0.394 & 0.293 & 0.369 & 0.352 & 0.135 \\
Poisson & 0.193 & 0.125 & 0.263 & 0.194 & 0.025 \\
Midas Touch & 0.219 & 0.488 & 0.358 & 0.355 & 0.428 \\
OASIS-DC & 0.155 & 0.077 & 0.184 & 0.139 & 0.023 \\
\midrule
\textbf{Ours} & \textbf{0.027} & \textbf{0.025} & \textbf{0.055} & \textbf{0.035} & \textbf{0.014} \\
\bottomrule
\end{tabular}
\end{adjustbox}
\end{table}

\begin{table}[H]
\centering
\small
\caption*{\textbf{Table S32.} \textbf{Out-of-range AbsRel on other datasets at \(256 \times 192\), 20\% bins.} }
\begin{adjustbox}{max width=\linewidth}
\begin{tabular}{lccccc}
\toprule
Method & DIODE indoor & iBims-1 & Meetingroom & Mean of the three & ARKitScenes \\
\midrule
LDCM & 0.235 & 0.120 & 0.256 & 0.203 & 0.054 \\
PriorDA & 0.175 & 0.215 & 0.301 & 0.230 & 0.113 \\
Any2Full & 0.171 & 0.201 & 0.292 & 0.221 & 0.121 \\
LingBot-Depth & 0.146 & 0.058 & 0.114 & 0.106 & 0.115 \\
LWLR & 0.171 & 0.121 & 0.257 & 0.183 & 0.031 \\
KNN & 0.373 & 0.302 & 0.375 & 0.350 & 0.141 \\
Poisson & 0.190 & 0.123 & 0.266 & 0.193 & 0.025 \\
Midas Touch & 0.211 & 0.488 & 0.358 & 0.352 & 0.437 \\
OASIS-DC & 0.148 & 0.070 & 0.183 & 0.134 & 0.023 \\
\midrule
\textbf{Ours} & \textbf{0.026} & \textbf{0.025} & \textbf{0.053} & \textbf{0.035} & \textbf{0.015} \\
\bottomrule
\end{tabular}
\end{adjustbox}
\end{table}

\begin{table}[H]
\centering
\small
\caption*{\textbf{Table S33.} \textbf{Out-of-range AbsRel on other datasets at \(256 \times 192\), 10\% bins.} }
\begin{adjustbox}{max width=\linewidth}
\begin{tabular}{lccccc}
\toprule
Method & DIODE indoor & iBims-1 & Meetingroom & Mean of the three & ARKitScenes \\
\midrule
LDCM & 0.254 & 0.126 & 0.262 & 0.214 & 0.052 \\
PriorDA & 0.173 & 0.220 & 0.302 & 0.231 & 0.113 \\
Any2Full & 0.169 & 0.206 & 0.289 & 0.222 & 0.122 \\
LingBot-Depth & 0.152 & 0.060 & 0.116 & 0.109 & 0.116 \\
LWLR & 0.174 & 0.127 & 0.262 & 0.187 & 0.031 \\
KNN & 0.376 & 0.308 & 0.376 & 0.353 & 0.141 \\
Poisson & 0.188 & 0.121 & 0.267 & 0.192 & 0.025 \\
Midas Touch & 0.213 & 0.477 & 0.359 & 0.350 & 0.435 \\
OASIS-DC & 0.151 & 0.072 & 0.183 & 0.135 & 0.023 \\
\midrule
\textbf{Ours} & \textbf{0.027} & \textbf{0.024} & \textbf{0.054} & \textbf{0.035} & \textbf{0.015} \\
\bottomrule
\end{tabular}
\end{adjustbox}
\end{table}

\begin{table}[H]
\centering
\small
\caption*{\textbf{Table S34.} \textbf{Out-of-range AbsRel on other datasets at \(640 \times 480\), 20\% bins.} }
\begin{adjustbox}{max width=\linewidth}
\begin{tabular}{lccccc}
\toprule
Method & DIODE indoor & iBims-1 & Meetingroom & Mean of the three & ARKitScenes \\
\midrule
LDCM & 0.193 & 0.097 & 0.245 & 0.178 & 0.038 \\
PriorDA & 0.273 & 0.281 & 0.413 & 0.322 & 0.180 \\
Any2Full & 0.150 & 0.172 & 0.251 & 0.191 & 0.103 \\
LingBot-Depth & 0.140 & 0.055 & 0.106 & 0.100 & 0.117 \\
LWLR & 0.162 & 0.090 & 0.249 & 0.167 & 0.028 \\
KNN & 0.561 & 0.327 & 0.392 & 0.427 & 0.147 \\
Poisson & 0.186 & 0.107 & 0.260 & 0.184 & 0.026 \\
Midas Touch & 0.202 & 0.458 & 0.352 & 0.337 & 0.417 \\
OASIS-DC & 0.130 & 0.054 & 0.178 & 0.121 & 0.022 \\
\midrule
\textbf{Ours} & \textbf{0.027} & \textbf{0.025} & \textbf{0.051} & \textbf{0.034} & \textbf{0.014} \\
\bottomrule
\end{tabular}
\end{adjustbox}
\end{table}

\begin{table}[H]
\centering
\small
\caption*{\textbf{Table S35.} \textbf{Out-of-range AbsRel on other datasets at \(640 \times 480\), 10\% bins.} }
\begin{adjustbox}{max width=\linewidth}
\begin{tabular}{lccccc}
\toprule
Method & DIODE indoor & iBims-1 & Meetingroom & Mean of the three & ARKitScenes \\
\midrule
LDCM & 0.195 & 0.101 & 0.245 & 0.181 & 0.041 \\
PriorDA & 0.271 & 0.284 & 0.415 & 0.323 & 0.179 \\
Any2Full & 0.148 & 0.172 & 0.250 & 0.190 & 0.105 \\
LingBot-Depth & 0.155 & 0.057 & 0.107 & 0.106 & 0.118 \\
LWLR & 0.168 & 0.089 & 0.252 & 0.170 & 0.028 \\
KNN & 0.570 & 0.345 & 0.396 & 0.437 & 0.147 \\
Poisson & 0.185 & 0.107 & 0.265 & 0.186 & 0.026 \\
Midas Touch & 0.202 & 0.454 & 0.347 & 0.334 & 0.432 \\
OASIS-DC & 0.135 & 0.058 & 0.186 & 0.126 & 0.022 \\
\midrule
\textbf{Ours} & \textbf{0.027} & \textbf{0.025} & \textbf{0.051} & \textbf{0.034} & \textbf{0.014} \\
\bottomrule
\end{tabular}
\end{adjustbox}
\end{table}

\textbf{C.4c. How the images are selected and the range is set.} This part gives the details behind C.4a and C.4b. As the table of C.1 shows, DIODE indoor, iBims-1 and Meetingroom cannot populate the ten deciles at a fixed 5 m range. In C.4b the range is therefore set per image: for a target beyond-range share \(h \in \{5\%, 15\%, \dots, 95\%\}\), \(R\) is the \((1-h)\) quantile of the valid reference depth of that image, so that each image contributes one case to every decile and the range varies from below 1 m to above 8 m. An image is eligible if it has a calibrated camera and reference depth of at most 10 m on at least 90\% of its centred 4:3 window, the same validity threshold as in the fixed-range benchmark. For C.4b, 28 of the eligible images of a set are selected, in the order of the dataset at an even stride and without any random draw; C.4a uses all eligible frames of Meetingroom:

\begin{table}[H]
\centering
\small
\begin{adjustbox}{max width=\linewidth}
\begin{tabular}{lcccl}
\toprule
Set & Images & Eligible & Selected & Reference depth \\
\midrule
DIODE indoor, validation & 325 & 262 & 28 & stationary laser scanner \\
iBims-1 & 100 & 72 & 28 & stationary laser scanner \\
Tanks and Temples, Meetingroom & 371 & 171 & 28 & industrial laser scanner \\
\bottomrule
\end{tabular}
\end{adjustbox}
\end{table}

The number 28 is that of the fixed-range benchmark, for the same reason: it is the number of views that can be guaranteed in every decile of every building (C.2). Since each image here contributes one case to every decile, 28 images give a set 28 cases per decile, so that a set counts exactly as much as a building and both experiments are aggregated over cells of the same size, although every set has more eligible images than that.

A fourth set, ARKitScenes, is evaluated under the same protocol but reported separately (D.2). Of the seven Tanks and Temples scenes with laser reference, only Meetingroom is used: it is the only indoor scene among those with a calibrated camera model and a reference that passes a visible-surface audit.

\section{Further Results}

This appendix collects results that the main text cites but does not show: the error by distance (D.1), the datasets that are reported separately or not used (D.2), PromptDA (D.3), and the contribution of each component of the method (D.4).

\textbf{D.1. Error by distance.} The main text scores a view by the mean error over its beyond-range pixels. Here all beyond-range pixels of the 1,960 views are pooled and grouped by the ratio \(z/R\) of their reference depth to the sensing range. For every group the tables give the AbsRel and, as a measure of the tail, the 95.45\% quantile of the per-pixel absolute relative error \(|\hat{z} - z| / z\).

\begin{table}[H]
\centering
\small
\caption*{\textbf{Table S36.} \textbf{Out-of-range AbsRel by distance \(z/R\) at \(116 \times 92\).} }
\begin{adjustbox}{max width=\linewidth}
\begin{tabular}{lccccc}
\toprule
Method & 1–1.25 & 1.25–1.5 & 1.5–2 & 2–3 & $> 3$ \\
\midrule
LDCM & 0.109 & 0.213 & 0.277 & 0.346 & 0.399 \\
PriorDA & 0.139 & 0.309 & 0.446 & 0.595 & 0.743 \\
Any2Full & 0.140 & 0.298 & 0.590 & 0.562 & 0.713 \\
LingBot-Depth & 0.082 & 0.150 & 0.172 & 0.185 & 0.220 \\
LWLR & 0.121 & 0.247 & 0.355 & 0.472 & 0.573 \\
KNN & 0.224 & 0.471 & 0.635 & 0.725 & 0.837 \\
Poisson & 0.135 & 0.246 & 0.319 & 0.397 & 0.468 \\
Midas Touch & 0.232 & 0.368 & 0.477 & 0.468 & 0.305 \\
OASIS-DC & 0.095 & 0.164 & 0.205 & 0.313 & 0.546 \\
\midrule
\textbf{Ours} & \textbf{0.043} & \textbf{0.065} & \textbf{0.080} & \textbf{0.106} & \textbf{0.127} \\
\bottomrule
\end{tabular}
\end{adjustbox}
\end{table}

\begin{table}[H]
\centering
\small
\caption*{\textbf{Table S37.} \textbf{95.45\% quantile of the per-pixel absolute relative error by distance \(z/R\) at \(116 \times 92\).} }
\begin{adjustbox}{max width=\linewidth}
\begin{tabular}{lccccc}
\toprule
Method & 1–1.25 & 1.25–1.5 & 1.5–2 & 2–3 & $> 3$ \\
\midrule
LDCM & 0.573 & 0.688 & 0.743 & 0.772 & 0.823 \\
PriorDA & 0.448 & 0.628 & 0.693 & 0.772 & 0.858 \\
Any2Full & 0.407 & 0.552 & 0.647 & 0.718 & 0.838 \\
LingBot-Depth & 0.432 & 0.613 & 0.682 & 0.708 & 0.753 \\
LWLR & 0.477 & 0.642 & 0.728 & 0.797 & 0.858 \\
KNN & 0.662 & 0.812 & 0.873 & 0.902 & 0.963 \\
Poisson & 0.472 & 0.598 & 0.672 & 0.738 & 0.802 \\
Midas Touch & 0.868 & 1.117 & 1.248 & 0.917 & 0.858 \\
OASIS-DC & 0.383 & 0.517 & 0.603 & 0.693 & 0.792 \\
\midrule
\textbf{Ours} & \textbf{0.168} & \textbf{0.263} & \textbf{0.362} & \textbf{0.508} & \textbf{0.573} \\
\bottomrule
\end{tabular}
\end{adjustbox}
\end{table}

\begin{table}[H]
\centering
\small
\caption*{\textbf{Table S38.} \textbf{Out-of-range AbsRel by distance \(z/R\) at \(200 \times 150\).} }
\begin{adjustbox}{max width=\linewidth}
\begin{tabular}{lccccc}
\toprule
Method & 1–1.25 & 1.25–1.5 & 1.5–2 & 2–3 & $> 3$ \\
\midrule
LDCM & 0.103 & 0.203 & 0.265 & 0.334 & 0.387 \\
PriorDA & 0.134 & 0.301 & 0.437 & 0.588 & 0.738 \\
Any2Full & 0.138 & 0.294 & 0.502 & 0.557 & 0.711 \\
LingBot-Depth & 0.076 & 0.137 & 0.158 & 0.171 & 0.210 \\
LWLR & 0.109 & 0.225 & 0.326 & 0.440 & 0.532 \\
KNN & 0.220 & 0.484 & 0.663 & 0.748 & 0.855 \\
Poisson & 0.125 & 0.227 & 0.292 & 0.363 & 0.421 \\
Midas Touch & 0.225 & 0.369 & 0.474 & 0.468 & 0.317 \\
OASIS-DC & 0.086 & 0.147 & 0.180 & 0.290 & 0.535 \\
\midrule
\textbf{Ours} & \textbf{0.044} & \textbf{0.068} & \textbf{0.082} & \textbf{0.108} & \textbf{0.130} \\
\bottomrule
\end{tabular}
\end{adjustbox}
\end{table}

\begin{table}[H]
\centering
\small
\caption*{\textbf{Table S39.} \textbf{95.45\% quantile of the per-pixel absolute relative error by distance \(z/R\) at \(200 \times 150\).} }
\begin{adjustbox}{max width=\linewidth}
\begin{tabular}{lccccc}
\toprule
Method & 1–1.25 & 1.25–1.5 & 1.5–2 & 2–3 & $> 3$ \\
\midrule
LDCM & 0.557 & 0.672 & 0.728 & 0.758 & 0.812 \\
PriorDA & 0.422 & 0.593 & 0.667 & 0.753 & 0.853 \\
Any2Full & 0.388 & 0.527 & 0.628 & 0.703 & 0.838 \\
LingBot-Depth & 0.412 & 0.603 & 0.667 & 0.698 & 0.743 \\
LWLR & 0.468 & 0.623 & 0.723 & 0.792 & 0.853 \\
KNN & 0.662 & 0.818 & 0.878 & 0.907 & 0.968 \\
Poisson & 0.463 & 0.588 & 0.657 & 0.723 & 0.792 \\
Midas Touch & 0.863 & 1.093 & 1.238 & 0.917 & 0.868 \\
OASIS-DC & 0.372 & 0.503 & 0.578 & 0.677 & 0.777 \\
\midrule
\textbf{Ours} & \textbf{0.172} & \textbf{0.273} & \textbf{0.362} & \textbf{0.508} & \textbf{0.573} \\
\bottomrule
\end{tabular}
\end{adjustbox}
\end{table}

\begin{table}[H]
\centering
\small
\caption*{\textbf{Table S40.} \textbf{Out-of-range AbsRel by distance \(z/R\) at \(256 \times 192\).} }
\begin{adjustbox}{max width=\linewidth}
\begin{tabular}{lccccc}
\toprule
Method & 1–1.25 & 1.25–1.5 & 1.5–2 & 2–3 & $> 3$ \\
\midrule
LDCM & 0.100 & 0.199 & 0.260 & 0.325 & 0.380 \\
PriorDA & 0.133 & 0.297 & 0.434 & 0.584 & 0.735 \\
Any2Full & 0.136 & 0.290 & 0.462 & 0.554 & 0.709 \\
LingBot-Depth & 0.074 & 0.134 & 0.154 & 0.168 & 0.208 \\
LWLR & 0.104 & 0.215 & 0.314 & 0.425 & 0.512 \\
KNN & 0.220 & 0.465 & 0.651 & 0.756 & 0.855 \\
Poisson & 0.122 & 0.221 & 0.283 & 0.350 & 0.405 \\
Midas Touch & 0.221 & 0.365 & 0.471 & 0.466 & 0.318 \\
OASIS-DC & 0.083 & 0.141 & 0.172 & 0.282 & 0.530 \\
\midrule
\textbf{Ours} & \textbf{0.045} & \textbf{0.068} & \textbf{0.083} & \textbf{0.109} & \textbf{0.132} \\
\bottomrule
\end{tabular}
\end{adjustbox}
\end{table}

\begin{table}[H]
\centering
\small
\caption*{\textbf{Table S41.} \textbf{95.45\% quantile of the per-pixel absolute relative error by distance \(z/R\) at \(256 \times 192\).} }
\begin{adjustbox}{max width=\linewidth}
\begin{tabular}{lccccc}
\toprule
Method & 1–1.25 & 1.25–1.5 & 1.5–2 & 2–3 & $> 3$ \\
\midrule
LDCM & 0.537 & 0.667 & 0.713 & 0.748 & 0.802 \\
PriorDA & 0.407 & 0.578 & 0.647 & 0.738 & 0.848 \\
Any2Full & 0.383 & 0.517 & 0.618 & 0.698 & 0.833 \\
LingBot-Depth & 0.403 & 0.593 & 0.662 & 0.693 & 0.743 \\
LWLR & 0.463 & 0.618 & 0.718 & 0.787 & 0.848 \\
KNN & 0.662 & 0.812 & 0.878 & 0.912 & 1.002 \\
Poisson & 0.458 & 0.583 & 0.652 & 0.718 & 0.787 \\
Midas Touch & 0.863 & 1.107 & 1.238 & 0.917 & 0.868 \\
OASIS-DC & 0.367 & 0.492 & 0.568 & 0.667 & 0.772 \\
\midrule
\textbf{Ours} & \textbf{0.172} & \textbf{0.273} & \textbf{0.362} & \textbf{0.508} & \textbf{0.573} \\
\bottomrule
\end{tabular}
\end{adjustbox}
\end{table}

\begin{table}[H]
\centering
\small
\caption*{\textbf{Table S42.} \textbf{Out-of-range AbsRel by distance \(z/R\) at \(640 \times 480\).} }
\begin{adjustbox}{max width=\linewidth}
\begin{tabular}{lccccc}
\toprule
Method & 1–1.25 & 1.25–1.5 & 1.5–2 & 2–3 & $> 3$ \\
\midrule
LDCM & 0.092 & 0.187 & 0.247 & 0.313 & 0.370 \\
PriorDA & 0.222 & 0.366 & 0.486 & 0.618 & 0.755 \\
Any2Full & 0.115 & 0.250 & 0.434 & 0.524 & 0.690 \\
LingBot-Depth & 0.071 & 0.128 & 0.149 & 0.162 & 0.203 \\
LWLR & 0.097 & 0.200 & 0.291 & 0.396 & 0.473 \\
KNN & 0.228 & 0.494 & 0.665 & 0.788 & 0.857 \\
Poisson & 0.116 & 0.208 & 0.266 & 0.328 & 0.378 \\
Midas Touch & 0.216 & 0.365 & 0.472 & 0.469 & 0.326 \\
OASIS-DC & 0.079 & 0.134 & 0.160 & 0.272 & 0.525 \\
\midrule
\textbf{Ours} & \textbf{0.046} & \textbf{0.072} & \textbf{0.088} & \textbf{0.114} & \textbf{0.137} \\
\bottomrule
\end{tabular}
\end{adjustbox}
\end{table}

\begin{table}[H]
\centering
\small
\caption*{\textbf{Table S43.} \textbf{95.45\% quantile of the per-pixel absolute relative error by distance \(z/R\) at \(640 \times 480\).} }
\begin{adjustbox}{max width=\linewidth}
\begin{tabular}{lccccc}
\toprule
Method & 1–1.25 & 1.25–1.5 & 1.5–2 & 2–3 & $> 3$ \\
\midrule
LDCM & 0.512 & 0.657 & 0.698 & 0.748 & 0.802 \\
PriorDA & 0.508 & 0.618 & 0.677 & 0.753 & 0.858 \\
Any2Full & 0.333 & 0.463 & 0.568 & 0.672 & 0.823 \\
LingBot-Depth & 0.393 & 0.588 & 0.657 & 0.682 & 0.733 \\
LWLR & 0.448 & 0.608 & 0.708 & 0.782 & 0.838 \\
KNN & 0.662 & 0.818 & 0.893 & 0.932 & 1.002 \\
Poisson & 0.443 & 0.568 & 0.642 & 0.708 & 0.777 \\
Midas Touch & 0.848 & 0.993 & 1.232 & 0.912 & 0.873 \\
OASIS-DC & 0.357 & 0.477 & 0.557 & 0.662 & 0.768 \\
\midrule
\textbf{Ours} & \textbf{0.177} & \textbf{0.282} & \textbf{0.378} & \textbf{0.512} & \textbf{0.583} \\
\bottomrule
\end{tabular}
\end{adjustbox}
\end{table}

\textbf{D.2. Other datasets: discussion.} \emph{A very short-range set: ARKitScenes.} ARKitScenes (validation split: 1,141 frames, 255 eligible videos, 28 videos selected at an even stride with one frame each; stationary laser scanner reference) consists of close-up views of small rooms: the median range under the protocol of C.4c falls from 1.65 m at \(h = 5\%\) to 0.82 m at \(h = 95\%\), several times shorter than in any other set. Such scenes are far from the regime the method is designed for---the unobserved part lies a few tens of centimetres behind the range---so we do not average them with the three sets above; they are reported on their own to show that the method remains applicable at very short range. ScanNet++ (Yeshwanth et al., 2023) is of the same kind; since such data are not our main evaluation, one set of this kind is included.

\emph{Sets that are not used.} \emph{ETH3D} (Schöps et al., 2017). Its laser reference leaves large parts of the image without depth. Under the eligibility rule above, the share of the window without reference depth is, for the seven indoor scenes:

\begin{table}[H]
\centering
\small
\begin{adjustbox}{max width=\linewidth}
\begin{tabular}{lcccc}
\toprule
Scene & Images & Missing, mean & Missing, median & Eligible images \\
\midrule
delivery\_area & 44 & 37.3\% & 41.1\% & 0 \\
kicker & 31 & 30.1\% & 30.6\% & 0 \\
pipes & 14 & 29.0\% & 27.6\% & 0 \\
terrains & 42 & 25.0\% & 22.7\% & 2 \\
office & 26 & 23.6\% & 24.8\% & 3 \\
relief & 31 & 17.6\% & 12.8\% & 4 \\
relief\_2 & 31 & 16.4\% & 12.4\% & 13 \\
All indoor & 219 & 26.0\% & 25.3\% & 22 \\
\bottomrule
\end{tabular}
\end{adjustbox}
\end{table}

Only 22 of 219 images are eligible, 17 of them from two captures of the same site, which does not give 28 distinct views. \emph{NYUv2} (Silberman et al., 2012). Its reference depth comes from a consumer structured-light sensor: it is noisy, and its holes are filled by heuristic post-processing rather than measured (Chen et al., 2017). Later benchmarks were built with laser scanners for this reason---DIODE notes that such depth does not necessarily correspond to the true scene depth (Vasiljevic et al., 2019), and iBims-1 was motivated by the insufficient quality of the available reference data (Koch et al., 2018). Since our evaluation measures a bias of a few percent in the far field, we restrict it to sets with laser or dense scan reference.

\textbf{D.3. PromptDA.} PromptDA (Lin et al., 2025) takes a low-resolution depth map as a prompt, which is the form of our sensor grid, so we ran it on the benchmark with its released ViT-L weights. Our \(480 \times 640\) views are resized to \(476 \times 630\), the nearest size whose sides are multiples of its patch size of 14; the sensor grid is given as the prompt at its own resolution, with zeros in the cells without a return, exactly as the other methods receive it; and the output is resized back to \(480 \times 640\). Beyond the range its output stays close to zero, at every resolution and in every decile (Table S44), so that its AbsRel is close to one: the model was released for prompts that cover the whole image, and where the grid is empty it reproduces the empty prompt and does not extrapolate. The same happens on the other datasets of Sec. 4.5, ARKitScenes included (Table S45). It is therefore reported here and not among the baselines of the main text.

\begin{table}[H]
\centering
\small
\caption*{\textbf{Table S44.} \textbf{Out-of-range AbsRel of PromptDA across beyond-range area deciles, at every sensor-grid resolution.} }
\begin{adjustbox}{max width=\linewidth}
\begin{tabular}{lccccccccccc}
\toprule
Sensor grid & 0–10 & 10–20 & 20–30 & 30–40 & 40–50 & 50–60 & 60–70 & 70–80 & 80–90 & 90–100 & Mean \\
\midrule
$116 \times 92$ & 0.937 & 0.976 & 0.987 & 0.992 & 0.995 & 0.996 & 0.997 & 0.998 & 0.998 & 0.999 & 0.988 \\
$200 \times 150$ & 0.962 & 0.985 & 0.992 & 0.995 & 0.997 & 0.997 & 0.998 & 0.998 & 0.999 & 0.999 & 0.992 \\
$256 \times 192$ & 0.969 & 0.989 & 0.994 & 0.996 & 0.997 & 0.998 & 0.998 & 0.999 & 0.999 & 0.999 & 0.994 \\
$640 \times 480$ & 0.981 & 0.994 & 0.996 & 0.998 & 0.998 & 0.998 & 0.999 & 0.999 & 0.999 & 0.999 & 0.996 \\
\bottomrule
\end{tabular}
\end{adjustbox}
\end{table}

\begin{table}[H]
\centering
\small
\caption*{\textbf{Table S45.} \textbf{Out-of-range AbsRel of PromptDA on the other datasets (mean over the ten deciles), at every sensor-grid resolution.} }
\begin{adjustbox}{max width=\linewidth}
\begin{tabular}{lcccc}
\toprule
Dataset & $116 \times 92$ & $200 \times 150$ & $256 \times 192$ & $640 \times 480$ \\
\midrule
DIODE indoor & 0.978 & 0.989 & 0.991 & 0.996 \\
iBims-1 & 0.966 & 0.981 & 0.985 & 0.991 \\
Meetingroom & 0.970 & 0.981 & 0.984 & 0.990 \\
ARKitScenes & 0.980 & 0.988 & 0.990 & 0.995 \\
\bottomrule
\end{tabular}
\end{adjustbox}
\end{table}

\textbf{D.4. Contribution of each component.} The method has three components: the coverage-quantile boundary alignment (Eq. 4), the network, and the range-censoring bound (Eq. 14). Let \(E\) be the out-of-range AbsRel of the full method in the protocol of the main text (20\% bins), and \(E_{-c}\) the same score with component \(c\) removed and the weights unchanged. Without the network, the prediction is the coverage-aligned structure under the bound. Without the bound, the prediction is not clamped at \(R\) on the non-return pixels. Without the coverage alignment, the level of the structure is set by the metric scale that MoGe-3 predicts, in place of Eq. (4). We define the contribution of component \(c\) as its share of the three losses,

\begin{equation}
s_c = \frac{E_{-c} - E}{\sum_{c' \in \mathcal{C}} \left(E_{-c'} - E\right)},
\tag{D.1}
\end{equation}

where \(\mathcal{C}\) is the set of the three components, so that the contributions sum to one (Table S46).

\begin{table}[H]
\centering
\small
\caption*{\textbf{Table S46.} \textbf{Contribution of each component (Eq. D.1) at every sensor-grid resolution.} }
\begin{adjustbox}{max width=\linewidth}
\begin{tabular}{lcccc}
\toprule
Component & $116 \times 92$ & $200 \times 150$ & $256 \times 192$ & $640 \times 480$ \\
\midrule
Network & 17.1\% & 18.1\% & 21.4\% & 26.4\% \\
Range-censoring bound & 33.5\% & 36.5\% & 37.2\% & 43.4\% \\
Coverage-quantile alignment & 49.4\% & 45.4\% & 41.4\% & 30.2\% \\
\bottomrule
\end{tabular}
\end{adjustbox}
\end{table}

The denser the sensor grid, the larger the contribution of the network (17.1\%, 18.1\%, 21.4\%, 26.4\%): our reading is that a denser near-field grid gives more accurate anchors and local planes \((\hat{D}_q, \gamma_q)\), so that the network can carry stronger coplanarity and ratio constraints into the far field. The coarser the sensor grid, the larger the contribution of the coverage alignment (30.2\%, 41.4\%, 45.4\%, 49.4\%): we believe that when the near-field anchors are sparse, the global quantile level carries more of the estimate.

\section{Mobile Depth Sensors and Qualitative Results}

\textbf{E.1. Depth sensors of mobile devices.} The four sensor-grid resolutions of Sec. 4.1 are those of the following devices and interfaces; the photo depth of AVFoundation is listed for comparison and exceeds the resolution of our images. For the direct time-of-flight (dToF) sensors the resolution is that of the SPAD array; for the indirect time-of-flight (iToF) sensors it is the pixel resolution of the sensor.

\begin{table}[H]
\centering
\small
\begin{adjustbox}{max width=\linewidth}
\begin{tabular}{llcccl}
\toprule
Device or interface & Sensor & Principle & Resolution & Cells & Source \\
\midrule
iPhone 15 Pro & Sony IMX591 & dToF & $116 \times 92$ & 10,672 & Bonanno (2024) \\
iPad Pro (2020) & Sony SPAD array & dToF & $200 \times 150$ & 30,000 & Shukri (2021) \\
ARKit depth map & — & — & $256 \times 192$ & 49,152 & Baruch et al. (2021) \\
AVFoundation LiDAR depth camera, photo & — & — & $768 \times 576$ & 442,368 & Apple (2022) \\
Samsung Galaxy S20+ & Sony IMX516 & iToF & $640 \times 480$ & 307,200 & Fontaine (2020) \\
Meizu 17 Pro & Samsung S5K33D & iToF & $640 \times 480$ & 307,200 & TechInsights (2020) \\
\bottomrule
\end{tabular}
\end{adjustbox}
\end{table}

The nominal range of these sensors is 5 m: Apple specifies the LiDAR Scanner of the 2020 iPad Pro for distances of up to 5 m (Apple, 2020), and Samsung specifies the ISOCELL Vizion 33D for 0.2--5 m (Samsung Electronics, 2020). We take \(R = 5\,\text{m}\) as the sensing range on this basis; it is the specified range of the hardware, not a statement about where a particular software depth stream is cut off.

\textbf{E.2. Why in-range accuracy is not evaluated.} The paper evaluates depth beyond the sensing range only. Within the range, the devices of E.1 already deliver metric depth at least as dense as the \(640 \times 480\) images of our benchmark, so that an in-range comparison would measure how a method reproduces values it is given.

\emph{Indirect time-of-flight sensors.} The sensors of the Samsung Galaxy S20+ and the Meizu 17 Pro have \(640 \times 480\) pixels (Fontaine, 2020; TechInsights, 2020). At this resolution the sensor grid coincides with the image: every in-range pixel carries a measurement, any method can copy the returned values there, and the methods differ only beyond the range.

\emph{Direct time-of-flight sensors.} The SPAD arrays of Apple devices are far coarser (\(116 \times 92\) and \(200 \times 150\); E.1), but applications do not receive the array. ARKit delivers a \(256 \times 192\) depth map with a per-pixel confidence (Apple, 2021), and since iOS 15.4 the LiDAR depth camera of AVFoundation delivers absolute depth of up to \(320 \times 240\) while streaming and up to \(768 \times 576\) for photo capture, obtained by fusing the sparse LiDAR output with the colour image of the wide-angle camera in a learned model (Apple, 2022). This interface is supported on the iPhone 12 Pro and later compatible models, the 11-inch iPad Pro (3rd generation) and later, and the 12.9-inch iPad Pro (5th generation) and later (Apple, 2026). The photo depth map is larger than our evaluation images. We evaluate at \(640 \times 480\) and not at this higher resolution because the Taskonomy images are themselves not high-resolution. Filling the range between the physical returns is thus done by the device itself; the depth that the same interfaces compute from several cameras is relative, disparity-based depth (Apple, 2022) and carries no metric scale.

In every case the application receives dense in-range depth from the device, and none of these interfaces provides depth beyond the range of the sensor. That part is the subject of this paper, and it is what all experiments measure. The coarser sensor grids of Sec. 4.1 are included to show that the result does not depend on how densely the range is sampled, not to pose an in-range completion task.

\textbf{E.3. Qualitative results at the 5 m range.} Fig. 2 of the main text shows a single view. Figures S1 and S2 show one image of each of the seven buildings of the main benchmark and one of Meetingroom, at the \(640 \times 480\) sensor grid and \(R = 5\,\text{m}\). The image is fixed by the dataset alone, so that anyone who downloads it obtains the same one: the image files of a building (for Meetingroom, its frames) are sorted by name, and the middle file is taken (of two middle files, the later one). Because the image is fixed by its position, the criteria by which views are admitted to the evaluation are not applied here: replacing an image that fails them would be a choice, which this rule is meant to exclude. Three images would not have been admitted. The Meetingroom and ARKitScenes images have reference depth on 89\% and 87\% of their windows, below the 90\% required for the evaluation (C.4c), and the \texttt{seatonville} image has only 3\% of its pixels beyond range. They are shown nonetheless, and no image was exchanged for another. From a Taskonomy image the centred 4:3 window is cut as in the benchmark, with the widest admissible field of view. The table lists the images of this and the next part.

\begin{table}[H]
\centering
\small
\begin{adjustbox}{max width=\linewidth}
\begin{tabular}{lcclc}
\toprule
Dataset & Image files & Position of the image & Image & Range \\
\midrule
\texttt{ackermanville} & 3,862 & 1,932 & point 297, view 1 & 5 m \\
\texttt{bettendorf} & 30,585 & 15,293 & point 2377, view 5 & 5 m \\
\texttt{gratz} & 5,299 & 2,650 & point 312, view 5 & 5 m \\
\texttt{kingfisher} & 6,509 & 3,255 & point 384, view 12 & 5 m \\
\texttt{schoolcraft} & 9,751 & 4,876 & point 368, view 4 & 5 m \\
\texttt{seatonville} & 20,788 & 10,395 & point 2408, view 0 & 5 m \\
\texttt{seiling} & 16,535 & 8,268 & point 227, view 6 & 5 m \\
Tanks and Temples, Meetingroom & 371 & 186 & frame 000186 & 5 m; 4.8 m \\
DIODE indoor, validation & 325 & 163 & scene 00020, scan 00186, image 220-040 & 1.6 m \\
iBims-1 & 100 & 51 & livingroom 04 & 3.7 m \\
ARKitScenes, validation & 1,141 & 571 & video 45663154 & 1.4 m \\
\bottomrule
\end{tabular}
\end{adjustbox}
\end{table}

\begin{figure}[p]
\centering
\includegraphics[width=\linewidth,height=0.82\textheight,keepaspectratio]{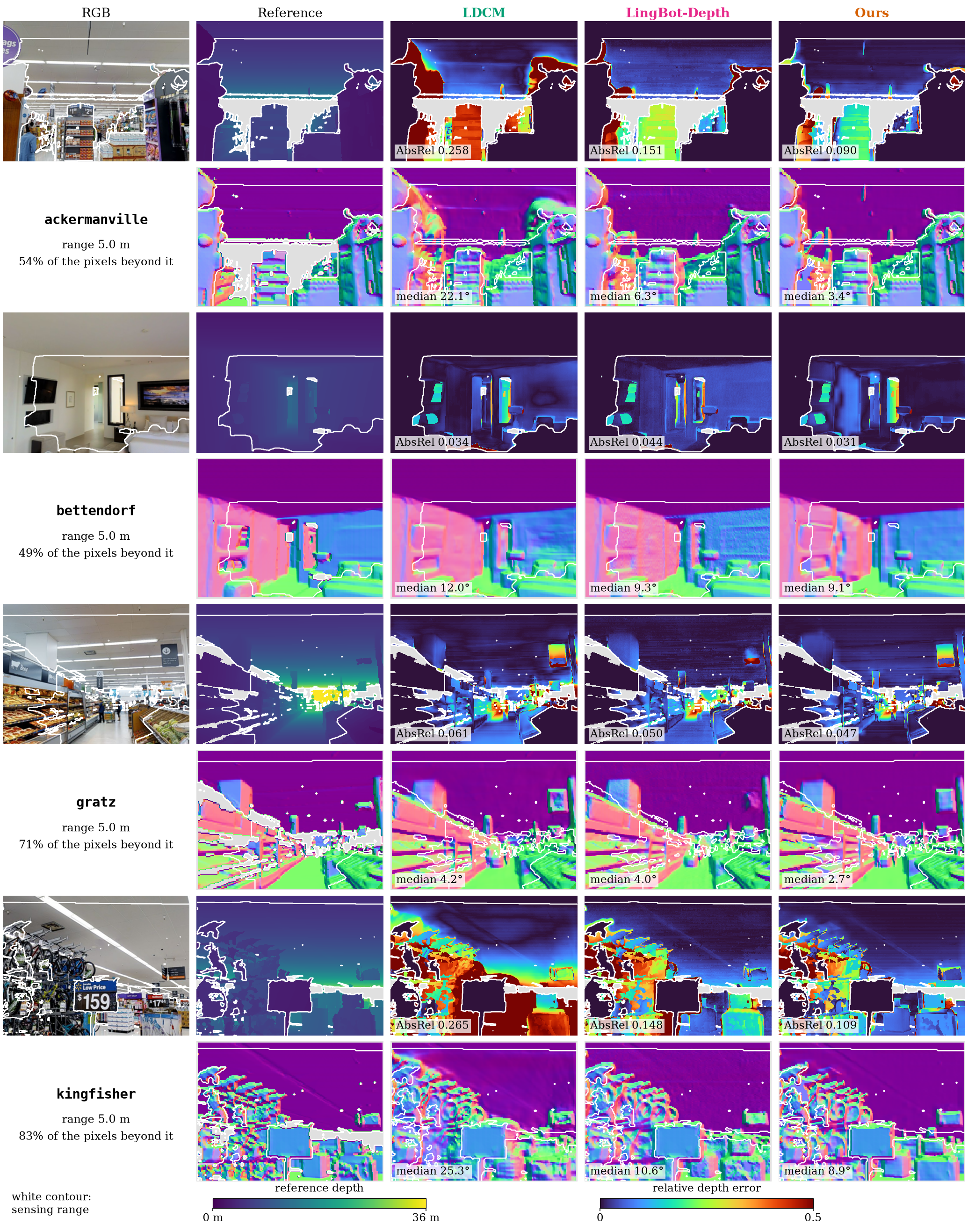}
\caption*{\textbf{Figure S1.} \textbf{The middle image of each dataset at \(R = 5\,\text{m}\) (\(640 \times 480\) sensor grid): \texttt{ackermanville}, \texttt{bettendorf}, \texttt{gratz}, \texttt{kingfisher}.} For each image, top row: RGB, the reference depth, and the relative depth error \(|\hat{z} - z| / z\) of LDCM, LingBot-Depth and Ours; bottom row: the surface normals of the reference and of the three methods. The two colour scales at the bottom hold for all images of Figures S1 and S2. Whole maps are shown; within the sensing range every method is drawn with the sensor depth, the white contour marks the range, grey marks pixels without reference depth, and the numbers (AbsRel, median normal angle) are computed over the beyond-range part only.}
\end{figure}

\begin{figure}[p]
\centering
\includegraphics[width=\linewidth,height=0.82\textheight,keepaspectratio]{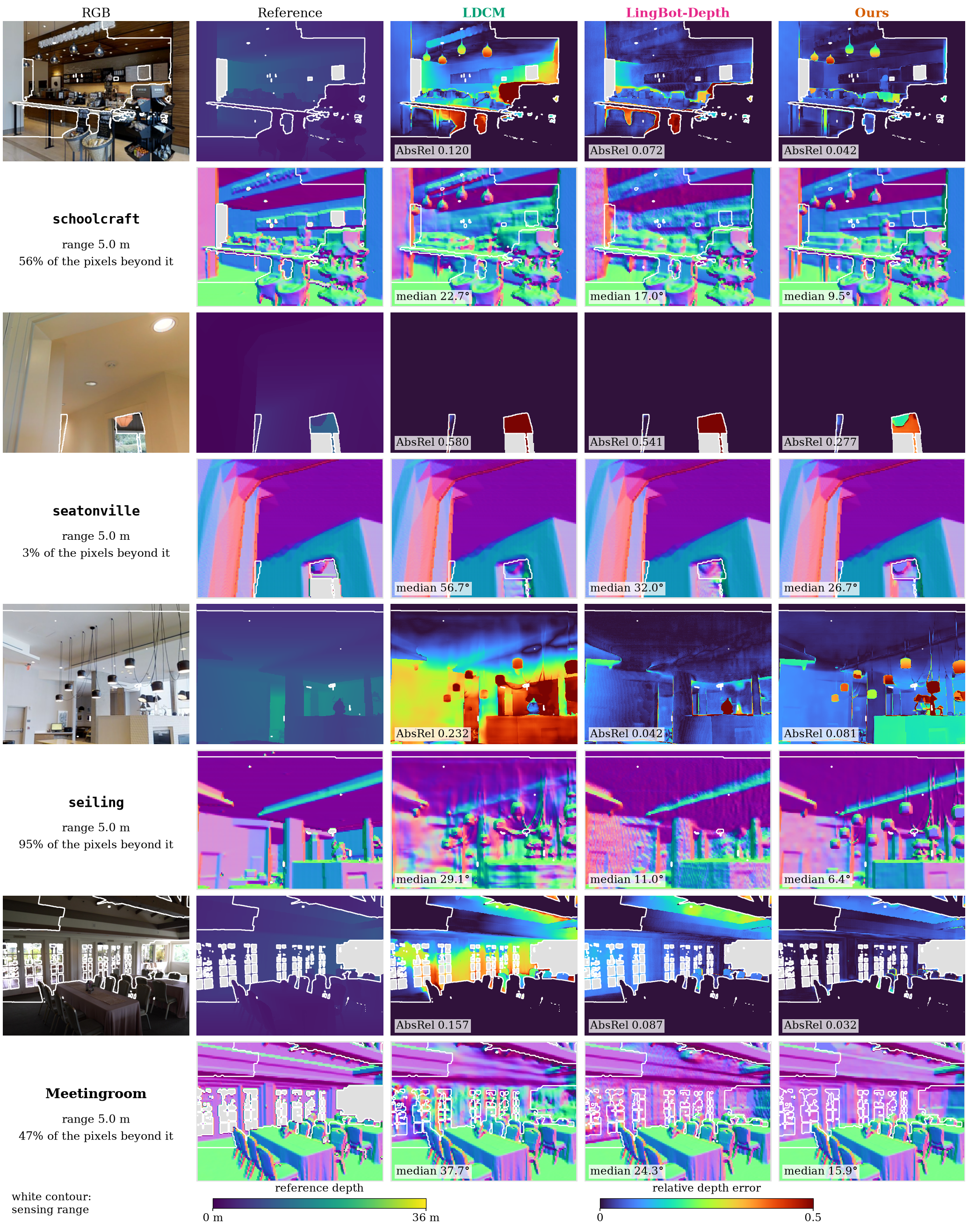}
\caption*{\textbf{Figure S2.} \textbf{The middle image of each dataset at \(R = 5\,\text{m}\), continued: \texttt{schoolcraft}, \texttt{seatonville}, \texttt{seiling}, and Meetingroom.} Layout and conventions as in Figure S1.}
\end{figure}

\textbf{E.4. Qualitative results on the other datasets.} Figure S3 shows the middle image, chosen by the same rule, of DIODE indoor, iBims-1, Meetingroom (the same frame as in Figure S2) and ARKitScenes. These sets hold little geometry beyond 5 m (C.1), so the range of an image is set to the median of its valid reference depth, which places 50\% of its pixels beyond range; the range in metres is given next to each image and in the table of E.3.

\begin{figure}[p]
\centering
\includegraphics[width=\linewidth,height=0.82\textheight,keepaspectratio]{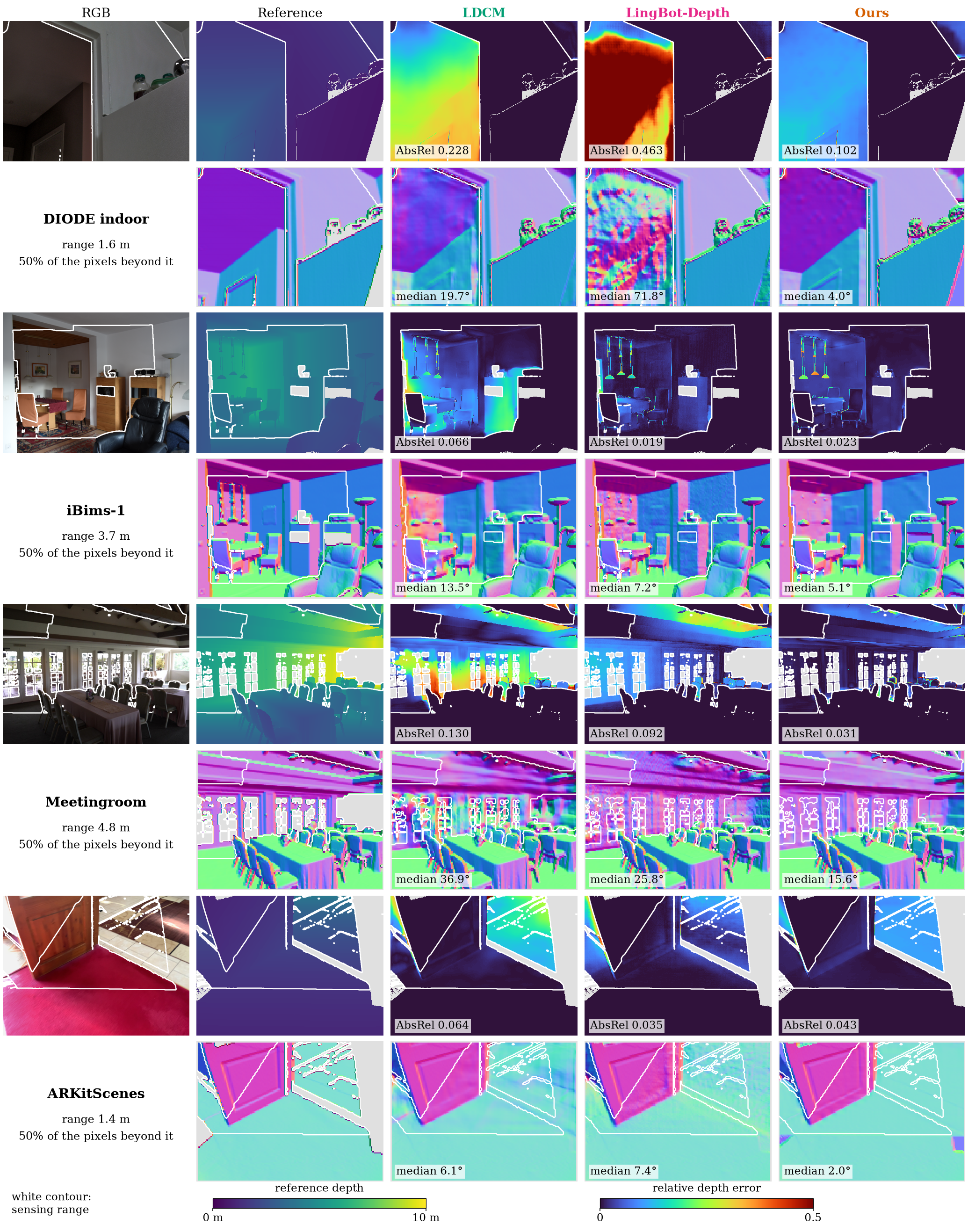}
\caption*{\textbf{Figure S3.} \textbf{The middle image of each of the other datasets, with 50\% of its pixels beyond range (\(640 \times 480\) sensor grid).} The range of each image is given next to it. Layout and conventions as in Figure S1; the depth scale is that of this figure.}
\end{figure}

\section{Further Statistics}

This appendix reports further statistics computed from the same saved predictions as Appendix B, with its protocol (ten 10\% bins). Unless stated otherwise they refer to the out-of-range AbsRel of a view, and quantiles are taken at 4.55\%, 31.73\%, 68.27\% and 95.45\%, the positions that enclose the central 95.45\% and 68.27\% of a distribution.

\subsection{Uncertainty of the scores}

The 28 views of every cell (one building, one decile) are resampled with replacement 2,000 times and the score (mean over the ten deciles) is recomputed each time; the table gives the score and the central 95\% of the resampled scores.

\begin{table}[H]
\centering
\small
\caption*{\textbf{Table S47.} \textbf{Out-of-range AbsRel (mean over the ten deciles) with bootstrap 95\% intervals, at every sensor-grid resolution.} }
\begin{adjustbox}{max width=\linewidth}
\begin{tabular}{lcccc}
\toprule
Method & $116 \times 92$ & $200 \times 150$ & $256 \times 192$ & $640 \times 480$ \\
\midrule
LDCM & 0.203 [0.194, 0.212] & 0.189 [0.183, 0.201] & 0.186 [0.178, 0.197] & 0.173 [0.167, 0.184] \\
PriorDA & 0.340 [0.333, 0.348] & 0.335 [0.327, 0.342] & 0.333 [0.325, 0.340] & 0.422 [0.414, 0.429] \\
Any2Full & 0.327 [0.321, 0.335] & 0.327 [0.322, 0.336] & 0.325 [0.320, 0.334] & 0.282 [0.277, 0.290] \\
LingBot-Depth & 0.140 [0.135, 0.151] & 0.127 [0.123, 0.138] & 0.124 [0.120, 0.135] & 0.119 [0.115, 0.130] \\
LWLR & 0.274 [0.268, 0.285] & 0.249 [0.242, 0.260] & 0.239 [0.231, 0.249] & 0.218 [0.210, 0.227] \\
KNN & 0.457 [0.447, 0.468] & 0.455 [0.448, 0.469] & 0.461 [0.452, 0.472] & 0.477 [0.470, 0.491] \\
Poisson & 0.250 [0.241, 0.259] & 0.225 [0.218, 0.235] & 0.218 [0.211, 0.228] & 0.202 [0.196, 0.213] \\
Midas Touch & 0.357 [0.349, 0.370] & 0.350 [0.343, 0.363] & 0.349 [0.340, 0.361] & 0.351 [0.340, 0.360] \\
OASIS-DC & 0.178 [0.172, 0.186] & 0.165 [0.159, 0.173] & 0.160 [0.155, 0.168] & 0.153 [0.149, 0.162] \\
\midrule
\textbf{Ours} & 0.066 [0.063, 0.071] & 0.063 [0.061, 0.068] & 0.063 [0.061, 0.068] & 0.063 [0.062, 0.068] \\
\bottomrule
\end{tabular}
\end{adjustbox}
\end{table}

\subsection{Paired comparison per view}

For every baseline, the share of the 1,960 views on which Ours has the lower out-of-range AbsRel and, in parentheses, the median over views of the difference (baseline minus Ours).

\begin{table}[H]
\centering
\small
\caption*{\textbf{Table S48.} \textbf{Share of views on which Ours is more accurate than each baseline (median difference in AbsRel).} }
\begin{adjustbox}{max width=\linewidth}
\begin{tabular}{lcccc}
\toprule
Baseline & $116 \times 92$ & $200 \times 150$ & $256 \times 192$ & $640 \times 480$ \\
\midrule
LDCM & 94.5\% (0.106) & 93.1\% (0.099) & 92.9\% (0.096) & 90.7\% (0.086) \\
PriorDA & 99.1\% (0.282) & 99.1\% (0.276) & 99.0\% (0.273) & 99.4\% (0.344) \\
Any2Full & 98.9\% (0.267) & 98.8\% (0.267) & 98.8\% (0.263) & 97.0\% (0.220) \\
LingBot-Depth & 90.1\% (0.056) & 87.2\% (0.044) & 86.3\% (0.042) & 83.5\% (0.037) \\
LWLR & 96.7\% (0.211) & 95.2\% (0.181) & 94.1\% (0.170) & 91.8\% (0.141) \\
KNN & 99.4\% (0.381) & 99.3\% (0.387) & 99.4\% (0.389) & 99.4\% (0.409) \\
Poisson & 94.1\% (0.174) & 92.3\% (0.146) & 91.3\% (0.138) & 88.6\% (0.120) \\
Midas Touch & 99.3\% (0.262) & 98.7\% (0.264) & 98.8\% (0.260) & 98.6\% (0.255) \\
OASIS-DC & 93.7\% (0.099) & 92.1\% (0.089) & 91.5\% (0.085) & 89.4\% (0.078) \\
\bottomrule
\end{tabular}
\end{adjustbox}
\end{table}

\subsection{Distribution over views}

Quantiles of the per-view out-of-range AbsRel over all 1,960 views, and the spread inside a cell: the interquartile range of the 28 views of a cell, median over the 70 cells.

\begin{table}[H]
\centering
\small
\caption*{\textbf{Table S49.} \textbf{Quantiles of the per-view out-of-range AbsRel at \(116 \times 92\).} }
\begin{adjustbox}{max width=\linewidth}
\begin{tabular}{lccccc}
\toprule
Method & 4.55\% & 31.73\% & 68.27\% & 95.45\% & IQR within a cell \\
\midrule
LDCM & 0.026 & 0.111 & 0.288 & 0.611 & 0.178 \\
PriorDA & 0.069 & 0.294 & 0.417 & 0.608 & 0.145 \\
Any2Full & 0.079 & 0.278 & 0.396 & 0.594 & 0.127 \\
LingBot-Depth & 0.022 & 0.084 & 0.182 & 0.562 & 0.104 \\
LWLR & 0.028 & 0.198 & 0.377 & 0.590 & 0.195 \\
KNN & 0.136 & 0.393 & 0.550 & 0.855 & 0.201 \\
Poisson & 0.023 & 0.158 & 0.352 & 0.583 & 0.179 \\
Midas Touch & 0.107 & 0.268 & 0.451 & 0.812 & 0.212 \\
OASIS-DC & 0.025 & 0.119 & 0.239 & 0.525 & 0.126 \\
\midrule
\textbf{Ours} & \textbf{0.014} & \textbf{0.040} & \textbf{0.083} & \textbf{0.262} & \textbf{0.042} \\
\bottomrule
\end{tabular}
\end{adjustbox}
\end{table}

\begin{table}[H]
\centering
\small
\caption*{\textbf{Table S50.} \textbf{Quantiles of the per-view out-of-range AbsRel at \(200 \times 150\).} }
\begin{adjustbox}{max width=\linewidth}
\begin{tabular}{lccccc}
\toprule
Method & 4.55\% & 31.73\% & 68.27\% & 95.45\% & IQR within a cell \\
\midrule
LDCM & 0.024 & 0.107 & 0.273 & 0.592 & 0.171 \\
PriorDA & 0.070 & 0.285 & 0.407 & 0.591 & 0.136 \\
Any2Full & 0.086 & 0.281 & 0.394 & 0.586 & 0.123 \\
LingBot-Depth & 0.021 & 0.075 & 0.168 & 0.555 & 0.099 \\
LWLR & 0.023 & 0.163 & 0.348 & 0.576 & 0.184 \\
KNN & 0.127 & 0.400 & 0.548 & 0.869 & 0.204 \\
Poisson & 0.020 & 0.139 & 0.321 & 0.575 & 0.175 \\
Midas Touch & 0.101 & 0.263 & 0.444 & 0.790 & 0.211 \\
OASIS-DC & 0.024 & 0.112 & 0.219 & 0.499 & 0.116 \\
\midrule
\textbf{Ours} & \textbf{0.013} & \textbf{0.039} & \textbf{0.082} & \textbf{0.268} & \textbf{0.045} \\
\bottomrule
\end{tabular}
\end{adjustbox}
\end{table}

\begin{table}[H]
\centering
\small
\caption*{\textbf{Table S51.} \textbf{Quantiles of the per-view out-of-range AbsRel at \(256 \times 192\).} }
\begin{adjustbox}{max width=\linewidth}
\begin{tabular}{lccccc}
\toprule
Method & 4.55\% & 31.73\% & 68.27\% & 95.45\% & IQR within a cell \\
\midrule
LDCM & 0.024 & 0.104 & 0.264 & 0.589 & 0.168 \\
PriorDA & 0.069 & 0.285 & 0.405 & 0.579 & 0.144 \\
Any2Full & 0.085 & 0.279 & 0.390 & 0.581 & 0.129 \\
LingBot-Depth & 0.019 & 0.073 & 0.161 & 0.549 & 0.092 \\
LWLR & 0.022 & 0.156 & 0.333 & 0.570 & 0.176 \\
KNN & 0.122 & 0.402 & 0.549 & 0.827 & 0.208 \\
Poisson & 0.021 & 0.134 & 0.310 & 0.564 & 0.176 \\
Midas Touch & 0.102 & 0.262 & 0.439 & 0.794 & 0.224 \\
OASIS-DC & 0.022 & 0.109 & 0.214 & 0.493 & 0.113 \\
\midrule
\textbf{Ours} & \textbf{0.013} & \textbf{0.039} & \textbf{0.083} & \textbf{0.265} & \textbf{0.047} \\
\bottomrule
\end{tabular}
\end{adjustbox}
\end{table}

\begin{table}[H]
\centering
\small
\caption*{\textbf{Table S52.} \textbf{Quantiles of the per-view out-of-range AbsRel at \(640 \times 480\).} }
\begin{adjustbox}{max width=\linewidth}
\begin{tabular}{lccccc}
\toprule
Method & 4.55\% & 31.73\% & 68.27\% & 95.45\% & IQR within a cell \\
\midrule
LDCM & 0.022 & 0.099 & 0.248 & 0.570 & 0.158 \\
PriorDA & 0.188 & 0.369 & 0.481 & 0.646 & 0.133 \\
Any2Full & 0.051 & 0.238 & 0.355 & 0.550 & 0.118 \\
LingBot-Depth & 0.020 & 0.069 & 0.157 & 0.545 & 0.095 \\
LWLR & 0.021 & 0.138 & 0.308 & 0.554 & 0.165 \\
KNN & 0.146 & 0.418 & 0.570 & 0.834 & 0.207 \\
Poisson & 0.020 & 0.124 & 0.291 & 0.546 & 0.170 \\
Midas Touch & 0.101 & 0.262 & 0.441 & 0.768 & 0.215 \\
OASIS-DC & 0.020 & 0.105 & 0.204 & 0.479 & 0.106 \\
\midrule
\textbf{Ours} & \textbf{0.012} & \textbf{0.040} & \textbf{0.085} & \textbf{0.285} & \textbf{0.049} \\
\bottomrule
\end{tabular}
\end{adjustbox}
\end{table}

\subsection{Direction of the error by decile}

Signed relative error and share of underestimated pixels of a view, aggregated per decile as in Appendix B (median over the views of a cell, mean over buildings), at \(640 \times 480\). Table 3 of the main text pools all pixels instead.

\begin{table}[H]
\centering
\small
\caption*{\textbf{Table S53.} \textbf{Signed relative error beyond range across deciles at \(640 \times 480\).} }
\begin{adjustbox}{max width=\linewidth}
\begin{tabular}{lcccccccccc}
\toprule
Method & 0–10 & 10–20 & 20–30 & 30–40 & 40–50 & 50–60 & 60–70 & 70–80 & 80–90 & 90–100 \\
\midrule
LDCM & −0.235 & −0.168 & −0.150 & −0.133 & −0.129 & −0.127 & −0.117 & −0.138 & −0.170 & −0.220 \\
PriorDA & −0.437 & −0.397 & −0.441 & −0.426 & −0.432 & −0.432 & −0.413 & −0.413 & −0.423 & −0.406 \\
Any2Full & −0.232 & −0.181 & −0.228 & −0.250 & −0.286 & −0.288 & −0.294 & −0.324 & −0.346 & −0.355 \\
LingBot-Depth & −0.212 & −0.138 & −0.147 & −0.124 & −0.098 & −0.095 & −0.082 & −0.070 & −0.066 & −0.067 \\
LWLR & −0.227 & −0.167 & −0.175 & −0.177 & −0.209 & −0.206 & −0.207 & −0.225 & −0.234 & −0.239 \\
KNN & −0.288 & −0.234 & −0.258 & −0.282 & −0.275 & −0.293 & −0.282 & −0.277 & −0.290 & −0.290 \\
Poisson & −0.243 & −0.172 & −0.183 & −0.164 & −0.186 & −0.184 & −0.176 & −0.194 & −0.218 & −0.234 \\
Midas Touch & −0.211 & −0.106 & −0.150 & −0.077 & −0.138 & −0.123 & −0.099 & −0.079 & −0.087 & −0.080 \\
OASIS-DC & −0.197 & −0.121 & −0.135 & −0.131 & −0.141 & −0.132 & −0.123 & −0.133 & −0.142 & −0.154 \\
\midrule
\textbf{Ours} & −0.052 & −0.009 & −0.012 & −0.009 & −0.006 & +0.002 & −0.001 & −0.002 & +0.006 & +0.007 \\
\bottomrule
\end{tabular}
\end{adjustbox}
\end{table}

\begin{table}[H]
\centering
\small
\caption*{\textbf{Table S54.} \textbf{Share of underestimated beyond-range pixels across deciles at \(640 \times 480\).} }
\begin{adjustbox}{max width=\linewidth}
\begin{tabular}{lcccccccccc}
\toprule
Method & 0–10 & 10–20 & 20–30 & 30–40 & 40–50 & 50–60 & 60–70 & 70–80 & 80–90 & 90–100 \\
\midrule
LDCM & 91\% & 91\% & 84\% & 79\% & 81\% & 87\% & 82\% & 83\% & 93\% & 94\% \\
PriorDA & 100\% & 100\% & 100\% & 100\% & 100\% & 100\% & 100\% & 100\% & 100\% & 100\% \\
Any2Full & 99\% & 98\% & 99\% & 99\% & 100\% & 100\% & 100\% & 100\% & 100\% & 100\% \\
LingBot-Depth & 90\% & 88\% & 89\% & 88\% & 85\% & 89\% & 88\% & 84\% & 83\% & 89\% \\
LWLR & 95\% & 93\% & 90\% & 88\% & 87\% & 88\% & 87\% & 87\% & 86\% & 90\% \\
KNN & 95\% & 93\% & 93\% & 93\% & 93\% & 93\% & 93\% & 94\% & 94\% & 95\% \\
Poisson & 96\% & 97\% & 96\% & 96\% & 97\% & 98\% & 99\% & 98\% & 99\% & 100\% \\
Midas Touch & 84\% & 73\% & 72\% & 64\% & 64\% & 66\% & 65\% & 62\% & 62\% & 64\% \\
OASIS-DC & 90\% & 90\% & 88\% & 90\% & 89\% & 92\% & 91\% & 94\% & 92\% & 97\% \\
\midrule
\textbf{Ours} & 62\% & 46\% & 41\% & 41\% & 38\% & 33\% & 35\% & 40\% & 36\% & 35\% \\
\bottomrule
\end{tabular}
\end{adjustbox}
\end{table}

\subsection{Further normal statistics}

Computed as the normal statistics of Appendix B, at \(640 \times 480\).

\begin{table}[H]
\centering
\small
\caption*{\textbf{Table S55.} \textbf{Root-mean-square angular error of the normals and share of blocks within \(30^\circ\) at \(640 \times 480\) (mean over the ten deciles).} }
\begin{adjustbox}{max width=\linewidth}
\begin{tabular}{lcc}
\toprule
Method & RMSE & $< 30^\circ$ \\
\midrule
LDCM & 51.6° & 59.6\% \\
PriorDA & 71.0° & 18.1\% \\
Any2Full & 52.0° & 39.8\% \\
LingBot-Depth & 47.6° & 67.3\% \\
LWLR & 56.0° & 49.5\% \\
KNN & 82.9° & 14.8\% \\
Poisson & 50.8° & 58.5\% \\
Midas Touch & 65.3° & 49.7\% \\
OASIS-DC & 54.3° & 55.7\% \\
\midrule
\textbf{Ours} & \textbf{39.9°} & \textbf{76.8\%} \\
\bottomrule
\end{tabular}
\end{adjustbox}
\end{table}

\begin{table}[H]
\centering
\small
\caption*{\textbf{Table S56.} \textbf{Mean angular error of the normals (degrees) across deciles at \(640 \times 480\).} }
\begin{adjustbox}{max width=\linewidth}
\begin{tabular}{lcccccccccc}
\toprule
Method & 0–10 & 10–20 & 20–30 & 30–40 & 40–50 & 50–60 & 60–70 & 70–80 & 80–90 & 90–100 \\
\midrule
LDCM & 54.5 & 42.4 & 39.0 & 35.2 & 32.9 & 30.9 & 31.4 & 31.7 & 31.5 & 33.1 \\
PriorDA & 76.4 & 67.7 & 68.3 & 63.2 & 62.4 & 60.4 & 58.3 & 58.4 & 57.1 & 56.4 \\
Any2Full & 49.6 & 41.8 & 42.7 & 39.5 & 41.4 & 41.0 & 40.9 & 44.0 & 44.5 & 46.3 \\
LingBot-Depth & 48.1 & 39.4 & 36.5 & 32.7 & 27.9 & 26.3 & 25.7 & 24.2 & 23.7 & 23.4 \\
LWLR & 43.1 & 41.2 & 41.4 & 41.5 & 43.4 & 41.2 & 41.8 & 42.9 & 44.5 & 43.0 \\
KNN & 75.1 & 74.9 & 75.1 & 74.3 & 75.0 & 75.1 & 74.9 & 74.8 & 73.7 & 72.4 \\
Poisson & 52.4 & 45.7 & 43.2 & 37.5 & 35.3 & 32.9 & 30.1 & 30.4 & 30.7 & 28.9 \\
Midas Touch & 59.3 & 56.0 & 53.0 & 48.2 & 47.1 & 46.3 & 44.0 & 42.7 & 41.4 & 38.6 \\
OASIS-DC & 51.7 & 44.9 & 42.3 & 38.5 & 40.3 & 36.8 & 35.8 & 34.3 & 33.9 & 33.6 \\
\midrule
\textbf{Ours} & \textbf{34.0} & \textbf{29.7} & \textbf{25.2} & \textbf{22.7} & \textbf{21.9} & \textbf{19.9} & \textbf{20.4} & \textbf{19.5} & \textbf{19.8} & \textbf{19.5} \\
\bottomrule
\end{tabular}
\end{adjustbox}
\end{table}

\subsection{Other datasets}

The statistics above for DIODE indoor, iBims-1 and Meetingroom (range set per image; 840 cases), at \(640 \times 480\). Deciles are aggregated as the median over the 28 images of a set and decile, then the mean over the three sets.

\begin{table}[H]
\centering
\small
\caption*{\textbf{Table S57.} \textbf{Out-of-range AbsRel across deciles on the three other datasets at \(640 \times 480\).} }
\begin{adjustbox}{max width=\linewidth}
\begin{tabular}{lcccccccccc}
\toprule
Method & 0–10 & 10–20 & 20–30 & 30–40 & 40–50 & 50–60 & 60–70 & 70–80 & 80–90 & 90–100 \\
\midrule
LDCM & 0.054 & 0.086 & 0.113 & 0.117 & 0.135 & 0.145 & 0.178 & 0.207 & 0.309 & 0.463 \\
PriorDA & 0.251 & 0.277 & 0.282 & 0.282 & 0.301 & 0.316 & 0.341 & 0.362 & 0.383 & 0.440 \\
Any2Full & 0.033 & 0.058 & 0.091 & 0.120 & 0.154 & 0.193 & 0.240 & 0.286 & 0.326 & 0.401 \\
LingBot-Depth & 0.020 & 0.045 & 0.069 & 0.074 & 0.084 & 0.100 & 0.128 & 0.149 & 0.177 & 0.219 \\
LWLR & 0.033 & 0.064 & 0.098 & 0.114 & 0.139 & 0.168 & 0.205 & 0.248 & 0.283 & 0.345 \\
KNN & 0.215 & 0.281 & 0.330 & 0.367 & 0.440 & 0.545 & 0.496 & 0.525 & 0.527 & 0.641 \\
Poisson & 0.076 & 0.105 & 0.118 & 0.133 & 0.155 & 0.172 & 0.198 & 0.244 & 0.281 & 0.373 \\
Midas Touch & 0.141 & 0.194 & 0.250 & 0.259 & 0.326 & 0.364 & 0.375 & 0.445 & 0.477 & 0.510 \\
OASIS-DC & 0.058 & 0.083 & 0.088 & 0.096 & 0.104 & 0.113 & 0.116 & 0.129 & 0.160 & 0.316 \\
\midrule
\textbf{Ours} & \textbf{0.014} & \textbf{0.020} & \textbf{0.027} & \textbf{0.029} & \textbf{0.032} & \textbf{0.034} & \textbf{0.035} & \textbf{0.043} & \textbf{0.052} & \textbf{0.058} \\
\bottomrule
\end{tabular}
\end{adjustbox}
\end{table}

\begin{table}[H]
\centering
\small
\caption*{\textbf{Table S58.} \textbf{Signed relative error beyond range across deciles on the three other datasets at \(640 \times 480\).} }
\begin{adjustbox}{max width=\linewidth}
\begin{tabular}{lcccccccccc}
\toprule
Method & 0–10 & 10–20 & 20–30 & 30–40 & 40–50 & 50–60 & 60–70 & 70–80 & 80–90 & 90–100 \\
\midrule
LDCM & −0.053 & −0.085 & −0.112 & −0.113 & −0.128 & −0.141 & −0.177 & −0.205 & −0.308 & −0.463 \\
PriorDA & −0.251 & −0.277 & −0.282 & −0.282 & −0.301 & −0.316 & −0.341 & −0.362 & −0.383 & −0.440 \\
Any2Full & −0.032 & −0.058 & −0.091 & −0.119 & −0.153 & −0.193 & −0.240 & −0.286 & −0.326 & −0.401 \\
LingBot-Depth & −0.016 & −0.042 & −0.067 & −0.066 & −0.074 & −0.091 & −0.117 & −0.140 & −0.166 & −0.208 \\
LWLR & −0.031 & −0.063 & −0.094 & −0.109 & −0.135 & −0.162 & −0.202 & −0.240 & −0.267 & −0.339 \\
KNN & −0.048 & −0.064 & −0.078 & −0.061 & −0.128 & −0.097 & −0.150 & −0.210 & −0.242 & −0.278 \\
Poisson & −0.076 & −0.104 & −0.116 & −0.132 & −0.154 & −0.170 & −0.198 & −0.243 & −0.280 & −0.373 \\
Midas Touch & −0.037 & −0.044 & −0.026 & −0.022 & −0.013 & +0.004 & +0.019 & +0.074 & +0.079 & +0.146 \\
OASIS-DC & −0.052 & −0.077 & −0.080 & −0.085 & −0.096 & −0.104 & −0.104 & −0.119 & −0.146 & −0.310 \\
\midrule
\textbf{Ours} & −0.004 & −0.004 & −0.002 & −0.000 & +0.003 & +0.003 & −0.001 & +0.004 & +0.010 & +0.012 \\
\bottomrule
\end{tabular}
\end{adjustbox}
\end{table}

\begin{table}[H]
\centering
\small
\caption*{\textbf{Table S59.} \textbf{Quantiles of the per-case out-of-range AbsRel on the three other datasets at \(640 \times 480\).} }
\begin{adjustbox}{max width=\linewidth}
\begin{tabular}{lccccc}
\toprule
Method & 4.55\% & 31.73\% & 68.27\% & 95.45\% & IQR within a cell \\
\midrule
LDCM & 0.009 & 0.079 & 0.237 & 0.569 & 0.137 \\
PriorDA & 0.124 & 0.254 & 0.398 & 0.563 & 0.126 \\
Any2Full & 0.011 & 0.104 & 0.263 & 0.505 & 0.091 \\
LingBot-Depth & 0.007 & 0.047 & 0.144 & 0.401 & 0.086 \\
LWLR & 0.008 & 0.082 & 0.236 & 0.497 & 0.107 \\
KNN & 0.065 & 0.312 & 0.542 & 0.994 & 0.198 \\
Poisson & 0.012 & 0.110 & 0.235 & 0.511 & 0.109 \\
Midas Touch & 0.048 & 0.243 & 0.430 & 0.988 & 0.175 \\
OASIS-DC & 0.010 & 0.066 & 0.151 & 0.418 & 0.078 \\
\midrule
\textbf{Ours} & \textbf{0.006} & \textbf{0.022} & \textbf{0.051} & \textbf{0.129} & \textbf{0.028} \\
\bottomrule
\end{tabular}
\end{adjustbox}
\end{table}

\begin{table}[H]
\centering
\small
\caption*{\textbf{Table S60.} \textbf{Share of the 840 cases on which Ours is more accurate than each baseline (median difference in AbsRel) at \(640 \times 480\).} }
\begin{adjustbox}{max width=\linewidth}
\begin{tabular}{lc}
\toprule
Baseline & Share (median difference) \\
\midrule
LDCM & 91.2\% (0.113) \\
PriorDA & 99.6\% (0.284) \\
Any2Full & 96.8\% (0.130) \\
LingBot-Depth & 85.2\% (0.046) \\
LWLR & 91.9\% (0.112) \\
KNN & 100.0\% (0.354) \\
Poisson & 92.9\% (0.129) \\
Midas Touch & 99.4\% (0.283) \\
OASIS-DC & 87.7\% (0.063) \\
\bottomrule
\end{tabular}
\end{adjustbox}
\end{table}

\end{document}